\documentclass[pmlr,11pt]{jmlr}
\usepackage{times}
\usepackage{algorithmic}
\jmlryear{2027}
\jmlrvolume{}
\editor{}
\jmlrworkshop{}
\usepackage{microtype}
\usepackage[T1]{fontenc}
\usepackage{amsmath,amssymb,mathtools,bm,mathrsfs}
\usepackage{xcolor,booktabs,enumitem,array}
\makeatletter
\renewcommand{\@titlefoot}{}
\def\ps@jmlrtps{\let\@oddhead\@empty\let\@evenhead\@empty\let\@oddfoot\@empty\let\@evenfoot\@empty}
\makeatother

\usepackage{graphicx,placeins,float}
\usepackage{hyperref}
\usepackage{bookmark}

\hypersetup{colorlinks=true,allcolors=blue,
 pdftitle={Residence and Escape in Stochastic AdamW},pdfauthor={Bangjie Wang and Ning Ning}}
\newtheorem{paperexample}{Example}
\newtheorem{assumption}{Assumption}
\newtheorem{assumptionprime}{Assumption}

\newcounter{proofstep}

\newtheorem{appendixlemma}{Lemma}[section]

\newenvironment{citedlemma}[2]
  {\begin{lemma}\textup{\textbf{(#1; #2)}}\ }
  {\end{lemma}}
\renewenvironment{proof}[1][Proof]{\par\noindent\textbf{#1.}\ }{\jmlrQED}
\newtheorem*{remark*}{Remark}
\newcommand{\R}{\mathbb R}
\newcommand{\diag}{\operatorname{diag}}

\newcommand{\norm}[1]{\left\lVert#1\right\rVert}

\title[Residence and Escape in Stochastic AdamW]{Residence and Escape in Stochastic AdamW}
\author[Wang and Ning]{\Name{Bangjie Wang} \Email{bangjiewang@tamu.edu}\\
\addr Department of Mathematics, Texas A\&M University
\AND
\Name{Ning Ning} \Email{patning@tamu.edu}\\
\addr Department of Statistics, Texas A\&M University}
\begin{document}
\maketitle

\begin{abstract}
Large language model training continues to make extensive use of AdamW,
both as a primary optimizer and for bias vectors and other parameter groups
in some hybrid optimization schemes. We study how stochastic sampling
governs its residence near equilibria, convergence, and escape.
We study learning rates bounded by $\eta\downarrow0$, with memory factors
approaching one at rates proportional to the learning rate and fixed,
sufficiently small positive weight decay. Under local gradient moments of order $2p$
for some fixed $p\in(1,2]$, we prove that full-state residence near a
locally asymptotically stable equilibrium fails with probability at most $C(1+H)\eta^{p-1}$
over an accumulated-time horizon $H\ge1$, conditional on entry, where
$C>0$ is independent of $\eta,H$. This residence bound also permits constant learning rates. Under additional global assumptions, the iterates reach the equilibrium
neighborhood with high probability from zero-initialized moment estimates.
Under global assumptions, summable step powers and convergent memory
rates yield high-probability convergence: to the selected equilibrium
when it is locally asymptotically stable, or to an equilibrium under
nondegeneracy. The failure probability is bounded by $C\sum_nh_n^p$.
Without stability, logarithmic residence windows still hold.
A quadratic example with heavy-tailed noise shows that the polynomial
residence exponent $p-1$ cannot generally be improved for the full state,
while bounded local gradients permit exponential residence windows after entry. Finally, a two-well model exhibits almost-sure
position nonconvergence and eventual entry into a lower-loss well at fixed
small step size $\eta$, with mean accumulated hitting time of exponential
order in $1/\eta$. Experiments in regression and language-model adaptation
illustrate persistent parameter fluctuations, sensitivity of moment estimates
to noise tails, and sampling-dependent weight-decay bias.
\end{abstract}

\section{Introduction}\label{sec:introduction}
AdamW is widely used to train large language models, including Llama~3
and DeepSeek-V3 \citep{Grattafiori2024,DeepSeek2024}. It combines
adaptive moment estimates with decoupled weight decay
\citep{KB2015,LH2019}. Hybrid optimizers such as Muon apply
structured updates to hidden weight matrices while retaining AdamW
for bias vectors and selected other parameters
\citep{Jordan2024,LiuMuon2025}. These uses motivate a quantitative
understanding of AdamW over long sequences of stochastic updates,
including how gradient noise affects convergence and the time spent
near an equilibrium.

A continuous-time approximation can identify an equilibrium selected
by a prescribed initialization, but this prediction leaves several
questions about the stochastic iterates: \emph{whether they reach its
neighborhood, how long they remain there, and whether they eventually
converge or escape}. These outcomes depend on the interaction between
sampling noise, memory, and the learning-rate schedule. They also
depend on the observable: a large second-moment
fluctuation can end residence of the full parameter-and-moment state
while the parameters remain nearby. Moreover, long residence can
coexist with eventual escape and failure of point convergence.

\subsection{Contributions}
Let $h_n>0$ be the learning rate at update $n$, bounded by $\eta$.
We study memory factors whose distances from one are proportional to
$h_n$, with proportionality factors approaching positive constants
uniformly as $\eta\downarrow0$. Global selection uses fixed,
sufficiently small weight decay $\lambda>0$.

\paragraph{Reaching an equilibrium and remaining near it.}
Under local gradient moments of order $2p$, $p\in(1,2]$,
Theorem~\ref{thm:conditional-local-residence} bounds the probability
of leaving a stable equilibrium's neighborhood after entry.
Small constant steps support long residence; summable step powers
and convergent memory rates give high-probability convergence.
Theorem~\ref{thm:stochastic-residence-convergence} supplies entry
from zero uncorrected moments under global assumptions and identifies
the equilibrium selected by the continuous dynamics.

\paragraph{How gradient noise limits stability.}
The quadratic construction in Example~\ref{thm:heavy-tail-sharpness}
shows that the moment assumptions alone cannot guarantee residence
for times growing as a higher power of the inverse learning rate.
With bounded local gradients,
Theorem~\ref{thm:bounded-gradient-residence} instead guarantees
residence for exponentially long times after entry. Controlling
large gradient fluctuations can therefore greatly extend stability.

\paragraph{Long residence and eventual escape.}
At a fixed positive step size, Example~\ref{ex:double-well-selection}
exhibits almost-sure position nonconvergence and eventual entry into
a lower-loss well. Corollary~\ref{cor:mean-hitting-time} bounds the
mean accumulated hitting time above and below by quantities exponential
in the inverse step size. A smaller learning rate can thus prolong
apparent stability while delaying later improvement.

\paragraph{Empirical illustrations.}
Experiments on real-data regression, a small neural network, and
output-bias adaptation of a pretrained language model connect the analysis
to schedule-dependent fluctuations, moment sensitivity, and
sampling-dependent equilibrium bias (Section~\ref{sec:practical-experiments}).

\subsection{Related work}\label{sec:related-work}
Adam convergence depends on steps, memory, and noise
\citep{RKK2018,BockWeiss2019local,BockWeiss2019cycles,Defossez2022,Zou2019,ZhangAdam2022}.
Nonvanishing steps can prevent convergence
\citep{DereichGraeberJentzen2024}; other analyses characterize quadratic
models by symmetry \citep{AdamSymmetry2026} or give strongly convex
error bounds \citep{AdamApriori2026}.
\citet{BB2021} develop a nonautonomous Adam ODE, stochastic approximation,
decreasing-step convergence, and fluctuations. Related continuous
models cover adaptive methods and AdamW stability
\citep{BG2020,BBHS2021,GT2024,SuChenLiu2026Stability}.
\citet{WangNing2026} establish deterministic well-posedness, equilibrium
convergence under geometric assumptions, and quantitative distance
bounds for continuous-time AdamW.

Our analysis uses flow tracking \citep{Benaim1999} and lock-in ideas
\citep{Borkar2002,Kamal2010}. Unlike concentration results requiring
a Hurwitz linearization and vanishing steps
\citep{ThoppeBorkar2019}, our local residence theorem uses local
asymptotic stability and permits constant steps. The AdamW-specific
estimates handle the full state, bias correction, zero-moment
initialization, and confinement. SDE approximations retain diffusion
\citep{Malladi2022,MonzioCompagnoni2025}, while averaged and fixed-momentum
fields can have different equilibria
\citep{DereichJentzen2024,DJK2025}. Other work studies dynamics near minimizer manifolds \citep{LWL2025},
AdamW convergence \citep{ZXL2024,LDL2025}, and implicit bias
\citep{XL2024,GronichVardi2026}.

Langevin residence \citep{Tzen2018}, clipped norm-adaptive methods
\citep{Chezhegov2025}, and Adam stationarity under heavy tails
\citep{Pang2026} use different noise or algorithmic assumptions.
Our finite-$2p$ class allows unbounded gradients but excludes infinite
variance. The bounded-gradient
result gives long residence.

\section{Stochastic AdamW}\label{sec:systems}
Algorithm~\ref{alg:adamw} summarizes the stochastic AdamW updates studied
here, including bias correction and decoupled weight decay.
For position dimension $d\ge1$ and a random sample $\xi$ in sample
space $\Xi$, let $f:\R^d\times\Xi\to\R$ be the measurable sample
loss and $g:\R^d\times\Xi\to\R^d$ its measurable gradient oracle. The population loss
$F$ and coordinate second moments $S=(S_i)_{i=1}^d$ satisfy
\begin{equation}\label{eq:oracle-moments}
 F(x)=\mathbb E f(x,\xi),\qquad
 \mathbb E g(x,\xi)=\nabla F(x) \qquad\text{and}\qquad
 S_i(x)=\mathbb E g_i(x,\xi)^2.
\end{equation}
In particular, the deterministic functions obey the moment relation
\begin{equation}\label{eq:moment-domination}
 S_i(x)=(\partial_iF(x))^2+\operatorname{Var}(g_i(x,\xi))
 \ge(\partial_iF(x))^2.
\end{equation}
Fix initial position $x_0\in\R^d$,
denominator offset $\varepsilon>0$, and weight decay $\lambda\ge0$.
For deterministic learning rates $h_n>0$ and first- and second-moment
memory factors $\alpha_n,\beta_n\in[0,1)$, the bias-correction factors are
\begin{equation}\label{eq:discrete-correction-factors}
 A_n=1-\prod_{j=1}^n\alpha_j \qquad\text{and}\qquad
 B_n=1-\prod_{j=1}^n\beta_j.
\end{equation}
Let $x_n$ be the position after step $n$, and let
$(\widetilde m_n,\widetilde v_n)$ and $(m_n,v_n)$ denote uncorrected
and bias-corrected moment estimates. Algorithm~\ref{alg:adamw} uses
iid samples $\xi_n$, zero uncorrected moments, and these correction
factors. Vector squares, square roots, and quotients are coordinatewise,
with $u^{\odot2}=(u_i^2)_i$. Setting $\lambda=0$ recovers Adam.

\begin{algorithm}[!t]
\floatconts{alg:adamw}
{\caption{AdamW with constant or varying learning rates}}
{%
\linespread{1.1}\selectfont
\renewcommand{\algorithmicrequire}{\textbf{Input:}}
\renewcommand{\algorithmicensure}{\textbf{Output:}}
\begin{algorithmic}[1]
\REQUIRE \parbox[t]{0.9\linewidth}{%
Initial position $x_0\in\R^d$; gradient oracle $g$; number of updates $N\ge1$.\\
Learning rates $h_n>0$; memory factors $\alpha_n,\beta_n\in[0,1)$.\\
Denominator offset $\varepsilon>0$; weight-decay coefficient $\lambda\ge0$.}
\ENSURE Parameter vector $x_N$.
\smallskip
\STATE Initialize $\widetilde m_0=\widetilde v_0=0$ and $A_0=B_0=0$.
\FOR{$n=0,\ldots,N-1$}
  \STATE Draw an independent sample $\xi_{n+1}$.
  \STATE $g_{n+1}\gets g(x_n,\xi_{n+1})$
  \STATE $\widetilde m_{n+1}\gets\alpha_{n+1}\widetilde m_n+(1-\alpha_{n+1})g_{n+1}$
  \STATE $\widetilde v_{n+1}\gets\beta_{n+1}\widetilde v_n+(1-\beta_{n+1})g_{n+1}^{\odot2}$
  \STATE $A_{n+1}\gets\alpha_{n+1}A_n+(1-\alpha_{n+1}) \qquad\text{and}\qquad
         B_{n+1}\gets\beta_{n+1}B_n+(1-\beta_{n+1})$
  \STATE $m_{n+1}\gets\widetilde m_{n+1}/A_{n+1} \qquad\text{and}\qquad
         v_{n+1}\gets\widetilde v_{n+1}/B_{n+1}$
  \STATE $x_{n+1}\gets(1-\lambda h_{n+1})x_n
         -h_{n+1}\,m_{n+1}/(\varepsilon+\sqrt{v_{n+1}})$
\ENDFOR
\STATE \textbf{return} $x_N$
\end{algorithmic}
}
\end{algorithm}

The accumulated times $t_n$ and effective memory rates $a_n,b_n$ are
\begin{equation}\label{eq:variable-memory-rates}
 t_n=\sum_{j=1}^nh_j,\quad t_0=0,\quad \sum_jh_j=\infty,
 \qquad a_n=\frac{1-\alpha_n}{h_n} \quad\text{and}\quad b_n=\frac{1-\beta_n}{h_n}.
\end{equation}
For each $\eta>0$, we choose deterministic sequences
$h_n=h_n^\eta$, $\alpha_n=\alpha_n^\eta$, and $\beta_n=\beta_n^\eta$,
independently of $\lambda$, and suppress the superscript $\eta$.
In statements uniform in $\lambda$, these sequences are the same
for every $\lambda$ in the stated range.
The limit $\eta\downarrow0$ compares this family of runs, whereas
$n\to\infty$ follows a single run at fixed $\eta$ and $\lambda$.
We choose the memory factors so that the normalized rates $a_n,b_n$
approach fixed constants $a,b>0$ uniformly over the update index $n$.
The memory factors $\alpha_n,\beta_n$ then approach $1$.
Section~\ref{sec:step-memory-limits} formalizes this limit and distinguishes
it from $n\to\infty$ along a single run.
For sufficiently small steps, the choices $\alpha_n=1-ah_n$ and
$\beta_n=1-bh_n$ give $a_n=a$ and $b_n=b$ exactly. Alternatively,
$\alpha_n=e^{-ah_n}$ and $\beta_n=e^{-bh_n}$ give
$a_n=a+O(h_n)$ and $b_n=b+O(h_n)$ as the step sizes shrink.
Here $O(h_n)$ means that the discrepancy is bounded by a constant
multiple of $h_n$, uniformly over $n$ for sufficiently small steps.

\section{Main results}\label{sec:main-results}
We first show how long the iterates stay near an equilibrium, then
give conditions for convergence to a single equilibrium, and summarize
the geometric extensions proved in the appendix. 
Unless otherwise specified, $C,c>0$ denote constants that may change
from line to line; their dependencies are stated locally.
We fix the sampling law, the functions $f,g$, the positive constants
$a,b,\varepsilon$, and the deterministic initial position $x_0$.
Step sizes, memory factors, and decay $\lambda\ge0$ vary as specified
in each result.

\subsection{Local residence and convergence}\label{sec:main-residence}
\label{sec:one-center-extension}\label{sec:step-memory-limits}
We first consider the iterates after they enter a neighborhood of a stable
equilibrium. This requires conditions only on the corresponding position region.

\begin{assumption}[Local objective and sampling]\label{ass:local-model}
Let $V\subseteq\R^d$ be a bounded open position set.
\begin{enumerate}[label=(M\arabic*),ref=M\arabic*,leftmargin=*]
\item\label{ass:local-regularity} \textbf{Regularity.}
$F\in C^1(V)$ has locally Lipschitz gradient on $V$, and
$S:V\to(0,\infty)^d$ is locally Lipschitz.
\item\label{ass:local-sampling} \textbf{Sampling.} The samples $\xi_n$ are iid.
The sampled gradient $g(x,\xi)$ is jointly measurable and finite-valued,
and satisfies~\eqref{eq:oracle-moments} for every $x\in V$.
\item\label{ass:local-moment} \textbf{Moment bound.} With $\|\cdot\|$
denoting the Euclidean norm, there exists $p\in(1,2]$ such that
\[
 \sup_{x\in V}\mathbb E\|g(x,\xi)\|^{2p}<\infty.
\]
\end{enumerate}
\end{assumption}
This bound permits unbounded gradients but excludes infinite-variance
noise.
Tracking and residence over
finite time intervals use the following assumption.

\begin{assumption}[Grid refinement]\label{ass:steps-refinement}
The step sizes and effective memory rates from~\eqref{eq:variable-memory-rates} satisfy
\begin{equation}\label{eq:grid-refinement}
 \sup_n h_n\le\eta,\quad \sum_n h_n=\infty \quad\text{and}\quad
 d_\eta:=\sup_n\bigl(|a_n-a|+|b_n-b|\bigr)
 \longrightarrow0\quad(\eta\downarrow0).
\end{equation}
\end{assumption}
Set \[\rho_\eta:=\eta+d_\eta.\]

The steps may be constant or nonmonotone.

To identify the dynamics relevant for late-time residence, average the
moment updates using~\eqref{eq:oracle-moments}. The bias-corrected moment updates satisfy, for $n\ge1$,
\[
\begin{aligned}
 \frac{\mathbb E[m_{n+1}-m_n\mid\mathcal F_n]}{h_{n+1}}
 &=\frac{a_{n+1}}{A_{n+1}}\bigl(\nabla F(x_n)-m_n\bigr),\\
 \frac{\mathbb E[v_{n+1}-v_n\mid\mathcal F_n]}{h_{n+1}}
 &=\frac{b_{n+1}}{B_{n+1}}\bigl(S(x_n)-v_n\bigr).
\end{aligned}
\]
Under Assumption~\ref{ass:steps-refinement}, these coefficients approach
$a/A(t)$ and $b/B(t)$ in the small-step limit at fixed accumulated
time $t>0$, where the continuous bias-correction factors are
\begin{equation}\label{eq:correction-factors}
 A(t):=1-e^{-at}\qquad\text{and}\qquad B(t):=1-e^{-bt}.
\end{equation}
Letting $t\to\infty$ then gives $a,b$.
Applying the same limits to the position update yields the
autonomous (time-independent) field below for full states
$z=(x,m,v)\in U:=\R^d\times\R^d\times(0,\infty)^d$ with $x\in V$:
\[
 f_\lambda(x,m,v)=\bigl(-m/(\varepsilon+\sqrt v)-\lambda x,
                    a(\nabla F(x)-m),b(S(x)-v)\bigr).
\]
Appendix~\ref{sec:ode-derivation} derives these limits, and
Lemma~\ref{lem:local-adamw-increments} bounds the error in the discrete
drift. This field supplies the reference dynamics for the residence
estimates after the bias-correction transient.
An equilibrium is a state $e\in U$ satisfying $f_\lambda(e)=0$.
Stability always refers to the full-state dynamics $\dot z=f_\lambda(z)$;
see Appendix~\ref{sec:equilibrium-stability} for the precise definition.
For $r>0$, write $B_r(y)$ and $\overline B_r(y)$ for the open and closed
balls of radius $r$ about $y$. The notation $A\Subset B$ means that
$\overline A$ is compact and contained in $B$.

The convergence conclusion below additionally uses control over the entire run.
\begin{assumption}[Summable noise and limiting rates]\label{ass:steps-summable}
For each fixed $\eta$,
\begin{equation}\label{eq:hp-general-steps}
 a_n\longrightarrow a \qquad\text{and}\qquad b_n\longrightarrow b
 \qquad(n\to\infty),
\end{equation}
and, for the moment exponent $p$ in the result's model assumption,
\begin{equation}\label{eq:hp-refinement}
 s_\eta:=\sum_{n\ge1}h_n^p<\infty \qquad\text{and}\qquad
 s_\eta\longrightarrow0\quad(\eta\downarrow0).
\end{equation}
\end{assumption}

Write $z_n=(x_n,m_n,v_n)$ for the full states, $n\ge1$, and let
$\bar z$ interpolate them affinely at times $t_n$, for $t\ge t_1$.
Conditional probabilities use the sampling history
$\mathcal F_n=\sigma(\xi_1,\ldots,\xi_n)$, with $\mathcal F_0$ trivial.

\begin{theorem}[Conditional local residence and convergence]
\label{thm:conditional-local-residence}
Fix $\lambda\ge0$ and a locally asymptotically
stable equilibrium $e=(x_e,m_e,v_e)\in U$ of $f_\lambda$.
Suppose Assumption~\ref{ass:local-model} holds on a
neighborhood $V_x$ of $x_e$, with moment exponent $p$, and the
deterministic schedules satisfy Assumption~\ref{ass:steps-refinement}.
For every $r>0$ there are $\delta\in(0,r)$ and constants
$T_0,C,\rho_0>0$ with the following property.
Whenever $\rho_\eta\le\rho_0$, the following bounds hold
for every deterministic index $N$ with $t_N\ge T_0$, where
$E_N:=\{\|z_N-e\|\le\delta\}$:
\begin{enumerate}[label=(\alph*),leftmargin=*]
\item \textbf{Residence over a finite horizon.}
For every accumulated-time horizon $H\ge1$,
\begin{equation}\label{eq:conditional-local-horizon}
 \mathbb P\,\Bigl(
 \sup_{t_N\le t\le t_N+H}\|\bar z(t)-e\|\ge r
 \,\Bigm|\,\mathcal F_N\Bigr)
 \le C(1+H)\eta^{p-1},\qquad\text{a.s. on }E_N.
\end{equation}
\item \textbf{Convergence.}
If Assumption~\ref{ass:steps-summable} also holds, then
\begin{equation}\label{eq:conditional-local-convergence}
 \mathbb P(z_n\not\to e\mid\mathcal F_N)
 \le C\sum_{k>N}h_k^p,\qquad\text{a.s. on }E_N.
\end{equation}
\end{enumerate}
The constants and thresholds may depend on $r,e,\lambda$ and the local
model data, but are independent of $N,H$.
\end{theorem}
The proof is in Appendix~\ref{app:conditional-local-proof}.
The bounds are conditional on $\|z_N-e\|\le\delta$ at a prescribed
sufficiently late index $N$.
Small $\rho_\eta$ controls both the step size and the memory-rate error;
large $T_0$ makes the remaining bias-correction error small.
The residence bounds allow constant steps; convergence additionally
requires Assumption~\ref{ass:steps-summable}.

Stability allows tracking of the continuous dynamics to restart at
each return to a smaller neighborhood of $e$. Summing the conditional failure probabilities over
these intervals gives the residence bound without accumulating
tracking error over the entire horizon.
Under Assumption~\ref{ass:steps-summable}, the noise and drift errors
vanish at late times, and uniform attraction to $e$ gives convergence
on the event that all returns succeed.
Equation~\eqref{eq:conditional-local-convergence} is an AdamW lock-in
estimate in the sense of \citet{Borkar2002} and \citet{Kamal2010}.
The global result below supplies entry from zero uncorrected moments
and identifies the selected equilibrium.

\subsection{Global equilibrium selection}\label{sec:global-selection}
To obtain entry from the prescribed initial state, we strengthen
Assumption~\ref{ass:local-model} to the whole position space.
\begin{assumptionprime}[Global objective and sampling]\label{ass:model}\leavevmode
\begin{enumerate}[label=(M\arabic*\ensuremath{^\prime}),ref=M\arabic*\ensuremath{^\prime},leftmargin=*]
\item\label{ass:model-regularity} \textbf{Regularity.}
{$F\in C^1(\R^d)$ has locally Lipschitz gradient
$\nabla F:\R^d\to\R^d$, and $S:\R^d\to(0,\infty)^d$ is locally Lipschitz.}
\item\label{ass:model-sampling} \textbf{Sampling.} The samples $\xi_n$ are iid.
The sampled gradient $g(x,\xi)$ is jointly
measurable and finite-valued, and satisfies~\eqref{eq:oracle-moments} for every $x\in\R^d$.
\item\label{ass:model-moment} \textbf{Moment bound.} There exists $p\in(1,2]$ such that
\begin{equation}\label{eq:sampling-moment}
 \sup_{\|x\|\le R}\mathbb E\norm{g(x,\xi)}^{2p}<\infty
 \qquad\text{for every }R>0.
\end{equation}
\end{enumerate}
\end{assumptionprime}
The field $f_\lambda$ is now defined on all of $U$.
Assumption~\ref{ass:model} implies Assumption~\ref{ass:local-model}
on every bounded open set $V$, with the same moment exponent $p$.

Entry and equilibrium selection also use the following conditions on
the objective and memory rates.
Write $\operatorname{Crit}(F)=\{q\in\R^d:\nabla F(q)=0\}$ for the
critical set of $F$.
\begin{assumption}[Long-time conditions]\label{ass:long-time}\leavevmode
\begin{enumerate}[label=(\roman*)]
\item \textbf{Growth of the loss.} $F(x)\to\infty$ as $\|x\|\to\infty$ (coercivity);
\item \textbf{Memory rates.} $0<b\le4a$;
\item \textbf{Local smoothness.} $F\in C^2$ and $S\in C^1$ near
$\operatorname{Crit}(F)$;
\item\label{ass:corank-one} \textbf{Hessian nullity at most one.} The critical points
are isolated, and $\dim\ker\nabla^2F(q)\le1$ for every
$q\in\operatorname{Crit}(F)$;
\item\label{ass:nondegenerate} \textbf{Nondegeneracy.}
$\det\nabla^2F(q)\ne0$ for every $q\in\operatorname{Crit}(F)$.
\end{enumerate}
\end{assumption}
Condition (v) strengthens (iv); both allow saddle points.
When invoked at a single critical point $q$, condition (iii) requires
smoothness only near $q$, and condition (v) requires nondegeneracy only at $q$.
The small-decay thresholds depend only on the fixed problem data.

Retaining the time-dependent coefficients $a/A(t)$ and $b/B(t)$ in
the derivation of Section~\ref{sec:main-residence} gives the bias-corrected
continuous system
\begin{equation}\label{eq:normalized}
\begin{gathered}
 \dot x=-\frac{m}{\varepsilon+\sqrt{v}}-\lambda x,
 \qquad \dot m=\frac a{A(t)}(\nabla F(x)-m),\qquad \dot v=\frac b{B(t)}(S(x)-v),\\
 (x,m,v)(0)=(x_0,\nabla F(x_0),S(x_0)).
 \end{gathered}
\end{equation}
Let $z^\lambda=(x^\lambda,m^\lambda,v^\lambda)$ denote its solution,
which satisfies the equations for $t>0$ and is continuous at $t=0$.
The initial moments follow by taking $t\downarrow0$ in the corrected
continuous averages with zero uncorrected initialization.
Write $\mathcal E_\lambda=\{e\in U:f_\lambda(e)=0\}$ for the full
equilibrium set.
For refinement parameter $\eta$ and decay $\lambda$, $z_n^{\eta,\lambda}$
denotes the stochastic full state after update $n$.
The random path $\bar z^{\eta,\lambda}$ joins consecutive states by
straight lines: it equals $z_n^{\eta,\lambda}$ at $t_n$ and is affine on
each $[t_n,t_{n+1}]$, $n\ge1$.
Thus $\bar z^{\eta,\lambda}$ interpolates the stochastic algorithm,
whereas $z^\lambda$ denotes the deterministic solution of~\eqref{eq:normalized}.

\begin{theorem}[Quantitative residence and global equilibrium selection]
\label{thm:stochastic-residence-convergence}
Under Assumptions~\ref{ass:model} and~\ref{ass:steps-refinement},
suppose Assumption~\ref{ass:long-time}(i)--(iv) holds.
There exist $\Lambda,c>0$, depending only on the fixed problem data,
such that for each fixed $0<\lambda\le\Lambda$, $z^\lambda(t)$ converges
as $t\to\infty$ to a deterministic equilibrium
$e_\lambda=e_\lambda(x_0)\in\mathcal E_\lambda$.
The following estimates hold for sufficiently small $\eta$ and
$\rho_\eta=\eta+d_\eta$.
\begin{enumerate}[label=(\alph*),ref=\thetheorem(\alph*),leftmargin=*]
\item\label{thm:stochastic-residence} \textbf{Logarithmic residence.}
For every $r>0$ there are $T=T(\lambda,r)$ and $C_T$ such that
\begin{equation}\label{eq:stochastic-residence}
 \mathbb P\,\Bigl(\sup_{T\le t\le T+c\log(1/\rho_\eta)}
 \|\bar z^{\eta,\lambda}(t)-e_\lambda\|\ge r\Bigr)
 \le C_T\eta^{(p-1)/2}.
\end{equation}
\item\label{cor:stable-equilibrium-residence} \textbf{Stable residence (polynomial residence).}
If $e_\lambda$ is locally asymptotically stable, for each $r>0$ there
are $T,C_{\lambda,r}$ and smallness thresholds independent of $H$ such that
\begin{equation}\label{eq:stable-equilibrium-residence}
 \mathbb P\,\Bigl(\sup_{T\le t\le T+H}
 \|\bar z^{\eta,\lambda}(t)-e_\lambda\|\ge r\Bigr)
 \le C_{\lambda,r}(1+H)\eta^{p-1},\qquad H\ge1.
\end{equation}
For $H=\eta^{-\kappa}$ with $0<\kappa<p-1$, corresponding to a
polynomial residence window, the failure probability is at most
$2C_{\lambda,r}\eta^{p-1-\kappa}$.
\item\label{thm:stochastic-high-probability-point}
\textbf{Convergence to an equilibrium.}
If, in addition, Assumption~\ref{ass:steps-summable} and
Assumption~\ref{ass:long-time}(v) hold, then
\begin{equation}\label{eq:hp-point-convergence}
 \sup_{0<\lambda\le\Lambda}\mathbb P\,\Bigl(
 \nexists e_\infty\in\mathcal E_\lambda:
 z_n^{\eta,\lambda}\longrightarrow e_\infty\Bigr)
 \le Cs_\eta.
\end{equation}
Here $s_\eta=\sum_{n\ge1}h_n^p$ as in Assumption~\ref{ass:steps-summable}.
The constant $C$ and the smallness thresholds are uniform in $\lambda$;
the limiting equilibrium may depend on the samples.
\item\label{cor:stable-equilibrium-selection}
\textbf{Convergence to the selected equilibrium.}
If, in addition, Assumption~\ref{ass:steps-summable} holds and
$e_\lambda$ is locally asymptotically stable, then
\begin{equation}\label{eq:stable-equilibrium-selection}
 \mathbb P(z_n^{\eta,\lambda}\not\longrightarrow e_\lambda)
 \le C_\lambda s_\eta.
\end{equation}
The constant and smallness thresholds may depend on $\lambda$;
condition (v) is not required.
\end{enumerate}
\end{theorem}
Parts (a) and (b) allow constant learning rates.
The proof of all four parts is in Appendix~\ref{app:proof-theorem2}.
Finite-time tracking brings the stochastic iterates near the equilibrium
selected by the continuous dynamics. If this equilibrium is locally
asymptotically stable, the local return argument of
Theorem~\ref{thm:conditional-local-residence} then gives parts (b) and (d).
Part (a) extends the direct trajectory tracking over a logarithmic
window. Part (c) instead combines confinement and late-time tracking
with a limit-set argument under nondegeneracy.
Failure-probability bounds greater than one are interpreted trivially. Since $s_\eta\to0$, the convergence
probabilities tend to one as $\eta\downarrow0$.

\paragraph{A summable schedule.}
For the moment exponent $p$ in the model assumption, take
$h_n=\eta[1+\eta(n-1)]^{-s}$ with $1/p<s\le1$ and exact rates
$a_n=a$, $b_n=b$. Then $s_\eta=O(\eta^{p-1})$, so the convergence
failure bounds are $O(\eta^{p-1})$ under the corresponding theorem
hypotheses. Appendix~\ref{app:schedule-proof} gives the precise bound,
iteration horizons, and the relation to earlier step-size conditions.

\paragraph{Noise tails determine the horizon.}
The squared-gradient input $g^{\odot2}$ has moment order $p$. For any
finite block $I$ of step indices, $\sum_{k\in I}h_k^p\le\eta^{p-1}\sum_{k\in I}h_k$.
Example~\ref{thm:heavy-tail-sharpness} matches this power scale through
a rare second-moment jump, while Theorem~\ref{thm:bounded-gradient-residence}
gives exponential residence conditional on entry when local gradients
are bounded. Both results concern the full state.

\paragraph{Equilibrium bias.}
Weight decay can shift an AdamW equilibrium away from a critical point
of the loss. Corollary~\ref{cor:branch-and-bias} in
Appendix~\ref{sec:geometry-corollaries} describes the small-decay
shift and stability near nondegenerate critical points; the shift
depends on sampling variance through $S$.

\section{Noise tails, residence, and escape}
\label{sec:stochastic-cycle-illustration}
We compare residence under finite moments and bounded gradients, then
study eventual well entry and illustrate the distinct exit mechanisms.

\subsection{Residence limits under finite moments}\label{sec:finite-moment-residence-limits}

Theorem~\ref{thm:stochastic-residence-convergence}(b) guarantees residence
 over windows of length $\eta^{-\kappa}$ for every $0<\kappa<p-1$.
The next result shows that this exponent range cannot be extended under
 the finite-$2p$-moment assumption alone: for every $p\in(1,2]$, there is
 a model satisfying the assumptions of
Theorem~\ref{thm:stochastic-residence-convergence}(b) whose full-state
residence probability tends to zero whenever $\kappa>p-1$.

\begin{paperexample}[Sharpness of the polynomial residence exponent]
\label{thm:heavy-tail-sharpness}
For every $p\in(1,2]$, there is a symmetric real noise variable $\xi$
with $\mathbb E|\xi|^{2p}<\infty$ and variance
$\sigma^2:=\mathbb E\xi^2>0$ such that the scalar model
$F(x)=x^2/2$, $g(x,\xi)=x+\xi$, $S(x)=x^2+\sigma^2$
satisfies Assumptions~\ref{ass:model} and~\ref{ass:long-time}(i)--(v).
Take $a=b=1$, $\varepsilon>0$, $x_0=0$,
$h_n=\eta$, and $\alpha_n=\beta_n=1-\eta$.
These schedules satisfy Assumption~\ref{ass:steps-refinement}.
For every fixed $\lambda>0$, the continuous trajectory selects the
locally exponentially stable equilibrium $e_\lambda=(0,0,\sigma^2)$.
For every fixed $T,r>0$ and every $\kappa>p-1$,
\begin{equation}\label{eq:heavy-tail-polynomial-limit}
 \lim_{\eta\downarrow0}\mathbb P\,\Bigl(
 \sup_{T\le t\le T+\eta^{-\kappa}}
 \|\bar z^{\eta,\lambda}(t)-e_\lambda\|<r\Bigr)=0.
\end{equation}
\end{paperexample}
The proof is in Appendix~\ref{sec:heavy-tail-proof}.
A sufficiently large gradient sample can make the second-moment estimate
leave the neighborhood even while the position remains close to equilibrium.
Longer windows contain more updates and hence more opportunities for such
an exit. For the constructed noise law, full-state residence has probability
tending to zero on windows of length $\eta^{-\kappa}$ with $\kappa>p-1$.
The construction does not decide the boundary $\kappa=p-1$.

\subsection{Exponential residence with bounded gradients}\label{sec:bounded-gradient-windows}
Exponential residence uses a stronger condition on the sampled gradients.
The resulting estimate supplies the exponential lower bound on the mean
hitting time in Corollary~\ref{cor:mean-hitting-time} below.
Write $\pi_x(x,m,v)=x$ for projection onto the position coordinates.
\begin{assumption}[Bounded sampled gradients]\label{ass:bounded-gradients}
On a specified position set $V\subseteq\R^d$, there is $G>0$ such that
$\|g(x,\xi)\|\le G$ for every $x\in V$, outside one common exceptional
null set in the sampling space.
\end{assumption}
This condition is used only on the set specified in the result.

\begin{theorem}[Exponential residence with bounded local gradients]
\label{thm:bounded-gradient-residence}
Fix $\lambda>0$ and a locally asymptotically stable equilibrium
$e=(x_e,m_e,v_e)\in U$ of $f_\lambda$.
Suppose Assumptions~\ref{ass:local-model} and~\ref{ass:bounded-gradients}
hold on a bounded open neighborhood $V_x$ of $x_e$, and
Assumption~\ref{ass:steps-refinement} holds.
For every $r>0$, there are $\delta\in(0,r)$ and constants
$T_0,C,c,\rho_0>0$ with the following property.
Whenever $\rho_\eta\le\rho_0$, the following bound holds
for every deterministic index $N$ with $t_N\ge T_0$, where
$E_N:=\{\|z_N-e\|\le\delta\}$:
\begin{equation}\label{eq:exponential-local-residence}
 \mathbb P\,\Bigl(
 \sup_{t_N\le t\le t_N+H}\|\bar z(t)-e\|\ge r
 \,\Bigm|\,\mathcal F_N\Bigr)
 \le C(1+H)e^{-c/\eta},\qquad\text{a.s. on }E_N,
\end{equation}
for every $H\ge1$.
The constants and thresholds may depend on $r,e,\lambda$ and the local
model data, but are independent of $N,H$.
\end{theorem}
The proof is in Appendix~\ref{sec:bounded-noise-proof}.
The theorem controls exit after entry. If entry from zero uncorrected
moments fails with probability $\epsilon_{\rm ent}(\eta)$, the total
failure probability is at most $\epsilon_{\rm ent}(\eta)+C(1+H)e^{-c/\eta}$.
Thus, if $\epsilon_{\rm ent}(\eta)\to0$, residence holds with probability
tending to one for $H=e^{c'/\eta}$, $0<c'<c$.

If Assumption~\ref{ass:model} holds, $z^\lambda(t)\to e$, and the sampled
gradients are also bounded on the deterministic position ball used for
the finite-time entry estimate, then
$\epsilon_{\rm ent}(\eta)\le Ce^{-c_{\rm ent}/\eta}$ for some $c_{\rm ent}>0$.
The entry estimate follows from finite-time tracking of $z^\lambda$;
see Appendix~\ref{sec:bounded-noise-proof} for the required ball and entry time.

\subsection{A two-well example}
\label{sec:double-well-model}
\begin{figure}[H]
\centering
\includegraphics[width=0.68\linewidth]{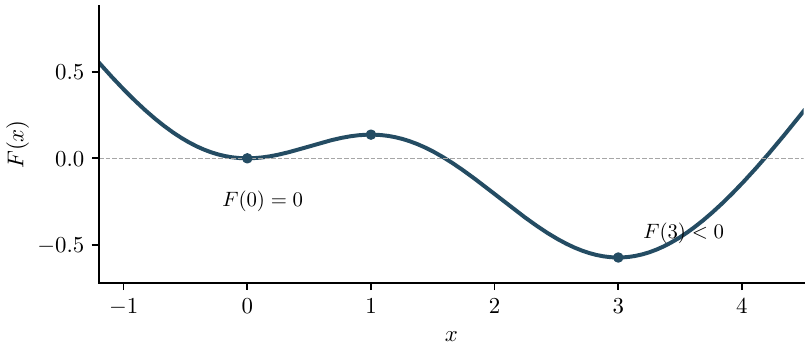}
\caption{The two-well objective: $F(0)=0$, $F(1)\approx0.137$,
and $F(3)\approx-0.574$.}
\label{fig:double-well-objective-shape}
\end{figure}

The objective has a local minimum at $x=0$, a barrier at $x=1$,
and a deeper minimum at $x=3$, as shown in
Figure~\ref{fig:double-well-objective-shape}. Starting at $x_0=0$,
the iterates can remain near the left minimum for a long time before
entering the lower-loss region on the right.

\begin{paperexample}[Eventual entry into a lower-loss region]
\label{ex:double-well-selection}
For $x\in\R$, take
\[
 F(x)=\int_0^x\tanh(s)\tanh(s-1)\tanh(s-3)\,ds.
\]
Use a two-point sampled gradient with
$\mathbb P(g(x,\xi)=\pm2)=(2\pm F'(x))/4$, so that
$\mathbb E g(x,\xi)=F'(x)$.
With $a=b=\varepsilon=1$, $x_0=0$, zero uncorrected moments,
$h_n=\eta$, and $\alpha_n=\beta_n=1-\eta$, Assumptions~\ref{ass:model},
\ref{ass:steps-refinement}, and~\ref{ass:long-time}(i)--(v) hold.
For fixed sufficiently small positive
$\lambda$, the selected equilibrium is $e_\lambda=(0,0,4)$ and is
locally exponentially stable.

\textbf{Eventual entry into the lower-loss region.}
For each fixed sufficiently small $\lambda>0$ and every sufficiently
small $\eta>0$, define the first hitting index by
\begin{equation}\label{eq:double-well-escape}
 \tau_{\rm hit}:=\inf\{n\ge1:x_n>2\} \qquad\text{and}\qquad
 \mathbb P(\tau_{\rm hit}<\infty)=1.
\end{equation}
At this first crossing, $2<x_{\tau_{\rm hit}}<3$ and hence
$F(x_{\tau_{\rm hit}})<0=F(0)$.

Moreover, for every fixed $0<\eta<1$,
\begin{equation}\label{eq:double-well-nonconvergence}
 \mathbb P\,\Bigl(x_n\text{ converges to a finite limit}\Bigr)=0.
\end{equation}
\end{paperexample}
The proof is in Appendix~\ref{sec:double-well-proof}.

\begin{corollary}[Exponential order of the mean hitting time]
\label{cor:mean-hitting-time}
In the two-point model of Example~\ref{ex:double-well-selection}, fix
sufficiently small $\lambda>0$ and set
$T_{\rm hit}^\eta=\eta\tau_{\rm hit}$, with
$\tau_{\rm hit}$ as in~\eqref{eq:double-well-escape}.
There are $0<c_1<c_2$, $C,\eta_0>0$, depending on the fixed model
and $\lambda$, such that for $0<\eta\le\eta_0$,
\begin{equation}\label{eq:mean-hitting-exponential-order}
 e^{c_1/\eta}\le\mathbb E T_{\rm hit}^\eta\le C e^{c_2/\eta}.
\end{equation}
\end{corollary}
The proof is in Appendix~\ref{app:mean-hitting-proof}. 
Both gradient signs recur, whereas a finite position limit would
force $m_n$, then $g_n$, to converge. Long negative-gradient blocks
force well entry uniformly over reachable states. Here $v_n=4$;
Appendix~\ref{sec:smooth-noisy-double-well}
gives a smooth bounded-gradient oracle with random $v_n$ and
positive-probability finite-block hitting. 
In this model, almost-sure eventual escape at each fixed sufficiently small step size coexists with high-probability residence over the growing horizons covered by our bounds as \(\eta\downarrow0\).

\subsection{Numerical illustrations}\label{sec:numerical-illustrations}

\begin{figure}[H]
\centering
\includegraphics[width=\linewidth]{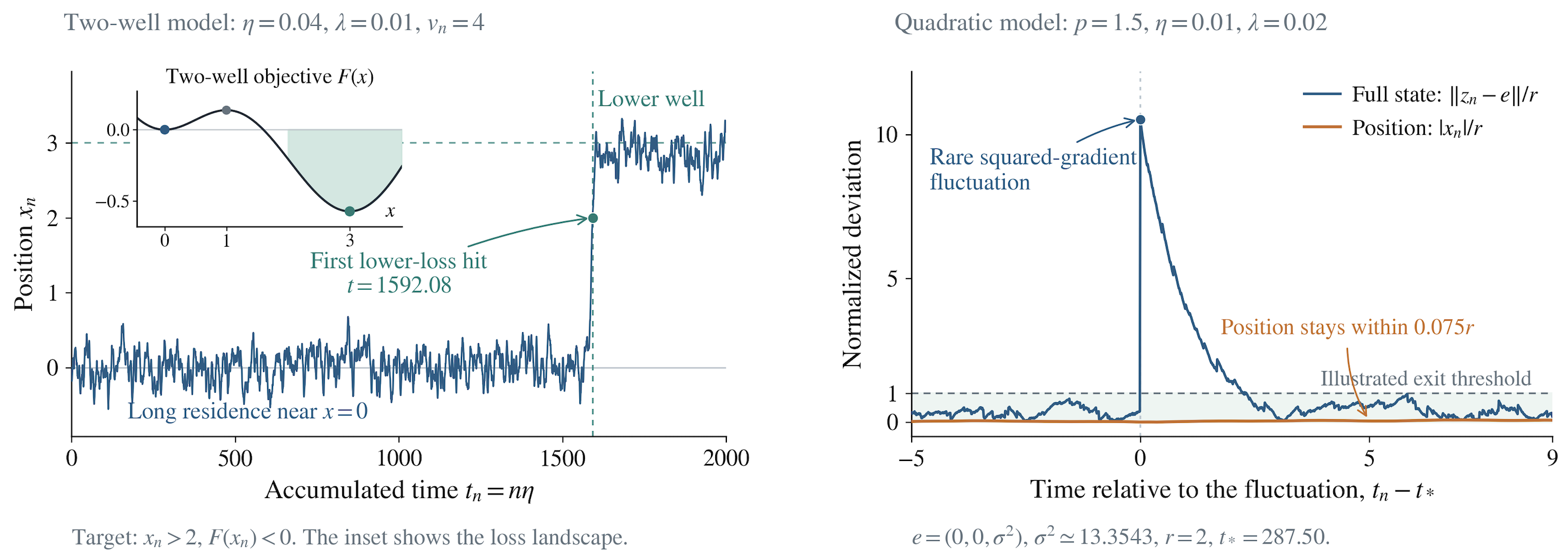}
\vspace{-0.5cm}
\caption{\textbf{Prolonged residence, well entry, and full-state exit.}
\textbf{Left:} The two-well trajectory remains near the initial
equilibrium before entering $\{x>2:F(x)<0\}$; the inset shows the
objective function. \textbf{Right:} A large second-moment fluctuation ends
full-state residence while the position remains close to zero.}
\label{fig:adamw-example}
\end{figure}

Figure~\ref{fig:adamw-example} illustrates the distinction between
well entry and full-state exit. Both simulations use
$a=b=\varepsilon=1$, $x_0=0$, and zero uncorrected moments.
The left panel shows a realization of
Example~\ref{ex:double-well-selection} with $\eta=0.04$ and
$\lambda=0.01$. Its first entry into the lower-loss region occurs
at accumulated time $1592.08$. The right panel shows a realization
of the quadratic model in Example~\ref{thm:heavy-tail-sharpness},
using the noise law of Appendix~\ref{sec:heavy-tail-proof} with
$p=1.5$, $\eta=0.01$, and $\lambda=0.02$. In this panel, time is
measured relative to the selected second-moment fluctuation at
$t_*=287.50$, and the full-state and position deviations are
normalized by the common illustrative radius $r=2$.

\vspace{-0.5cm}

Exit through the moment estimates is distinct from a transition between
optimization wells.

Appendix~\ref{sec:additional-numerical-illustrations} provides
additional two-well trajectory and residence-probability plots.

\subsection{Experiments on regression and language-model adaptation}
\label{sec:practical-experiments}
We examine three consequences of the analysis in data-based optimization:
the distinction between a settled loss and settled parameters, the sensitivity
of the second-moment estimate to gradient tails, and the dependence of
decay-induced equilibrium bias on the sampling law. All experiments use
Algorithm~\ref{alg:adamw} with $\alpha_n=1-ah_n$, $\beta_n=1-bh_n$ and
exact bias correction. 
Appendix~\ref{app:practical-experiments} gives the protocols and additional
diagnostics.

\subsubsection{Schedule-dependent fluctuations in regression}
\label{sec:tabular-experiment}
\begin{figure}[H]
\centering
\includegraphics[width=\linewidth]{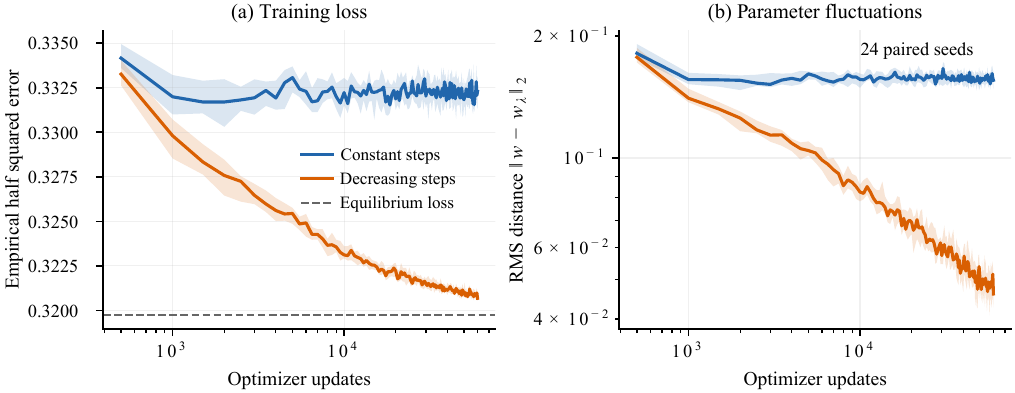}
\caption{\textbf{Loss stabilization and parameter fluctuations in regression.}
\textbf{(a)} Training loss under constant and decreasing steps; the dashed
line is the loss at the computed AdamW equilibrium $w_\lambda$.
\textbf{(b)} RMS parameter distance to that equilibrium.
Curves are medians over 24 seeds and bands are pointwise interquartile
ranges. Each point summarizes a nonoverlapping block of 500 updates.}
\label{fig:practical-tabular}
\end{figure}

We fit a linear predictor to the 1,599 observations in the red-wine quality
dataset of \citet{Cortez2009}, using squared loss, standardized variables,
and an intercept. Across 24 paired seeds, we compare constant steps
$h_n=0.02$ with $h_n=0.02(1+(n-1)/2000)^{-0.7}$ for 60,000 updates,
using minibatches of size 16. Both schedules use $a=5$, $b=1$,
$\varepsilon=0.01$, and $\lambda=0.01$.
Let $w_\lambda$ denote the numerically computed autonomous equilibrium
position, obtained using the exact second moment of the empirical
minibatch gradient.
Figure~\ref{fig:practical-tabular} shows that constant-step training retains
parameter fluctuations after the loss has largely stabilized.
Over the final 12,000 updates, the mean across seeds of the root-mean-square
(RMS) distance to $w_\lambda$ is $0.15795$ for constant steps and $0.04998$
for decreasing steps, a reduction of $68.4\%$. The paired-bootstrap
$95\%$ interval for the ratio is $[0.3129,0.3197]$.
The observation is consistent with the distinction in
Theorems~\ref{thm:conditional-local-residence} and
\ref{thm:stochastic-residence-convergence} between residence at constant
steps and convergence under additional schedule conditions: a nearly
stationary loss trace alone does not establish that the parameters converge.

\subsubsection{Moment sensitivity in a neural network}
\label{sec:neural-experiment}
\begin{figure}[htbp!]
\centering
\includegraphics[width=\linewidth]{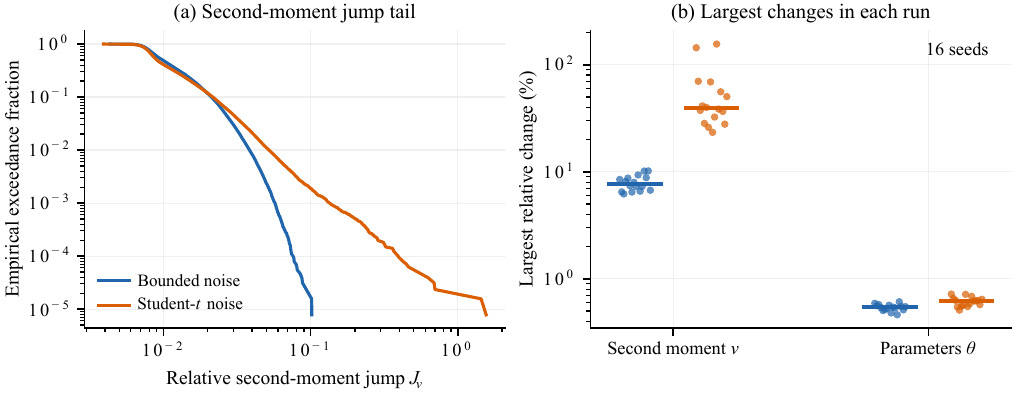}
\caption{\textbf{Gradient tails and optimizer-moment fluctuations.}
The two label-noise laws have equal mean and variance.
\textbf{(a)} Empirical exceedance fractions of $J_v$, using all 128,000
observed updates per law. \textbf{(b)} Each seed's maximum $J_v$ and
$J_\theta$ over its observation window; horizontal segments mark medians.}
\label{fig:practical-neural}
\end{figure}

We train an $11\to16\to1$ tanh network on the red-wine dataset with
constant steps, comparing two label-noise laws across 16 paired runs:
equiprobable values $\{-1,1\}$ and variance-one Student-$t$ noise with
3.5 degrees of freedom. The laws give the same expected gradient and
gradient second moment at each fixed parameter, while the Student-$t$
law satisfies the moment condition at $p=1.5$.
For network parameters $\theta_n$, define the relative increments
\mbox{$J_v(n)=\|v_{n+1}-v_n\|_2/\|v_n\|_2$} and
\mbox{$J_\theta(n)=\|\theta_{n+1}-\theta_n\|_2/\|\theta_n\|_2$}.
In Figure~\ref{fig:practical-neural}, replacing bounded noise with
Student-$t$ noise raises the median seedwise maximum $J_v$ from
$7.69\%$ to $39.20\%$, whereas the corresponding $J_\theta$ statistic
increases only from $0.542\%$ to $0.623\%$.
This contrast supports the mechanism in
Example~\ref{thm:heavy-tail-sharpness}: gradient tails can disturb the
moment state much more strongly than the parameters.
The protocol is given in Appendix~\ref{app:neural-protocol}.

\subsubsection{Sampling-dependent bias in a pretrained language model}
\label{sec:language-experiment}
\begin{figure}[htbp!]
\centering
\includegraphics[width=\linewidth]{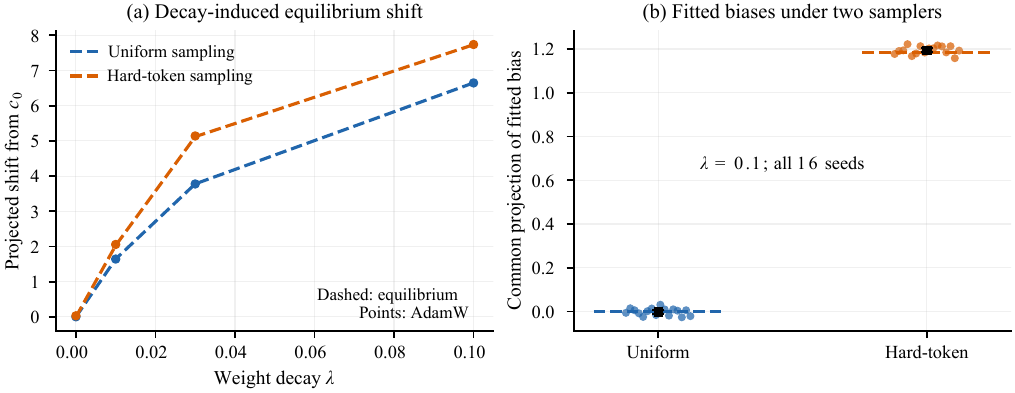}
\caption{\textbf{Sampling-dependent equilibrium bias with an unchanged objective.}
\textbf{(a)} Predicted equilibrium displacement from the common zero-decay
optimum $c_0$ and stochastic estimates projected onto the corresponding
displacement direction.
\textbf{(b)} All 16 tail estimates per sampler at $\lambda=0.1$, projected
onto the common direction joining the two predicted equilibria.
Dashed references in (b) are the equilibrium predictions; black squares
are seed means. Error bars are pointwise $95\%$ normal intervals across
seeds.}
\label{fig:practical-language}
\end{figure}

We adapt 16 output-logit offsets in frozen GPT-2 medium
\citep{Radford2019} on a fixed WikiText-2 slice \citep{Merity2017},
applying weight decay to the offsets. We compare uniform sampling with
sampling biased toward high-loss examples, using importance correction
to preserve the expected objective and gradient while changing the
gradient second moment. Across 16 seeds with decreasing steps,
Figure~\ref{fig:practical-language} shows that the fitted offsets approach
different predicted equilibria under the two sampling laws when
$\lambda>0$. At $\lambda=0.1$, the Euclidean separation between the
seed-averaged tail estimates is $1.1962$, compared with the predicted
$1.1859$; each mean is within $0.027$ of its corresponding equilibrium.
This agreement supports the sampling-law dependence of decay-induced
bias described in Corollary~\ref{cor:branch-and-bias}: changing the
gradient second moment shifts the AdamW equilibrium even when the loss
is unchanged. The predictions use the full equilibrium equation
\eqref{eq:adamw-equilibrium-set}; Appendix~\ref{app:language-protocol}
gives the protocol and control diagnostics.

\section{Conclusion}
Stochastic AdamW can remain near an equilibrium for a long time
without converging. In the coupled-memory regime, finite gradient
moments give polynomial residence guarantees, while bounded local
gradients permit exponential horizons. Under the stated entry and
equilibrium hypotheses, summable step powers and convergent memory
rates yield high-probability convergence. The two-well example shows
that constant steps permit eventual lower-loss entry after a long wait.
The experiments illustrate complementary effects: decreasing steps
reduce parameter fluctuations, heavier gradient tails produce larger
moment disturbances, and changing the sampling law shifts the
decay-induced equilibrium even when the objective is unchanged.

\FloatBarrier
\bibliography{references}

\clearpage
\appendix

\section*{Guide to the proofs}
Appendix~\ref{app:auxiliary-proofs} establishes the shared auxiliary estimates.
The proofs in Appendices~\ref{app:conditional-local-proof}--\ref{app:mean-hitting-proof}
follow the order of the main results.
The schedule and equilibrium-bias extensions are stated and proved in
Appendices~\ref{app:schedule-proof}--\ref{sec:geometry-corollaries}.
Appendix~\ref{app:practical-experiments} gives the experimental protocols
and additional diagnostics for Section~\ref{sec:practical-experiments}.
\begin{itemize}[leftmargin=*,itemsep=4pt,parsep=0pt]
\item Shared auxiliary estimates: Appendix~\ref{app:auxiliary-proofs}, p.~\pageref{app:auxiliary-proofs}.
\item Theorem~\ref{thm:conditional-local-residence}: Appendix~\ref{app:conditional-local-proof}, p.~\pageref{app:conditional-local-proof}.
\item Theorem~\ref{thm:stochastic-residence-convergence}: Appendix~\ref{app:proof-theorem2}, p.~\pageref{app:proof-theorem2}.
\item Example~\ref{thm:heavy-tail-sharpness}: Appendix~\ref{sec:heavy-tail-proof}, p.~\pageref{sec:heavy-tail-proof}.
\item Theorem~\ref{thm:bounded-gradient-residence}: Appendix~\ref{sec:bounded-noise-proof}, p.~\pageref{sec:bounded-noise-proof}.
\item Example~\ref{ex:double-well-selection}: Appendix~\ref{sec:double-well-proof}, p.~\pageref{sec:double-well-proof}.
\item Corollary~\ref{cor:mean-hitting-time}: Appendix~\ref{app:mean-hitting-proof}, p.~\pageref{app:mean-hitting-proof}.
\item Corollary~\ref{cor:explicit-schedule}: Appendix~\ref{app:schedule-proof}, p.~\pageref{app:schedule-proof}.
\item Corollary~\ref{cor:branch-and-bias}: Appendix~\ref{sec:geometry-corollaries}, p.~\pageref{sec:geometry-corollaries}.
\end{itemize}
All four parts of Theorem~\ref{thm:stochastic-residence-convergence}
are collected in Appendix~\ref{app:proof-theorem2}.
For a nonempty set $A$, write
$\operatorname{dist}(z,A)=\inf_{w\in A}\|z-w\|$.
When $\eta$ and $\lambda$ are fixed in a proof, we omit their superscripts
from the iterates and interpolations. We write $\Phi_\lambda(t,z)$ for
the solution at time $t$ of $\dot y=f_\lambda(y)$ with $y(0)=z$,
whenever it exists; Appendix~\ref{sec:equilibrium-stability} gives the
continuous-time setup and stability definitions.

\section{Proof of the auxiliary estimates}
\label{app:auxiliary-proofs}\label{sec:stochastic-approximation}
These shared results support the proofs in the subsequent appendices.
We first record the
continuous-time inputs, then derive the stochastic approximation and
prove the stopped-noise, return, and confinement estimates.
The main proof of each result links to the specific lemmas it uses.

\subsection{Continuous-time dynamics and deterministic inputs}
\label{sec:continuous-tools}\label{sec:discrete}

We recall the continuous system and deterministic results of
\citet{WangNing2026}. Appendix~\ref{sec:ode-derivation} derives the
system from the stochastic recursion.

\subsubsection{The continuous AdamW system}\label{sec:continuous-model}
Recall the bias-corrected system~\eqref{eq:normalized} from
Section~\ref{sec:global-selection}, with the correction factors
in~\eqref{eq:correction-factors}. Its equivalent uncorrected form is
\begin{equation}\label{eq:uncorrected-continuous}
\begin{gathered}
 \dot x=-\frac{\widetilde m/A(t)}{\varepsilon+\sqrt{\widetilde v/B(t)}}-\lambda x,
 \quad \dot{\widetilde m}=a(\nabla F(x)-\widetilde m),\qquad \dot{\widetilde v}=b(S(x)-\widetilde v),\\
 (x,\widetilde m,\widetilde v)(0)=(x_0,0,0).
 \end{gathered}
\end{equation}
Both systems are understood for $t>0$, with solutions continuous
at $t=0$. They are equivalent under the change of variables
\[
 \widetilde m(t)=A(t)m(t)\qquad\text{and}\qquad
 \widetilde v(t)=B(t)v(t).
\]
The corrected initial values follow from zero uncorrected moments;
Section~\ref{sec:ode-derivation} gives the calculation.
The following result ensures that the trajectory $z^\lambda$ is globally defined.
\begin{citedlemma}{Global well-posedness}{\citealp[Theorem~1]{WangNing2026}}
\label{thm:adamw-wp}
{Assume $S_i(x)\ge(\partial_iF(x))^2$ for every $x$ and $i$.}
{Suppose $\nabla F:\R^d\to\R^d$ is locally Lipschitz and
$\sqrt S:\R^d\to[0,\infty)^d$ is locally Lipschitz.}
{Then} for every $x_0\in\R^d$, system~\eqref{eq:normalized} has a unique
global continuous solution $z=(x,m,v)$ with
$z(0)=(x_0,\nabla F(x_0),S(x_0))$ and $v\ge0$.
Moreover, $z\in C^1((0,\infty))$ and $x\in C^1([0,\infty))$.
\end{citedlemma}

Since $S_i(x)>0$ for every $x$
and $i$, its moment coordinates satisfy $v_i^\lambda(t)>0$ for
$t\ge0$. Hence $z^\lambda(t)\in U$.

\subsubsection{Equilibria and stability}\label{sec:equilibrium-stability}
As $t\to\infty$, $A(t),B(t)\to1$, yielding the autonomous field
introduced in Section~\ref{sec:main-residence}. For a state $z=(x,m,v)$,
this field extends to $\R^d\times\R^d\times[0,\infty)^d$ as
\begin{equation}\label{eq:auto}
 f_\lambda(z)=
 \begin{pmatrix}
  -m/(\varepsilon+\sqrt v)-\lambda x\\
  a(\nabla F(x)-m)\\
  b(S(x)-v)
 \end{pmatrix}\qquad\text{and}\qquad \dot z=f_\lambda(z).
\end{equation}
On the state space $U$ with strictly positive second moments,
let $\Phi_\lambda(t,z)$ denote the value at time $t$
of the solution to
\[
 \dot y(s)=f_\lambda(y(s))\qquad\text{and}\qquad y(0)=z,
\]
whenever this solution exists. This solution map is the \emph{flow} of
$f_\lambda$.

With $\diag$ denoting the diagonal
matrix formed from its listed entries, set
\begin{equation}\label{eq:adamw-equilibrium-set}
\begin{gathered}
 D(x)=\diag(\varepsilon+\sqrt{S_i(x)}),\qquad
 E_\lambda=\Bigl\{x:\nabla F(x)+\lambda D(x)x=0\Bigr\},\\
 \mathcal E_\lambda=\Bigl\{(x,\nabla F(x),S(x)):x\in E_\lambda\Bigr\}.
\end{gathered}
\end{equation}
At zero decay, $E_0=\operatorname{Crit}(F)$.
Positivity of $S_i$ gives $\mathcal E_\lambda\subset U$.
For $z=(x,m,v)$, the equilibrium condition is
\[
 f_\lambda(z)=0
 \quad\Longleftrightarrow\quad
 \begin{cases}
 m=\nabla F(x),\\
 v=S(x),\\
 \nabla F(x)+\lambda D(x)x=0.
 \end{cases}
\]
Thus the equilibria are exactly $\mathcal E_\lambda$ in
\eqref{eq:adamw-equilibrium-set}.

For each fixed choice of step sizes and memory parameters satisfying
Assumptions~\ref{ass:steps-refinement} and~\ref{ass:steps-summable},
$t_n\to\infty$, $a_n\to a$, $b_n\to b$, and $A_n,B_n\to1$.
For $n\ge1$ and $t_n\le t\le t_{n+1}$, the affine interpolation satisfies
\[
 \bar z(t)=z_n+\frac{t-t_n}{h_{n+1}}(z_{n+1}-z_n).
\]
On the confinement event constructed in the proof of
Lemma~\ref{lem:confinement-and-tracking}, the interpolated path $\bar z$
satisfies~\eqref{eq:late-flow-tracking}. Thus, for each fixed $H>0$,
the path on $[t,t+H]$ approaches the solution of $\dot z=f_\lambda(z)$
started at $\bar z(t)$ as $t\to\infty$.

\paragraph{Local asymptotic stability}
An equilibrium $e\in\mathcal E_\lambda$ is \emph{locally asymptotically
stable} if it satisfies both conditions below. These concern perturbations
of the full state $(x,m,v)$ and are required in
Theorem~\ref{thm:stochastic-residence-convergence}(b) and (d):
\begin{enumerate}[label=(\alph*)]
\item \textbf{Stability.} For every $r>0$, there is $\delta>0$ such that
\[
 z\in U,\quad \|z-e\|<\delta
 \quad\Longrightarrow\quad
 \|\Phi_\lambda(t,z)-e\|<r\quad\text{for all }t\ge0,
\]
with $\Phi_\lambda(t,z)$ defined for all $t\ge0$.
\item \textbf{Attraction.} There is $\delta_0>0$ such that
\[
 z\in U,\quad \|z-e\|<\delta_0
 \quad\Longrightarrow\quad
 \lim_{t\to\infty}\Phi_\lambda(t,z)=e,
\]
with $\Phi_\lambda(t,z)$ defined for all $t\ge0$.
\end{enumerate}

\begin{citedlemma}{Equilibrium convergence}{\citealp[Theorem~4]{WangNing2026}}
\label{thm:continuous-entrance-convergence}
For system~\eqref{eq:normalized} with the moment relation
\eqref{eq:moment-domination}, assume the regularity condition
(\ref{ass:model-regularity}) and
Assumption~\ref{ass:long-time}(i)--(iv).
There exists $\Lambda>0$ such that, for every fixed
$0<\lambda\le\Lambda$, the continuous solution with initial value
$z^\lambda(0)=(x_0,\nabla F(x_0),S(x_0))$ converges to a deterministic
equilibrium:
\[
 z^\lambda(t)\longrightarrow e_\lambda\in\mathcal E_\lambda
 \qquad(t\to\infty).
\]
\end{citedlemma}
This is the equilibrium appearing in
Theorem~\ref{thm:stochastic-residence-convergence}(a), (b), and (d).

\subsubsection{Small-decay trapping}
\begin{citedlemma}{Small-decay trapping}{\citealp[Lemma~C.3]{WangNing2026}}
\label{lem:finite-time-trap}
For the corrected system~\eqref{eq:normalized} with the moment relation
\eqref{eq:moment-domination}, assume the regularity condition (\ref{ass:model-regularity}),
Assumption~\ref{ass:long-time}(i)--(ii), and that
$F(\operatorname{Crit}(F))$ has empty interior. There are compact
sets $B,K\subset U$ with $B\subset\operatorname{int}K$.
Write $\Phi_0(t,B):=\{\Phi_0(t,z):z\in B\}$ for the image of $B$
under the zero-decay flow, and use a superscript $c$ to denote set
complements. Then:
\begin{enumerate}[label=(\alph*),leftmargin=*]
\item \textbf{Return.} {The set $B$ is positively invariant under $f_0$, and}
\begin{equation}\label{eq:finite-time-inward}
 \Phi_0(t,B)\Subset\operatorname{int}B\qquad(t>0).
\end{equation}
\item \textbf{Entry into the trapping region.} For every sufficiently large $T$, there is
$\Lambda_0>0$ such that
\[
 \inf_{0\le\lambda\le\Lambda_0}
       \operatorname{dist}(z^\lambda(T),B^c)>0\qquad\text{and}\qquad
 z^\lambda(t)\in K\quad(t\ge T,\ 0\le\lambda\le\Lambda_0).
\]
Moreover, $\{z^\lambda(t):t\ge0,\ 0\le\lambda\le\Lambda_0\}$
has compact closure in $U$.
\end{enumerate}
The sets $B,K$ depend only on $F,S,a,b,\varepsilon$ and $x_0$;
the threshold $\Lambda_0$ may also depend on $T$.
\end{citedlemma}

\paragraph{Common trapping and entry margins.}
Translate $F$ by a constant so that $F\ge0$, and write
\[
 V(x,m,v)=F(x)+\frac1{2a}\sum_i\frac{m_i^2}{\varepsilon+\sqrt{v_i}}.
\]
Put $d_i=\varepsilon+\sqrt{v_i}$ for each coordinate $i$.
Along the zero-decay autonomous flow, direct differentiation gives
\[
 \dot V=-\sum_i\frac{m_i^2}{d_i}
 \left(1-\frac{b\sqrt{v_i}}{4ad_i}
             +\frac{bS_i(x)}{4a\sqrt{v_i}d_i}\right)
 \le-\sum_i\frac{\varepsilon m_i^2}{d_i^2}.
\]
This inequality remains valid at $b=4a$ because $\varepsilon>0$.
Choose a noncritical level $c$ larger than $V$ on the compact
zero-decay corrected trajectory (the latter compactness is supplied
by \citealp[Lemma~C.1]{WangNing2026}). With $X=\{x:F(x)\le c\}$, choose
$0<\ell<\min_{X,i}S_i$ and $u>\max_{X,i}S_i$, and put
\[
 B=\Bigl\{V\le c,\ \ell\le v_i\le u\text{ for all }i\Bigr\}.
\]
Coercivity and the energy term bound $x$ and $m$, so $B\Subset U$.
The second-moment equation is strictly inward on its two faces.
Equality $V(\Phi_0(t,z))=c$ for $z\in B$, $t>0$, would force
$m\equiv0$, then $\nabla F(x)=0$ and $F(x)=c$, a contradiction.
Thus $\Phi_0(t,B)\Subset\operatorname{int}B$ for every fixed $t>0$.

Choose any compact neighborhood $K\Subset U$ of $B$. The two
positive margins
$\operatorname{dist}(B,K^c)$ and
$\operatorname{dist}(\Phi_0(1,B),B^c)$ allow a fixed tracking
error on every unit block. Gr\"onwall's inequality up to the first
exit proves that a perturbation smaller than this tolerance cannot
leave $K$ and returns to $B$. The corrected field differs from $f_0$
on $K$ by at most $C_K(\lambda+e^{-at}+e^{-bt})$.
After fixing a sufficiently large $T$, finite-time continuous
dependence on $\lambda$ supplies a common positive entry margin at
$T$; reducing $\lambda$ then permits indefinite block repetition.
The stochastic proof uses these same margins with stopped noise
estimates.

\subsection{Derivation from the recursion with varying step sizes}
\label{sec:ode-derivation}

We use the accumulated time $t_n$ and couple the memory parameters
to the steps through~\eqref{eq:variable-memory-rates}. Under the grid
refinement~\eqref{eq:grid-refinement}, each update spans $h_{n+1}$ units
of time, while $\varepsilon$ and $\lambda$ stay fixed.

\subsubsection{Convergence of the bias-correction factors}
Under~\eqref{eq:grid-refinement}, for every fixed $T>0$,
\[
 \sup_{n:t_n\le T}
 \bigl(|A_n-A(t_n)|+|B_n-B(t_n)|\bigr)
 \longrightarrow0\qquad(\eta\downarrow0),
\]
with $A,B$ from~\eqref{eq:correction-factors}.

By~\eqref{eq:grid-refinement}, there is $M>0$ such that
$0<a_k\le M$ for all $k$ on sufficiently fine grids. Taking
$\eta\le1/(2M)$ gives $0\le a_kh_k\le1/2$, so every factor in
\[
 1-A_n=\prod_{k=1}^n(1-a_kh_k)
\]
is positive. For $0\le u\le1/2$,
\[
 |\log(1-u)+u|=\int_0^u\frac{s}{1-s}\,ds\le u^2.
\]
Applying this bound with $u=a_kh_k$ gives, for every $k$,
\[
 \log(1-a_kh_k)=-a_kh_k+r_k\qquad\text{and}\qquad |r_k|\le a_k^2h_k^2\le M^2h_k^2.
\]
Taking logarithms of the product and summing these identities yields
\begin{align*}
\begin{gathered}
 \log(1-A_n)
 =\sum_{k=1}^n\log(1-a_kh_k)
 =-\sum_{k=1}^n a_kh_k+R_n,\\
 R_n:=\sum_{k=1}^n r_k,\qquad
 |R_n|\le\sum_{k=1}^n|r_k|\le M^2\sum_{k=1}^n h_k^2.
 \end{gathered}
\end{align*}
Thus the remainder is $O(\sum_{k=1}^n h_k^2)$, with a constant
independent of $n$ and of sufficiently small $\eta$.
For $t_n\le T$, the bounds $0<h_k\le\eta$ and the identity
$t_n=\sum_{k=1}^n h_k$ give
\[
 \sum_{k=1}^n h_k^2
 \le\eta\sum_{k=1}^n h_k
 =\eta t_n\le\eta T.
\]
Similarly, writing $at_n=\sum_{k=1}^n ah_k$ and applying the
triangle inequality gives
\[
\begin{aligned}
 \left|\sum_{k=1}^n a_kh_k-at_n\right|
 &=\left|\sum_{k=1}^n(a_k-a)h_k\right|
 \le\sum_{k=1}^n|a_k-a|h_k\\
 &\le\left(\sup_{k\ge1}|a_k-a|\right)\sum_{k=1}^n h_k
 \le T\sup_{k\ge1}|a_k-a|.
 \end{aligned}
\]
Consequently,
\[
 \sup_{n:t_n\le T}|\log(1-A_n)+at_n|
 \le M^2\eta T+T\sup_k|a_k-a|\longrightarrow0.
\]
Since $|e^u-e^v|\le|u-v|$ for $u,v\le0$, exponentiating gives
$A_n-A(t_n)\to0$ uniformly for $t_n\le T$. The same argument gives
$B_n-B(t_n)\to0$.

\subsubsection{Identification of the continuous drift}
For $n\ge1$, the bias-corrected moment estimates satisfy the exact identities
\[
m_{n+1}-m_n=\frac{1-\alpha_{n+1}}{A_{n+1}}(g_{n+1}-m_n)\qquad\text{and}\qquad
 v_{n+1}-v_n=\frac{1-\beta_{n+1}}{B_{n+1}}(g_{n+1}^{\odot2}-v_n).
\]
Taking conditional expectations given the sampling history $\mathcal F_n$
and dividing by the elapsed time gives
\begin{align*}
\begin{gathered}
 \frac{\mathbb E[m_{n+1}-m_n\mid\mathcal F_n]}{h_{n+1}}
 =\frac{a_{n+1}}{A_{n+1}}(\nabla F(x_n)-m_n),\\
 \frac{\mathbb E[v_{n+1}-v_n\mid\mathcal F_n]}{h_{n+1}}
 =\frac{b_{n+1}}{B_{n+1}}(S(x_n)-v_n).
 \end{gathered}
\end{align*}
The position update likewise satisfies
\[
 \frac{x_{n+1}-x_n}{h_{n+1}}
 =-\frac{m_{n+1}}{\varepsilon+\sqrt{v_{n+1}}}-\lambda x_n.
\]
The limiting moment coefficients are $a/A(t)$ and $b/B(t)$,
which identifies~\eqref{eq:normalized}. Appendix~\ref{sec:quantitative-entrance-proof}
justifies this approximation by controlling sampling fluctuations and
the use of updated moments in the position ratio.

\subsubsection{Initial values from zero uncorrected moment estimates}
Along a continuous position path with $x(0)=x_0$, zero initialization
of the uncorrected moments gives
\[
\widetilde m(t)=a\int_0^t e^{-a(t-s)}\nabla F(x(s))\,ds\qquad\text{and}\qquad
 \widetilde v(t)=b\int_0^t e^{-b(t-s)}S(x(s))\,ds.
\]
The bias-corrected moment estimates satisfy
$m(t)=\widetilde m(t)/A(t)$ and $v(t)=\widetilde v(t)/B(t)$ for $t>0$.
Continuity of
$\nabla F(x(s))$ and $S(x(s))$ at $s=0$ gives, as $t\downarrow0$,
\[
\begin{gathered}
m(t)=\frac{at\nabla F(x_0)+o(t)}{at+o(t)}\longrightarrow\nabla F(x_0),\\
v(t)=\frac{btS(x_0)+o(t)}{bt+o(t)}\longrightarrow S(x_0).
\end{gathered}
\]
These right limits give the initial value stated in
Section~\ref{sec:continuous-model}.

\subsection{Proof of Proposition~\ref{thm:bounded-interval-tracking} and its supporting estimates}
\label{sec:bounded-interval-statement}
\label{sec:bounded-interval-proof}\label{sec:quantitative-entrance}
\label{sec:residence-basic-estimates}\label{app:lemma-proofs}
Let $\overline x$ be the continuous path obtained by linearly
interpolating the positions $x_n$ at times $t_n$, for $n\ge0$.
The path $\bar z$ is defined for $t\ge t_1$. Its first bias-corrected
moment estimates come from a single sample and remain random as the
step sizes shrink. Full-state tracking is therefore stated on
$[\tau,T]$, with $0<\tau<T<\infty$; position is controlled separately
near zero.

\begin{proposition}[Tracking on bounded time intervals]
\label{thm:bounded-interval-tracking}
Under Assumptions~\ref{ass:model} and~\ref{ass:steps-refinement},
for every $0<\tau<T$, $r>0$, and $0\le\Lambda<\infty$,
\begin{equation}\label{eq:bounded-interval-tracking}
 \lim_{\eta\downarrow0}\mathbb P\,\Bigl(
  \sup_{\tau\le t\le T}\|\bar z^{\eta,\lambda}(t)-z^\lambda(t)\|<r
 \Bigr)=1.
\end{equation}
The approximation holds uniformly for $0\le\lambda\le\Lambda$.
\end{proposition}
The proof is at the end of Appendix~\ref{sec:quantitative-entrance-proof}.
The specialization $h_n=\eta$, $\alpha_n=\alpha_\eta$,
$\beta_n=\beta_\eta$ is the AdamW counterpart of
\citep[Theorem~4.3]{BB2021}.

\subsubsection{Weights of the moment estimates and pathwise position bounds}
\label{sec:pathwise-position-proof}
For grid entry times, write $N_\eta(t)=\min\{n:t_n\ge t\}$.
Comparing the positive weights of the two moment estimates gives a bound on
the adaptive direction that is uniform over sample paths.

\begin{lemma}[Pathwise position control]
\label{lem:pathwise-position-control}
Under Assumptions~\ref{ass:model} and~\ref{ass:steps-refinement},
fix $0<T<\infty$ and
$0\le\Lambda<\infty$. There are $C_T,\eta_0>0$ such that, for
$0<\eta\le\eta_0$, $0\le\lambda\le\Lambda$, and every sample path,
\[
 \sup_{1\le n\le N_\eta(T)}
 \left\|\frac{m_n}{\varepsilon+\sqrt{v_n}}\right\|\le C_T.
\]
The position interpolation satisfies
\[
 \sup_{0\le t\le T}\|\overline x^{\eta,\lambda}(t)\|\le C_T\qquad\text{and}\qquad
 \|\overline x^{\eta,\lambda}(t)-\overline x^{\eta,\lambda}(u)\|
 \le C_T|t-u|\quad(0\le t,u\le T).
\]
The continuous position paths $x^\lambda$ satisfy the same bounds
after increasing $C_T$.
\end{lemma}

\begin{proof}
The proof proceeds in four steps: we expand the moment estimates,
compare their weights, bound the discrete adaptive direction and position,
and establish the corresponding bounds for the continuous trajectory.

\smallskip
\noindent\textbf{Step 1. Expansion of the moment estimates.}
Write $c_k=a_k$ or $b_k$ when $c=a$ or $b$, respectively, and put
$P_n^c=\prod_{k\le n}(1-c_kh_k)$.
Thus $P_n^a=1-A_n$ and $P_n^b=1-B_n$.
For small $\eta$, we have $a_k\in[a/2,2a]$, $b_k\in[b/2,2b]$,
all memory factors lie in $[1/2,1)$, and $\Lambda\eta\le1$.
The positive constants $C_T,c_T$ may change from line to line and
depend on $T$, $\Lambda$, and the fixed model data, but are uniform
for sufficiently small $\eta$ and $0\le\lambda\le\Lambda$.

The first-moment recursion is
\[
 \widetilde m_n=(1-a_nh_n)\widetilde m_{n-1}+a_nh_ng_n\qquad\text{and}\qquad \widetilde m_0=0.
\]
Expanding this recursion gives
\[
 \widetilde m_n=\sum_{k=1}^n
 a_kh_k\prod_{j=k+1}^n(1-a_jh_j)\,g_k.
\]
The same expansion for the second moment gives
\[
 \widetilde v_n=\sum_{k=1}^n
 b_kh_k\prod_{j=k+1}^n(1-b_jh_j)\,g_k^{\odot2}.
\]
Dividing by $A_n=1-P_n^a$ and $B_n=1-P_n^b$, respectively, yields
\[
 m_n=\sum_{k=1}^n w^a_{n,k}g_k\qquad\text{and}\qquad
 v_n=\sum_{k=1}^n w^b_{n,k}g_k^{\odot2},
\]
where
\[
 w^c_{n,k}=\frac{c_kh_k\prod_{j=k+1}^n(1-c_jh_j)}{1-P_n^c},
 \qquad c\in\{a,b\},\quad 1\le k\le n.
\]
Here and below, an empty product equals one.
To verify that the weights sum to one, we use
\[
 c_kh_k\prod_{j=k+1}^n(1-c_jh_j)
 =\prod_{j=k+1}^n(1-c_jh_j)
  -\prod_{j=k}^n(1-c_jh_j).
\]
Summing over $k=1,\ldots,n$, the intermediate products cancel, leaving
\[
 \begin{aligned}
 \sum_{k=1}^n c_kh_k\prod_{j=k+1}^n(1-c_jh_j)
 &=\sum_{k=1}^n\left[
   \prod_{j=k+1}^n(1-c_jh_j)-\prod_{j=k}^n(1-c_jh_j)\right]\\
 &=1-\prod_{j=1}^n(1-c_jh_j)=1-P_n^c.
 \end{aligned}
\]
Dividing by $1-P_n^c>0$ therefore gives
\[
 \sum_{k=1}^n w^c_{n,k}
 =\frac{1-P_n^c}{1-P_n^c}=1.
\]
\smallskip
\noindent\textbf{Step 2. Relative bounds for the weights.}
We show that both sets of weights are comparable to $h_k/t_n$ on
bounded time intervals. Since $c_k\in[c/2,2c]$, the inequalities
$e^{-2c_kh_k}\le1-c_kh_k\le e^{-c_kh_k}$ give
\[
 e^{-4ct_n}\le P_n^c\le e^{-ct_n/2}\qquad\text{and}\qquad
 \ell_{c,T}t_n\le1-P_n^c\le4ct_n\quad(t_n\le T+2),
\]
where $\ell_{c,T}=(1-e^{-c(T+2)/2})/(T+2)>0$.
Indeed, $1-P_n^c\le1-e^{-4ct_n}\le4ct_n$, while concavity of
$t\mapsto1-e^{-ct/2}$ gives
$1-P_n^c\ge1-e^{-ct_n/2}\ge\ell_{c,T}t_n$ on $[0,T+2]$.
The product from $k+1$ to $n$ lies between $e^{-4c(T+2)}$ and one.
Substituting these bounds into the weight formula gives
\[
 \frac{e^{-4c(T+2)}}8\frac{h_k}{t_n}
 \le w^c_{n,k}\le\frac{2c}{\ell_{c,T}}\frac{h_k}{t_n}.
\]
In particular, $w^a_{n,k}\le C_T h_k/t_n$ and
$w^b_{n,k}\ge c_T h_k/t_n$, including when $n=1$. Hence
\[
 \sum_{k\le n}\frac{(w^a_{n,k})^2}{w^b_{n,k}}
 \le \frac{C_T^2}{c_T}\sum_{k\le n}\frac{h_k}{t_n}
 =\frac{C_T^2}{c_T},
\]
since $t_n=\sum_{k\le n}h_k$.

\smallskip
\noindent\textbf{Step 3. Bounds on the adaptive direction and position.}
For each coordinate $i$, write
\[
 m_{n,i}=\sum_{k=1}^n
 \frac{w^a_{n,k}}{\sqrt{w^b_{n,k}}}
 \bigl(\sqrt{w^b_{n,k}}\,g_{k,i}\bigr).
\]
Cauchy--Schwarz and $v_{n,i}=\sum_{k=1}^n w^b_{n,k}g_{k,i}^2$
then give
\[
 |m_{n,i}|^2
 \le\left(\sum_{k=1}^n\frac{(w^a_{n,k})^2}{w^b_{n,k}}\right)
     \left(\sum_{k=1}^n w^b_{n,k}g_{k,i}^2\right).
\]
Using Step 2 and enlarging $C_T$, we obtain, for every sample path,
\begin{equation}\label{eq:finite-window-pathwise-ratio}
 |m_{n,i}|^2\le v_{n,i}
       \sum_{k\le n}(w^a_{n,k})^2/w^b_{n,k}\le C_T^2v_{n,i}\qquad\text{and}\qquad
 \left|\frac{m_{n,i}}{\varepsilon+\sqrt{v_{n,i}}}\right|
 \le C_T.
\end{equation}
If $v_{n,i}=0$, the numerator is zero as well.
The coordinatewise ratio bound gives a vector norm bound
$\|m_n/(\varepsilon+\sqrt{v_n})\|\le\sqrt d C_T$.
Since $0\le1-\lambda h_n\le1$, the position update implies
\[
x_n=(1-\lambda h_n)x_{n-1}-h_n\frac{m_n}{\varepsilon+\sqrt{v_n}}\qquad\text{and}\qquad \|x_n\|\le\|x_{n-1}\|+\sqrt d C_Th_n.
\]
Iterating this inequality and then using the update once more gives
\[
 \|x_n\|\le\|x_0\|+\sqrt d C_Tt_n\qquad\text{and}\qquad
 \frac{\|x_n-x_{n-1}\|}{h_n}
 \le\Lambda(\|x_0\|+\sqrt d C_T(T+2))+\sqrt d C_T.
\]
These bounds control the position interpolation on $[0,T]$, since
its slope on each grid interval is $(x_n-x_{n-1})/h_n$.

\smallskip
\noindent\textbf{Step 4. Bounds for the continuous trajectory.}
For the continuous normalized kernels
$k_c(t,s)=ce^{-c(t-s)}/(1-e^{-ct})$, $c\in\{a,b\}$,
the same bounds give $k_a(t,s)\le C_T/t$ and
$k_b(t,s)\ge c_T/t$ for $0\le s\le t\le T+2$, $t>0$. Therefore
\[
 \int_0^t\frac{k_a(t,s)^2}{k_b(t,s)}\,ds
 \le\int_0^t\frac{C_T^2/t^2}{c_T/t}\,ds
 =\frac{C_T^2}{c_T}.
\]
The integral formulas for the moments are
\[
 m_i(t)=\int_0^t k_a(t,s)\partial_iF(x(s))\,ds\qquad\text{and}\qquad
 v_i(t)=\int_0^t k_b(t,s)S_i(x(s))\,ds.
\]
Applying integral Cauchy--Schwarz to
$k_a(t,s)/\sqrt{k_b(t,s)}$ and
$\sqrt{k_b(t,s)}\,\partial_iF(x(s))$, and using
$(\partial_iF)^2\le S_i$ from~\eqref{eq:moment-domination}, gives,
after enlarging $C_T$,
\[
 |m_i(t)|^2\le v_i(t)\int_0^t\frac{k_a(t,s)^2}{k_b(t,s)}\,ds
 \le C_T^2v_i(t).
\]
By continuity, the bound also holds at $t=0$. The position equation
then gives the same bounds for the continuous trajectory.

\end{proof}

\subsubsection{Conditional increments and drift estimates}
\label{app:local-increments}\label{sec:drift-estimates}\label{sec:local-increment-estimates}
Define the discrete drift field by
\[
 f_{\lambda,n}(x,m,v)=
 \left(-\lambda x-\frac m{\varepsilon+\sqrt v},
       \frac{a_{n+1}}{A_{n+1}}(\nabla F(x)-m),
       \frac{b_{n+1}}{B_{n+1}}(S(x)-v)\right).
\]
Here $f_\lambda^{\mathrm{corr}}$ and $f_\lambda$ are the continuous
fields in~\eqref{eq:normalized} and~\eqref{eq:auto}, respectively.

\begin{lemma}[AdamW increments in a bounded region]
\label{lem:local-adamw-increments}
Under Assumptions~\ref{ass:model} and~\ref{ass:steps-refinement},
fix a compact $K\subset U$, $t_*>0$, and $0\le\Lambda<\infty$.
There are $C,\eta_0>0$ such that, for $\eta\le\eta_0$,
$0\le\lambda\le\Lambda$, and $t_n\ge t_*$, on $\{z_n\in K\}$,
we have
\begin{equation}\label{eq:local-adamw-increments}
 \begin{gathered}
 \|\mathbb E[z_{n+1}-z_n\mid\mathcal F_n]
   -h_{n+1}f_{\lambda,n}(z_n)\|\le Ch_{n+1}^2,\\
 \mathbb E[\|z_{n+1}-z_n\|^p\mid\mathcal F_n]
   \le Ch_{n+1}^p,
 \end{gathered}
\end{equation}
The moment components of the conditional mean equal those of
$h_{n+1}f_{\lambda,n}(z_n)$ exactly. No restriction on $z_{n+1}$ is needed.
On the same compact set and for $t_n\ge t_*$, with $c_0=\min(a,b)/2$,
\begin{equation}\label{eq:local-drift-errors}
 \begin{gathered}
 \sup_{z\in K}\|f_{\lambda,n}(z)-f_\lambda^{\mathrm{corr}}(t_n,z)\|
       \le C\rho_\eta,\\
 \sup_{z\in K}\|f_{\lambda,n}(z)-f_\lambda(z)\|
       \le C\bigl(|a_{n+1}-a|+|b_{n+1}-b|+e^{-c_0t_n}\bigr).
 \end{gathered}
\end{equation}
\end{lemma}

\begin{remark}[The three vector fields]
The three vector fields differ in their moment coefficients:
$f_{\lambda,n}$ uses the discrete coefficients
$a_{n+1}/A_{n+1}$ and $b_{n+1}/B_{n+1}$;
$f_\lambda^{\mathrm{corr}}$ uses $a/A(t)$ and $b/B(t)$;
and the autonomous field $f_\lambda$ in~\eqref{eq:auto} uses $a$ and $b$.
The conditional mean update equals $h_{n+1}f_{\lambda,n}(z_n)$
up to an error of order $h_{n+1}^2$. Comparing $f_{\lambda,n}$ with
$f_\lambda^{\mathrm{corr}}$ gives the drift estimate for finite-time
approximation, while the difference from $f_\lambda$ gives the drift
estimate for late-time flow tracking.
\end{remark}

\begin{proof}[Proof of Lemma~\ref{lem:local-adamw-increments}]
We proceed in three steps: derive the conditional mean update, prove
the conditional moment bound, and compare the discrete drift with the
two continuous drifts.

\smallskip
\noindent\textbf{Step 1. The conditional mean.}
Put $h=h_{n+1}$, $(x,m,v)=z_n$, $g=g(x_n,\xi_{n+1})$,
and use primes for updated moment coordinates. All estimates below
are on $\{z_n\in K\}$. Compactness of $K\subset U$ gives uniform
bounds on $x,m,v$ and a constant $v_->0$ with $v_i\ge v_-$.
Independence of $\xi_{n+1}$ from $\mathcal F_n$ and the sampling
assumptions give
\[
 \mathbb E[g\mid\mathcal F_n]=\nabla F(x),\qquad
 \mathbb E[g^{\odot2}\mid\mathcal F_n]=S(x)\qquad\text{and}\qquad
 \mathbb E[\|g\|^{2p}\mid\mathcal F_n]\le C_K.
\]
The last bound uses the local moment assumption on a ball containing
the position projection of $K$; it also bounds the conditional second
moment, since $\|g\|^2\le1+\|g\|^{2p}$.
For small $\eta$, the rates lie in fixed positive bounded intervals.
The bounds $1-A_n\le e^{-at_n/2}$ and
$1-B_n\le e^{-bt_n/2}$ give
\[
 A_{n+1}\ge1-e^{-at_*/2}>0\qquad\text{and}\qquad
 B_{n+1}\ge1-e^{-bt_*/2}>0.
\]
The exact corrected updates are
\[
 m'-m=\gamma_a(g-m),\qquad
 v'-v=\gamma_b(g^{\odot2}-v),\qquad
 \gamma_a=\frac{a_{n+1}h}{A_{n+1}}\qquad\text{and}\qquad
 \gamma_b=\frac{b_{n+1}h}{B_{n+1}},
\]
with both coefficients at most $Ch$ and, after reducing $\eta_0$, at most
$1/2$. In particular,
\[
 v_i'=(1-\gamma_b)v_i+\gamma_b g_i^2
 \ge(1-\gamma_b)v_i\ge v_-/2.
\]
This lower bound holds for every sample, even if the updated state
leaves $K$.
For $R(v)=(\varepsilon+\sqrt v)^{-1}$, both $R$ and
$R'(v)=-[2\sqrt v(\varepsilon+\sqrt v)^2]^{-1}$ are bounded on
$[v_-/2,\infty)$. The supremum norms of $R$ and $R'$ below
are taken on this interval. To compare the adaptive ratios, decompose
\[
 m_i'R(v_i')-m_iR(v_i)
 =(m_i'-m_i)R(v_i')+m_i\bigl(R(v_i')-R(v_i)\bigr).
\]
The exact updates and the mean value theorem give
\[
\begin{aligned}
 |m_i'-m_i|&=\gamma_a|g_i-m_i|
                  \le Ch(1+|g_i|),\\
 |v_i'-v_i|&=\gamma_b|g_i^2-v_i|
                  \le Ch(1+|g_i|^2),\\
 |m_i'R(v_i')-m_iR(v_i)|
 &\le \|R\|_\infty|m_i'-m_i|
       +|m_i|\|R'\|_{[v_-/2,\infty)}|v_i'-v_i|
 \le Ch(1+|g_i|^2).
\end{aligned}
\]
Here the last line uses the bounded old moment $m_i$ and
$1+|g_i|\le2(1+|g_i|^2)$. Summing over coordinates gives
\[
\left\|\frac{m'}{\varepsilon+\sqrt{v'}}
       -\frac{m}{\varepsilon+\sqrt v}\right\|
\le Ch(1+\|g\|^2).
\]
Since $\Delta x=x_{n+1}-x_n=-h(m'/(\varepsilon+\sqrt{v'})+\lambda x)$,
subtracting the old-state drift gives the exact identity
\[
 \Delta x+h\left(\frac m{\varepsilon+\sqrt v}+\lambda x\right)
 =-h\left(\frac{m'}{\varepsilon+\sqrt{v'}}
                -\frac m{\varepsilon+\sqrt v}\right).
\]
Taking conditional expectations, using
$\|\mathbb E[Y\mid\mathcal F_n]\|\le\mathbb E[\|Y\|\mid\mathcal F_n]$,
and applying the preceding ratio bound yields
\[
 \left\|\mathbb E[\Delta x\mid\mathcal F_n]
       +h\left(\frac m{\varepsilon+\sqrt v}+\lambda x\right)\right\|
 \le Ch^2\mathbb E[1+\|g\|^2\mid\mathcal F_n]\le Ch^2.
\]
For the moment increments, we have exactly
\[
\mathbb E[m'-m\mid\mathcal F_n]
 =\gamma_a(\nabla F(x)-m)\qquad\text{and}\qquad
\mathbb E[v'-v\mid\mathcal F_n]
 =\gamma_b(S(x)-v).
\]
Thus the conditional drift error has zero moment components and a position component of
norm at most $Ch^2$, proving the first line of~\eqref{eq:local-adamw-increments}.

\smallskip
\noindent\textbf{Step 2. The moment bound.}
The same update identities give
$\|m'-m\|+\|v'-v\|\le Ch(1+\|g\|^2)$, and
\[
\|\Delta x\|
\le h\left(\lambda\|x\|+
       \varepsilon^{-1}\|m'\|\right)
\le Ch(1+h\|g\|^2),
\]
because $\|m'\|\le\|m\|+Ch(\|g\|+\|m\|)$ on $K$.
Taking $\eta_0\le1$ and combining the three component bounds gives
\[
 \|z_{n+1}-z_n\|\le Ch(1+\|g\|^2).
\]
Since $(u+v)^p\le2^{p-1}(u^p+v^p)$ for $u,v\ge0$,
\[
 \mathbb E[\|z_{n+1}-z_n\|^p\mid\mathcal F_n]
 \le Ch^p\bigl(1+\mathbb E[\|g\|^{2p}\mid\mathcal F_n]\bigr)
 \le C'h^p.
\]

\smallskip
\noindent\textbf{Step 3. Bounds on the drift differences.}
For the first-moment rates, put
\[
 P_n^a=\prod_{k=1}^n(1-a_kh_k)\qquad\text{and}\qquad
 \widehat a_k=-h_k^{-1}\log(1-a_kh_k).
\]
For $0\le u\le1/2$, we have $0\le-\log(1-u)-u\le u^2$.
Using $u=a_kh_k$ gives
\[
 0\le\widehat a_k-a_k\le a_k^2h_k\le C\eta\qquad\text{and}\qquad |\widehat a_k-a|\le C\eta+d_\eta\le C'\rho_\eta.
\]
Also $\widehat a_k\ge a_k\ge a/2$. Hence
\[
 \left|\sum_{k\le n}\widehat a_kh_k-at_n\right|
 \le C\rho_\eta t_n\qquad\text{and}\qquad
 \min\left\{\sum_{k\le n}\widehat a_kh_k,at_n\right\}\ge at_n/2.
\]
The mean value theorem gives
$|e^{-u}-e^{-v}|\le e^{-\min(u,v)}|u-v|$ for $u,v\ge0$.
Consequently, for every $n$,
\begin{equation}\label{eq:global-bias-error}
|P_n^a-e^{-at_n}|
 =\left|e^{-\sum_{k\le n}\widehat a_kh_k}-e^{-at_n}\right|
 \le C\rho_\eta t_ne^{-at_n/2}\le C'\rho_\eta.
\end{equation}
The last inequality follows from $\sup_{t\ge0}te^{-at/2}<\infty$.
At time $t_n$, we have
\[
|A_{n+1}-A(t_n)|
 \le |A_{n+1}-A(t_{n+1})|+|A(t_{n+1})-A(t_n)|
 \le C\rho_\eta+ah_{n+1}\le C'\rho_\eta.
\]
For $t_n\ge t_*$, both denominators have fixed positive lower bounds.
Hence
\[
\left|\frac{a_{n+1}}{A_{n+1}}-\frac a{A(t_n)}\right|
 \le\frac{|a_{n+1}-a|}{A_{n+1}}
   +\frac{a|A(t_n)-A_{n+1}|}{A_{n+1}A(t_n)}
 \le C\rho_\eta.
\]
The same argument with $b,B$ gives the second-moment coefficient
bound. The position components of $f_{\lambda,n}$ and
$f_\lambda^{\mathrm{corr}}$ agree, while $\nabla F(x)-m$ and
$S(x)-v$ are bounded on $K$. Multiplying these bounded quantities
by the coefficient errors proves the first line
of~\eqref{eq:local-drift-errors}.

For the error relative to the autonomous field, write
\[
\left|\frac{a_{n+1}}{A_{n+1}}-a\right|
 =\left|\frac{a_{n+1}-a+a(1-A_{n+1})}{A_{n+1}}\right|
 \le C\bigl(|a_{n+1}-a|+e^{-at_n/2}\bigr).
\]
Similarly,
\[
 \left|\frac{b_{n+1}}{B_{n+1}}-b\right|
 \le C\bigl(|b_{n+1}-b|+e^{-bt_n/2}\bigr).
\]
The position components again agree. Since $\nabla F(x)-m$ and
$S(x)-v$ are bounded on $K$, these estimates and
$c_0=\min(a,b)/2$ prove the second line
of~\eqref{eq:local-drift-errors}.

\end{proof}

\subsubsection{Maximal bounds for accumulated noise}
\label{app:conditional-noise}
The following norm estimate will allow conditional centering to remove
the linear term in each martingale increment.

\begin{lemma}[A norm remainder bound]
\label{lem:noise-norm-remainder}
For $1<p\le2$, there is $C_p>0$ such that, for all vectors $u,w$,
\begin{equation}\label{eq:noise-norm-remainder}
 \|u+w\|^p\le\|u\|^p+p\|u\|^{p-2}u\cdot w+C_p\|w\|^p,
\end{equation}
where $\|u\|^{p-2}u$ is defined to be zero at $u=0$.
\end{lemma}

\begin{proof}
Set $\psi(u)=\|u\|^p$, so $\nabla\psi(u)=p\|u\|^{p-2}u$,
with value zero at $u=0$. The case $u=0$ is immediate.
For $u\ne0$ and $\|w\|\le\|u\|/2$, the segment $u+sw$ avoids
zero, and $\|\nabla^2\psi(x)\|\le p\|x\|^{p-2}$ for $x\ne0$,
where matrix norms are the operator norms induced by the Euclidean norm.
Taylor's integral remainder therefore gives
\[
 |\psi(u+w)-\psi(u)-\nabla\psi(u)\cdot w|
 \le C_p\|u\|^{p-2}\|w\|^2\le C_p\|w\|^p,
\]
where the last inequality uses $p\le2$ and $\|w\|\le\|u\|$.
If $\|w\|>\|u\|/2$, the triangle inequality instead bounds the
same remainder by
\[
 \|u+w\|^p+\|u\|^p+p\|u\|^{p-1}\|w\|
 \le(3^p+2^p+p2^{p-1})\|w\|^p.
\]
Both cases imply~\eqref{eq:noise-norm-remainder}.
\end{proof}

\begin{lemma}[A conditional bound for accumulated noise]
\label{lem:conditional-noise-bound}
Let $1<p\le2$ and let $D_k$ be vector-valued martingale differences
with respect to $(\mathcal F_k)$, satisfying
$\mathbb E[\|D_k\|^p\mid\mathcal F_{k-1}]\le C_0$ for a fixed finite
constant $C_0$. For deterministic positive weights $h_k$ and
deterministic integer indices $0\le N<J$,
\begin{equation}\label{eq:conditional-noise-bound}
 \mathbb E\!\left[
  \max_{N\le j\le J}\left\|\sum_{k=N+1}^jh_kD_k\right\|^p
  \,\middle|\,\mathcal F_N\right]
 \le C\sum_{k=N+1}^Jh_k^p,
\end{equation}
where $C$ depends only on $p,C_0$ and the dimension.
\end{lemma}

\begin{proof}
Put $M_j=\sum_{k=N+1}^jh_kD_k$, with $M_N=0$.
These finite sums belong to $L^p$. Apply
Lemma~\ref{lem:noise-norm-remainder} to $M_{k-1}+h_kD_k$;
the linear term is integrable by H\"older's inequality and has zero
conditional mean because $D_k$ is a martingale difference. Hence
\[
 \mathbb E[\|M_k\|^p\mid\mathcal F_{k-1}]
 \le\|M_{k-1}\|^p+C_pC_0h_k^p.
\]
Conditioning again on $\mathcal F_N$ and summing yields
$\mathbb E[\|M_J\|^p\mid\mathcal F_N]
 \le C_pC_0\sum_{k=N+1}^Jh_k^p$.
Since $\|M_j\|$ is a nonnegative submartingale, conditional Doob
inequality gives
\[
 \mathbb E\!\left[\max_{N\le j\le J}\|M_j\|^p
                  \,\middle|\,\mathcal F_N\right]
 \le\left(\frac p{p-1}\right)^p
      \mathbb E[\|M_J\|^p\mid\mathcal F_N]
 \le C\sum_{k=N+1}^Jh_k^p.
\]
Write $\mathbf1_A$ for the indicator of an event $A$.
For completeness, the conditional form follows by applying the usual
Doob inequality to the martingale $\mathbf1_E M_j$ for every
$E\in\mathcal F_N$ and using the characterization of conditional
expectation by integration over such events.
\end{proof}

\subsubsection{Tracking through initialization}
\label{sec:quantitative-entrance-proof}\label{sec:quantitative-initialization}
We apply the pathwise and noise bounds to the uncorrected moments,
then divide by the bias factors after a short initial interval.
To isolate sampling error, define auxiliary sequences along the actual
random positions, replacing $g_n,g_n^{\odot2}$ by their conditional means:
\begin{align*}
\begin{gathered}
 \widetilde m_n^{\,\nabla F}
 =(1-a_nh_n)\widetilde m_{n-1}^{\,\nabla F}
     +a_nh_n\nabla F(x_{n-1}),\\
 \widetilde v_n^{\,S}
 =(1-b_nh_n)\widetilde v_{n-1}^{\,S}
     +b_nh_nS(x_{n-1}),\\
 \widetilde m_0^{\,\nabla F}=0,\qquad \widetilde v_0^{\,S}=0.
 \end{gathered}
\end{align*}
These auxiliary sequences are used only in the proof. They remain random through $x_{n-1}$.

\begin{lemma}[Sampling error in the moment estimates]
\label{lem:filter-sampling-error}
Under Assumptions~\ref{ass:model} and~\ref{ass:steps-refinement},
fix $T>0$ and $0\le\Lambda<\infty$, and put
$N=N_\eta(T+1)=\min\{n:t_n\ge T+1\}$.
For the auxiliary sequences defined above, set
\[
 E_\eta=\max_{n\le N}
 \left(\|\widetilde m_n-\widetilde m_n^{\,\nabla F}\|
       +\|\widetilde v_n-\widetilde v_n^{\,S}\|\right).
\]
For sufficiently small $\eta$, there is a constant $C_T$, independent
of $\eta$ and $\lambda$, such that
\begin{equation}\label{eq:finite-filter-martingale-bound}
 \sup_{0\le\lambda\le\Lambda}\mathbb E E_\eta^p
 \le C_T\sum_{k\le N_\eta(T+1)}h_k^p
 \le C_T'\eta^{p-1}.
\end{equation}

\end{lemma}

\begin{proof}
By Lemma~\ref{lem:pathwise-position-control}, all positions up to
$N$ belong to a common deterministic ball $B$, uniformly for
$0\le\lambda\le\Lambda$ and sufficiently small $\eta$.
By~\eqref{eq:sampling-moment}, either
centered sampling error $D_k=g_k-\nabla F(x_{k-1})$ or
$D_k=g_k^{\odot2}-S(x_{k-1})$ has conditional mean zero and
uniformly bounded conditional $p$th moment on $B$.
The rates $a_k,b_k$ are uniformly bounded for sufficiently small $\eta$
by~\eqref{eq:grid-refinement}.
Set $U_0=0$ and $U_j=\sum_{k=1}^jc_kh_kD_k$ for
$1\le j\le N$, with $c_k=a_k$ or $b_k$ as appropriate.
Lemma~\ref{lem:conditional-noise-bound} gives
\[
 \mathbb E\max_{j\le N}\|U_j\|^p
 {\le C_T\sum_{k\le N}h_k^p
 \le C_T' \eta^{p-1}}.
\]
Let $e_n=\widetilde m_n-\widetilde m_n^{\,\nabla F}$ when
$c_n=a_n$ and $D_n=g_n-\nabla F(x_{n-1})$, or
$e_n=\widetilde v_n-\widetilde v_n^{\,S}$ when
$c_n=b_n$ and $D_n=g_n^{\odot2}-S(x_{n-1})$.
Subtracting the two moment recursions in either case gives
\[
 e_n=(1-c_nh_n)e_{n-1}+c_nh_nD_n
     =(1-c_nh_n)e_{n-1}+(U_n-U_{n-1})\qquad\text{and}\qquad e_0=0.
\]
Iterating this identity yields
\[
 e_n=\sum_{k=1}^n
       \left[\prod_{j=k+1}^n(1-c_jh_j)\right](U_k-U_{k-1}).
\]
To bound this sum, fix $n$ and write
$w_k=\prod_{j=k+1}^n(1-c_jh_j)$. Since
$w_k=(1-c_{k+1}h_{k+1})w_{k+1}$ and each factor lies in $[0,1]$,
we have $0\le w_1\le\cdots\le w_n=1$.
Separating the two sums and shifting the index in the second gives
\[
\begin{aligned}
 e_n
 =\sum_{k=1}^n w_kU_k-\sum_{k=0}^{n-1}w_{k+1}U_k
 &=w_nU_n-w_1U_0+\sum_{k=1}^{n-1}(w_k-w_{k+1})U_k\\
 &=U_n-\sum_{k=1}^{n-1}(w_{k+1}-w_k)U_k,
 \end{aligned}
\]
where the last equality uses $U_0=0$ and $w_n=1$.
The differences $w_{k+1}-w_k$ are nonnegative and telescope to
$w_n-w_1=1-w_1\le1$. The triangle inequality therefore yields
\[
\begin{aligned}
 \|e_n\|
 \le\|U_n\|+\sum_{k=1}^{n-1}(w_{k+1}-w_k)\|U_k\|
 &\le\left(1+\sum_{k=1}^{n-1}(w_{k+1}-w_k)\right)
           \max_{k\le n}\|U_k\|\\
 &=(2-w_1)\max_{k\le n}\|U_k\|
 \le2\max_{k\le n}\|U_k\|.
 \end{aligned}
\]

Write $U_j^a,U_j^b$ for the partial sums corresponding to the first
and second moments, respectively.
Applying the pathwise bound to each moment estimate gives
\[
 E_\eta\le2\max_{j\le N}\|U_j^a\|
             +2\max_{j\le N}\|U_j^b\|.
\]
Using $(x+y)^p\le2^{p-1}(x^p+y^p)$ for $x,y\ge0$ and taking
expectations, we obtain
\[
\mathbb E E_\eta^p
 \le2^{2p-1}\left(
       \mathbb E\max_{j\le N}\|U_j^a\|^p
       +\mathbb E\max_{j\le N}\|U_j^b\|^p\right)
 \le C_T\sum_{k\le N}h_k^p
 \le C_T'\eta^{p-1}.
\]
{Here $\sum_{k\le N}h_k^p\le\eta^{p-1}t_N
\le(T+2)\eta^{p-1}$.}
All constants are uniform for $0\le\lambda\le\Lambda$.
\end{proof}

We next control the change in the continuous moment estimates when
the position path changes.
For a continuous position path $X:[0,T+1]\to B$ in a compact ball
$B\subset\mathbb R^d$, define
\[
 \widetilde m_X(t)=a\int_0^t e^{-a(t-s)}\nabla F(X(s))\,ds\qquad\text{and}\qquad
 \widetilde v_X(t)=b\int_0^t e^{-b(t-s)}S(X(s))\,ds.
\]
Set $m_X(t)=\widetilde m_X(t)/A(t)$ and
$v_X(t)=\widetilde v_X(t)/B(t)$ for $t>0$, using the bias factors
in~\eqref{eq:correction-factors}. Extend them at zero by
$\nabla F(X(0)),S(X(0))$, and put
\[R_X=\frac{m_X}{\varepsilon+\sqrt{v_X}}.\]

\begin{lemma}[Dependence on the position path]
\label{lem:moment-path-dependence}
Under Assumption~\ref{ass:model}, fix a compact ball $B\subset\mathbb R^d$
and $T>0$. For the moment estimates defined above, there is $L>0$
such that, for any continuous paths $X,\widetilde X:[0,T+1]\to B$,
\[
 \|R_X(t)-R_{\widetilde X}(t)\|
 \le L\sup_{0\le s\le t}\|X(s)-\widetilde X(s)\|,
 \qquad 0\le t\le T+1.
\]
\end{lemma}

\begin{proof}
For $c\in\{a,b\}$ and $t>0$, the normalized kernel
\[
 k_c(t,s)=\frac{ce^{-c(t-s)}}{1-e^{-ct}},\qquad 0\le s\le t,
\]
is nonnegative and satisfies
\[
 \int_0^t k_c(t,s)\,ds
 =\frac{1-e^{-ct}}{1-e^{-ct}}=1.
\]
Let $X,\widetilde X$ be two continuous position paths in $B$, and put
$\Delta_t=\sup_{0\le s\le t}\|X(s)-\widetilde X(s)\|$.
Writing $L_{\nabla F},L_S$ for Lipschitz constants on $B$, we obtain
\begin{align*}
\begin{gathered}
 \|m_X(t)-m_{\widetilde X}(t)\|
 \le\int_0^t k_a(t,s)
       \|\nabla F(X(s))-\nabla F(\widetilde X(s))\|\,ds
 \le L_{\nabla F}\Delta_t,\\
 \|v_X(t)-v_{\widetilde X}(t)\|
 \le\int_0^t k_b(t,s)
       \|S(X(s))-S(\widetilde X(s))\|\,ds
 \le L_S\Delta_t.
 \end{gathered}
\end{align*}
The constants are independent of $t>0$.
Set
\[
 s_-:=\min_{x\in B,\,1\le i\le d}S_i(x)>0\qquad\text{and}\qquad M:=\sup_{x\in B}\|\nabla F(x)\|.
\]
The same averaging formulas give
$v_{X,i}(t),v_{\widetilde X,i}(t)\ge s_-$ and
$\|m_{\widetilde X}(t)\|\le M$.
For $r(u)=(\varepsilon+\sqrt u)^{-1}$ on $[s_-,\infty)$,
\[
 |r'(u)|=\frac{1}{2\sqrt u(\varepsilon+\sqrt u)^2}
 \le\frac{1}{2\sqrt{s_-}(\varepsilon+\sqrt{s_-})^2}=:L_r.
\]
For each $i$, we have
\[
R_{X,i}(t)-R_{\widetilde X,i}(t)
 =(m_{X,i}(t)-m_{\widetilde X,i}(t))r(v_{X,i}(t))
 +m_{\widetilde X,i}(t)
       \bigl(r(v_{X,i}(t))-r(v_{\widetilde X,i}(t))\bigr).
\]
Therefore
\[
 \begin{aligned}
 \|R_X(t)-R_{\widetilde X}(t)\|
 &\le\frac{\|m_X(t)-m_{\widetilde X}(t)\|}
                 {\varepsilon+\sqrt{s_-}}
       +ML_r\|v_X(t)-v_{\widetilde X}(t)\|\\
 &\le\left(\frac{L_{\nabla F}}{\varepsilon+\sqrt{s_-}}
             +ML_rL_S\right)\Delta_t
 =:L\Delta_t.
 \end{aligned}
\]
By continuity, the same estimate holds at $t=0$.
\end{proof}

Under Assumption~\ref{ass:model}, $S_i$ is positive and locally
Lipschitz, so $\sqrt S$ is locally Lipschitz. Lemma~\ref{thm:adamw-wp} therefore gives the unique
continuous solution.
By the position integral equation and Gr\"onwall's inequality, the
position depends continuously on $\lambda$, uniformly on bounded time
intervals. The integral formulas for $m_X,v_X$ give the same conclusion
for the moments, including their values at zero.

Recall that
\[
 d_\eta=\sup_n\bigl(|a_n-a|+|b_n-b|\bigr)\qquad\text{and}\qquad
 \rho_\eta=\eta+d_\eta.
\]
On a fixed time interval, time discretization contributes an error of
order $\eta$, while replacing the discrete rates $a_n,b_n$ by the
continuous coefficients $a,b$ contributes an error of order $d_\eta$.
Thus $\rho_\eta$ combines these two deterministic errors.

\begin{lemma}[Tracking error after initialization]
\label{lem:quantitative-entrance}
Under Assumptions~\ref{ass:model} and~\ref{ass:steps-refinement},
fix $0<\tau<T<\infty$ and $0\le\Lambda<\infty$.
There are constants $C,\eta_0>0$ such that
\begin{equation}\label{eq:quantitative-entrance-rate}
 \sup_{0\le\lambda\le\Lambda}\mathbb P\,\Bigl(
  \sup_{\tau\le t\le T}\|\bar z^{\eta,\lambda}(t)-z^\lambda(t)\|
  >C\rho_\eta^{(p-1)/(4p)}\Bigr)
 \le C\eta^{(p-1)/2}\quad(0<\eta\le\eta_0).
\end{equation}
\end{lemma}

\begin{proof}
Set $q=(p-1)/(4p)$.
By Lemma~\ref{lem:pathwise-position-control}, all position histories
on $[0,T+2]$ lie in one deterministic ball $B$ and have a common
Lipschitz bound. Throughout this proof, positive constants may change
from line to line and depend on $\tau,T,q,\Lambda$ and the fixed
model data, but are uniform for sufficiently small $\eta$ and
$0\le\lambda\le\Lambda$. The constants $C_T$ used to bound the
uncorrected moment estimates depend only on $T,\Lambda$ and the fixed
model data. Put
$P_n^c=\prod_{k\le n}(1-c_kh_k)$, with $c_k=a_k$ or $b_k$
when $c=a$ or $b$, respectively. For sufficiently small $\eta$,
the rates lie in $[a/2,2a]$ and $[b/2,2b]$, and all memory factors
lie in $[1/2,1)$.

Use $E_\eta$ from Lemma~\ref{lem:filter-sampling-error} and the
continuous moment estimates defined before
Lemma~\ref{lem:moment-path-dependence}, with the paths and their moment
estimates defined on $[0,T+2]$. Put $N=N_\eta(T+1)$. For $\eta\le1$,
$t_N\le T+1+\eta\le T+2$, so these definitions include the right
endpoint of every grid interval intersecting $[0,T+1]$. All discrete
estimates below use $n\le N$. Write
$s_-:=\min_{x\in B,i}S_i(x)>0$ and let $L_{\nabla F},L_S$ be
Lipschitz constants on $B$.
Let $\sigma$ be an initial time cutoff, with
$2\eta\le\sigma\le\min(1,T)$, to be chosen below.

The proof proceeds in two steps: we bound the errors from discretization
and the initial time interval, then choose the cutoff to obtain the
stated probability bound.

\smallskip
\noindent\textbf{Step 1. Discretization and truncation of the initial interval.}
Take $X=\overline x^{\eta,\lambda}$, the actual position interpolation,
and use the continuous moment estimates along this same position path.
For $(c,H)=(a,\nabla F)$ or $(b,S)$, let $u$ denote the corresponding
uncorrected continuous moment estimate along $X$; it solves
$\dot u=c(H(X)-u)$.
Its local Euler error is $O(h_n^2)$, since $X,H(X),u$ have uniform
Lipschitz bounds. If $e_n$ is the difference between the auxiliary discrete moment
estimate driven by $H(x_{n-1})$ and $u(t_n)$, then
\[
 e_n=(1-c_nh_n)e_{n-1}
 +(c_n-c)h_n\bigl(H(X(t_{n-1}))-u(t_{n-1})\bigr)+O(h_n^2).
\]
Since $e_0=0$ and $1-c_nh_n\in[0,1]$, iteration gives
\[
 \|e_n\|\le C_T\sum_{k\le n}(d_\eta h_k+h_k^2)
 \le C_T(d_\eta+\eta)t_n\le C_T'\rho_\eta.
\]
Let $\overline{\widetilde m}^{\,\eta},\overline{\widetilde v}^{\,\eta}$
be the affine interpolants of the uncorrected moment estimates, and
write $\|u\|_I:=\sup_{t\in I}\|u(t)\|$ for a function's supremum norm
on an interval $I$. Adding the sampling errors and interpolating gives
\[
 \|\overline{\widetilde m}^{\,\eta}-\widetilde m_X\|_{[0,T+1]}
 +\|\overline{\widetilde v}^{\,\eta}-\widetilde v_X\|_{[0,T+1]}
 \le {2E_\eta}+C_T\rho_\eta.
\]
Each separate sampling-error supremum is at most $E_\eta$. The factor two is absorbed into the
constants in the following moment and position error bounds.
Also
\[
 |\log P_n^c+ct_n|\le C_T\rho_\eta\qquad\text{and}\qquad |P_n^c-e^{-ct_n}|\le C_T\rho_\eta.
\]
The auxiliary bias-corrected moment estimates are uniformly Lipschitz even at
zero. Write $\operatorname{Lip}(X)$ for a Lipschitz constant of $X$
on $[0,T+2]$. Since the first-moment kernel has total mass one,
\[
\begin{aligned}
 \|\nabla F(X(t))-m_X(t)\|
 &\le \frac a{A(t)}\int_0^t e^{-a(t-s)}
       \|\nabla F(X(t))-\nabla F(X(s))\|\,ds\\
 &\le L_{\nabla F}\operatorname{Lip}(X)t.
\end{aligned}
\]
Since $A(t)\ge ae^{-a(T+2)}t$ for $0<t\le T+2$,
\[
 \|\dot m_X(t)\|
 =\frac a{A(t)}\|\nabla F(X(t))-m_X(t)\|
 \le e^{a(T+2)}L_{\nabla F}\operatorname{Lip}(X).
\]
Similarly, $\|\dot v_X(t)\|\le e^{b(T+2)}L_S\operatorname{Lip}(X)$.
Since $v_{X,i}\ge s_->0$, $R_X$ is also uniformly Lipschitz.

For $2\eta\le\sigma\le\min(1,T)$ and grid points $t_n\ge\sigma$, $n\le N$, both discrete and continuous bias factors are bounded
below by $c\sigma$. Thus
\[
 \|m_n-m_X(t_n)\|+\|v_n-v_X(t_n)\|
 \le C\frac{E_\eta+\rho_\eta}{\sigma}.
\]
Here we use the boundedness of $m_X,v_X$ when dividing by the
discrete and continuous bias-correction factors.
{After fixing this error constant $C$, choose
$\delta>0$ so that $C\delta\le s_-/2$.} On the event
$\{(E_\eta+\rho_\eta)/\sigma\le\delta\}$, we have
\[
 v_{n,i}\ge s_-/2\qquad\text{and}\qquad
 \left\|\frac{m_n}{\varepsilon+\sqrt{v_n}}-R_X(t_n)\right\|
 \le C\frac{E_\eta+\rho_\eta}{\sigma}.
\]
Also, for $t\in[t_n,t_{n+1}]$,
\[
 \|R_X(t_{n+1})-R_X(t)\|\le Ch_{n+1}.
\]

On each grid interval $[t_n,t_{n+1}]$, the algorithm uses
$m_{n+1}/(\varepsilon+\sqrt{v_{n+1}})$, which we compare with $R_X(t)$.
Both are deterministically bounded, so their integrated difference
on $[0,\sigma]$ is at most $C\sigma$.
On the remaining interval, replacing $R_X(t_{n+1})$ by $R_X(t)$
contributes at most $C\sum_{n<N}h_{n+1}^2=O(\eta)$.
The decay term uses $\lambda x_n$ instead of $\lambda X(t)$;
since $X$ is Lipschitz, its integrated error is also bounded by
$C\sum_{n<N}h_{n+1}^2=O(\eta)$.
Let $\Delta(t)=\sup_{0\le s\le t}\|X(s)-x^\lambda(s)\|$.
Subtracting the position integral equations and using
Lemma~\ref{lem:moment-path-dependence}, we obtain on this event
\[
 \Delta(t)\le
 C\left(\sigma+\frac{E_\eta+\rho_\eta}{\sigma}+\eta\right)
 +C\int_0^t\Delta(s)\,ds,\qquad 0\le t\le T+1.
\]
Gr\"onwall's inequality gives
\begin{equation}\label{eq:entrance-cutoff-error}
 \sup_{0\le t\le T+1}\|X(t)-x^\lambda(t)\|
 \le C\left(\sigma+\frac{E_\eta+\rho_\eta}{\sigma}+\eta\right).
\end{equation}
The constant is independent of $\sigma$, since Gr\"onwall is applied
to the position integral equation.

\smallskip
\noindent\textbf{Step 2. Choice of the cutoff and the probability bound.}
Take $\sigma=\rho_\eta^q$ and the event
$\{E_\eta\le\rho_\eta^{2q}\}$. Since $\eta\le\rho_\eta\to0$ and
$q<1/2$, for small $\eta$ we have $2\eta\le\sigma$ and
$(E_\eta+\rho_\eta)/\sigma\le2\rho_\eta^q\le\delta$.
Equation~\eqref{eq:entrance-cutoff-error} is then $O(\rho_\eta^q)$.
At grid points $t_n\in[\tau/2,T+1]$, the bias factors have a fixed
positive lower bound. Since $m_{x^\lambda}=m^\lambda$ and
$v_{x^\lambda}=v^\lambda$, the normalized integral formulas give
\[
 \begin{aligned}
 \|m_n-m^\lambda(t_n)\|
 &\le \|m_n-m_X(t_n)\|
       +\|m_X(t_n)-m_{x^\lambda}(t_n)\|\\
 &\le C_\tau(E_\eta+\rho_\eta)+L_{\nabla F}\Delta(t_n),\\
 \|v_n-v^\lambda(t_n)\|
 &\le \|v_n-v_X(t_n)\|
       +\|v_X(t_n)-v_{x^\lambda}(t_n)\|\\
 &\le C_\tau(E_\eta+\rho_\eta)+L_S\Delta(t_n).
 \end{aligned}
\]
On $\{E_\eta\le\rho_\eta^{2q}\}$, both bounds are $O(\rho_\eta^q)$.
For $\eta\le\min(\tau/2,1)$, every grid interval intersecting
$[\tau,T]$ has both endpoints in $[\tau/2,T+1]$.
Interpolating the endpoint errors preserves their bound, and the
Lipschitz bounds on $m^\lambda,v^\lambda$ add at most $C\eta$.
Together with~\eqref{eq:entrance-cutoff-error}, this gives
\[
 \sup_{\tau\le t\le T}\|\bar z^{\eta,\lambda}(t)-z^\lambda(t)\|
 \le C\rho_\eta^q.
\]
Finally, Markov's inequality and~\eqref{eq:finite-filter-martingale-bound} give
\[
 \mathbb P(E_\eta>\rho_\eta^{2q})
 \le \frac{C\eta^{p-1}}{\rho_\eta^{(p-1)/2}}
 \le C\eta^{(p-1)/2},
\]
where we used $2pq=(p-1)/2$ and $\rho_\eta\ge\eta$.
\end{proof}

Recall that $N_\eta(T+1)=\min\{n:t_n\ge T+1\}$.
\begin{lemma}[Fixed-tolerance finite-time tracking]
\label{lem:fixed-tolerance-tracking}
Under Assumptions~\ref{ass:model} and~\ref{ass:steps-refinement},
fix $0<\tau<T$, $r>0$, and $0\le\Lambda_0<\infty$.
There are $C,C',\rho_0>0$ such that, if
$\rho_\eta\le\rho_0$, then
\begin{equation}\label{eq:fixed-tolerance-tracking}
 \sup_{0\le\lambda\le\Lambda_0}\mathbb P\,\Bigl(
 \sup_{\tau\le t\le T}\|\bar z^{\eta,\lambda}(t)-z^\lambda(t)\|
 \ge r\Bigr)
 \le C\sum_{k\le N_\eta(T+1)}h_k^p
 \le C'\eta^{p-1}.
\end{equation}
\end{lemma}
\begin{proof}
Use the tracking estimate with an initial cutoff $\sigma>0$ from the proof of
Lemma~\ref{lem:quantitative-entrance}, and the sampling error $E_\eta$
from Lemma~\ref{lem:filter-sampling-error}. Fix its error constant
$C$ with the factor two in the uncorrected-moment estimate absorbed,
then choose the positivity threshold $\delta>0$ as in that proof.
Both are uniform over the decay range. The position estimate
\eqref{eq:entrance-cutoff-error}, the moment error bounds,
and interpolation give, on
$\{(E_\eta+\rho_\eta)/\sigma\le\delta\}$,
\[
 \sup_{\tau\le t\le T}\|\bar z(t)-z^\lambda(t)\|
 \le C\left[\sigma+(E_\eta+\rho_\eta)/\sigma+\eta\right].
\]
Require $\sigma\le\min\{1,T,\tau/2\}$, and choose $\sigma>0$ so that
$C\sigma<r/4$. Next choose $u>0$ so that
$2u/\sigma\le\delta$ and $2Cu/\sigma<r/4$.
Restrict $\eta$ so that $2\eta\le\sigma$, $\eta\le\tau/2$,
and $C\eta<r/4$, and require $\rho_\eta\le u$.
Since $\eta\le\rho_\eta$, all these restrictions follow by choosing
$\rho_0$ sufficiently small and requiring $\rho_\eta\le\rho_0$.
On $\{E_\eta\le u\}$ the displayed error is less than $r$.
Markov's inequality at the fixed threshold $u$ and
\eqref{eq:finite-filter-martingale-bound} prove the result.
The mismatch $d_\eta$ enters the deterministic smallness condition
$\rho_\eta\le u$.
\end{proof}

\begin{proof}[Proof of Proposition~\ref{thm:bounded-interval-tracking}]
Fix $0<\tau<T$ and put $q=(p-1)/(4p)$.
Lemma~\ref{lem:quantitative-entrance} bounds the error in the interpolated state
by $C\rho_\eta^q$ outside an event of probability at most
$C\eta^{(p-1)/2}$, uniformly for $0\le\lambda\le\Lambda$.
Since $\rho_\eta\to0$ and $p>1$, the claim follows.
\end{proof}

\subsection{Proof of the stopped-noise estimate}
\label{app:stopped-noise-estimates}\label{sec:stopped-noise-setup}
Let $z_n$ be adapted to $(\mathcal F_n)$, and fix a deterministic
index $N$ and a bounded open set $V\Subset U$. Assume
\[
 \mathbb E\|z_{n+1}-z_n\|<\infty\qquad(n\ge N).
\]
Define the first exit index by
\[
 \tau=\inf\{n\ge N:z_n\notin V\},\qquad \inf\varnothing=\infty.
\]
To restrict the initial state, fix an event
$E\in\mathcal F_N$ with $E\subset\{z_N\in V\}$.
Define the stopped increments by
\[
 I_n=\mathbf1_E\mathbf1_{\{n<\tau\}}\qquad\text{and}\qquad
 Y_{n+1}=I_n(z_{n+1}-z_n).
\]
Subtracting the conditional means gives the accumulated noise
\[
 M_k=\sum_{n=N}^{k-1}
       \bigl(Y_{n+1}-\mathbb E[Y_{n+1}\mid\mathcal F_n]\bigr),
 \qquad k\ge N.
\]
Under the moment bound below, $(M_k)$ is a martingale starting at
$M_N=0$. Writing $k\wedge\tau:=\min\{k,\tau\}$, we have on $E$
\[
 z_{k\wedge\tau}-z_N
 =\sum_{n=N}^{k-1}\mathbb E[Y_{n+1}\mid\mathcal F_n]+M_k.
\]
On $E\cap\{\tau<\infty\}$, the increment $z_\tau-z_{\tau-1}$ is included,
since $z_{\tau-1}\in V$; all subsequent increments are set to zero.
Let $h_n>0$ be deterministic step lengths and set
$t_n=\sum_{k\le n}h_k$.

For the AdamW iterates, integrability follows from
Lemma~\ref{lem:pathwise-position-control} and
Assumption~\ref{ass:model}. On every fixed bounded time interval,
the positions lie in a deterministic ball, so the local sampling
moment bound gives $\mathbb E\|g_k\|^{2p}<\infty$ for each update
in that interval. The uncorrected moments are finite deterministic
weighted sums of $g_k$ and $g_k^{\odot2}$, and $A_k,B_k>0$ for $k\ge1$.
Thus $\mathbb E\|m_k\|+\mathbb E\|v_k\|<\infty$.
The position update satisfies
\[
 \|x_k-x_{k-1}\|
 \le h_k\bigl(\varepsilon^{-1}\|m_k\|
                         +\lambda\|x_{k-1}\|\bigr),
\]
which gives integrability of the full-state increments for $k\ge2$.

\begin{lemma}[Stopped noise bound]
\label{lem:stopped-noise-bound}
Assume the adaptedness, increment integrability, deterministic positive
step sizes, and entry-event conditions of Section~\ref{sec:stopped-noise-setup},
and use its stopped martingale $M_k$.
Fix $1<p\le2$ and a moment constant $C_0\ge0$.
Suppose that, on $\{z_n\in V\}$,
\[
 \mathbb E[\|z_{n+1}-z_n\|^p\mid\mathcal F_n]
 \le C_0h_{n+1}^p,\qquad n\ge N.
\]
Then, for every deterministic terminal index $J>N$,
\begin{equation}\label{eq:stopped-noise-bound}
 \mathbb E\!\left[\max_{N\le k\le J}\|M_k\|^p
                    \,\middle|\,\mathcal F_N\right]
 \le C\sum_{n=N}^{J-1}h_{n+1}^p,
\end{equation}
where $C$ depends only on $p,C_0$ and the dimension.
\end{lemma}

\begin{proof}
Since $I_n$ is $\mathcal F_n$-measurable and vanishes unless
$z_n\in V$, the local moment bound gives
\[
 \mathbb E[\|Y_{n+1}\|^p\mid\mathcal F_n]\le C_0h_{n+1}^p.
\]
Conditional Jensen's inequality and
$\|u-v\|^p\le2^{p-1}(\|u\|^p+\|v\|^p)$ therefore imply
\[
\mathbb E[\|Y_{n+1}-\mathbb E[Y_{n+1}\mid\mathcal F_n]\|^p
                   \mid\mathcal F_n]
 \le2^p\mathbb E[\|Y_{n+1}\|^p\mid\mathcal F_n] 
 \le2^pC_0h_{n+1}^p.
\]
Define the normalized centered increments by
\[
 D_{n+1}
 :=\frac{Y_{n+1}-\mathbb E[Y_{n+1}\mid\mathcal F_n]}
          {h_{n+1}},\qquad n\ge N.
\]
Each $D_{n+1}$ is $\mathcal F_{n+1}$-measurable. Since $h_{n+1}$
is deterministic and positive,
\[
 \mathbb E[D_{n+1}\mid\mathcal F_n]
 =\frac{\mathbb E[Y_{n+1}\mid\mathcal F_n]
             -\mathbb E[Y_{n+1}\mid\mathcal F_n]}{h_{n+1}}=0.
\]
The preceding moment estimate gives
\[
 \mathbb E[\|D_{n+1}\|^p\mid\mathcal F_n]
 \le\frac{2^pC_0h_{n+1}^p}{h_{n+1}^p}=2^pC_0.
\]
Thus these are martingale differences satisfying the uniform
conditional moment bound in Lemma~\ref{lem:conditional-noise-bound}.
Moreover, by the definition of $M_k$,
\[
 M_k=\sum_{n=N}^{k-1}h_{n+1}D_{n+1}.
\]
Applying that lemma with weights $h_{n+1}$ therefore yields
\[
 \mathbb E\!\left[
   \max_{N\le k\le J}\|M_k\|^p
   \,\middle|\,\mathcal F_N
 \right]
 \le C\sum_{n=N}^{J-1}h_{n+1}^p,
\]
which is~\eqref{eq:stopped-noise-bound}.
\end{proof}

\subsection{Proof of tracking up to first exit}
\label{sec:stopped-trajectory-tracking}
Keep $N,V,E$, the first exit index $\tau$, and the accumulated noise
$M_k$ from Section~\ref{sec:stopped-noise-setup}.
Let $b(t,z)$ be a vector field. We compare $z_k$ with a solution of
$\dot y=b(t,y)$ up to and including the first exit from $V$.
For the reference equation, assume that $b$ is bounded and
Lipschitz in position and time: there are constants $B,L,L_t\ge0$
such that
\[
 \|b(t,z)\|\le B\qquad\text{and}\qquad
 \|b(t,z)-b(s,w)\|\le L\|z-w\|+L_t|t-s|,
\]
for $t,s\ge t_N$ and $z,w\in\overline V$.
Retain $p,C_0$ from Lemma~\ref{lem:stopped-noise-bound} and let
$(\epsilon_n)_{n\ge N}$ be a deterministic nonnegative sequence
bounding the drift error per unit time. For each $n\ge N$, require
the following inequalities almost surely on $\{z_n\in V\}$:
\begin{equation}\label{eq:tracking-local-data}
\begin{gathered}
\|\mathbb E[z_{n+1}-z_n\mid\mathcal F_n]
                 -h_{n+1}b(t_n,z_n)\|\le h_{n+1}\epsilon_n,\\
 \mathbb E[\|z_{n+1}-z_n\|^p\mid\mathcal F_n]\le C_0h_{n+1}^p.
\end{gathered}
\end{equation}
These conditions concern the starting state $z_n$; the updated
state $z_{n+1}$ may lie outside $V$.

\begin{lemma}[Tracking up to the first exit]
\label{lem:stopped-tracking}
Under the preceding assumptions on $b$ and the increments,
use the entry event $E$, exit index $\tau$, and stopped accumulated
noise $M_k$ from Section~\ref{sec:stopped-noise-setup}.
Fix a deterministic $J>N$ and put
$H=t_J-t_N$. On $E$, let $y$
be a solution of $\dot y=b(t,y)$ that stays in $V$ throughout
$[t_N,t_J]$, with a possibly $\mathcal F_N$-measurable initial state
$y(t_N)$. Then, almost surely on $E$, the distance between $z_k$
and $y(t_k)$ is bounded up to and including the first exit index by
\begin{equation}\label{eq:common-stopped-tracking}
 \begin{aligned}
 \max_{N\le k\le J\wedge\tau}\|z_k-y(t_k)\|
 \le e^{LH}\biggl(&\|z_N-y(t_N)\|
       +\max_{N\le k\le J}\|M_k\|\\
       &+\sum_{n=N}^{J-1}h_{n+1}\epsilon_n
       +C\sum_{n=N}^{J-1}h_{n+1}^2\biggr).
 \end{aligned}
\end{equation}
Here $C$ depends only on $B,L,L_t$.
For the linear interpolation $\bar z$, the same right-hand side,
with the additional term $B\max_{N<n\le J}h_n$, bounds
\[
 \sup_{t_N\le t\le t_{J\wedge\tau}}\|\bar z(t)-y(t)\|.
\]
\end{lemma}

\begin{proof}
Since $E\in\mathcal F_N$ and $\{n<\tau\}\in\mathcal F_n$,
$I_n=\mathbf1_E\mathbf1_{\{n<\tau\}}$ is $\mathcal F_n$-measurable.
Consequently,
\[
 \mathbb E[Y_{n+1}\mid\mathcal F_n]
 =I_n\mathbb E[z_{n+1}-z_n\mid\mathcal F_n],
\]
and the definition of $M_k$ gives
\[
 M_{n+1}-M_n
 =I_n\bigl(z_{n+1}-z_n
           -\mathbb E[z_{n+1}-z_n\mid\mathcal F_n]\bigr).
\]
On $E$, we have $I_n=1$ for $N\le n<\tau$, and hence
\[
 M_{n+1}-M_n=z_{n+1}-z_n
             -\mathbb E[z_{n+1}-z_n\mid\mathcal F_n].
\]
Define the conditional drift error by
\[
 R_{n+1}:=\mathbb E[z_{n+1}-z_n\mid\mathcal F_n]
                  -h_{n+1}b(t_n,z_n).
\]
Then~\eqref{eq:tracking-local-data} yields
\[
z_{n+1}-z_n=h_{n+1}b(t_n,z_n)+M_{n+1}-M_n+R_{n+1}\qquad\text{and}\qquad
 \|R_{n+1}\|\le h_{n+1}\epsilon_n.
\]
For the reference solution, let $q_{n+1}$ denote the quadrature
error on $[t_n,t_{n+1}]$. Integrating $\dot y=b(t,y)$ gives
\begin{align*}
\begin{gathered}
 y(t_{n+1})-y(t_n)=h_{n+1}b(t_n,y(t_n))+q_{n+1},\\
 q_{n+1}:=\int_{t_n}^{t_{n+1}}
       [b(s,y(s))-b(t_n,y(t_n))]\,ds.
 \end{gathered}
\end{align*}
Since $y$ stays in $V$, its speed is at most $B$, so
$\|y(s)-y(t_n)\|\le B(s-t_n)$. Hence
\[
 \begin{aligned}
 \|q_{n+1}\|
 &\le\int_{t_n}^{t_{n+1}}
       [L\|y(s)-y(t_n)\|+L_t(s-t_n)]\,ds\\
 &\le(LB+L_t)\int_{t_n}^{t_{n+1}}(s-t_n)\,ds
 =\frac{LB+L_t}{2}h_{n+1}^2.
 \end{aligned}
\]

Subtracting the two updates and summing, with $M_N=0$, gives for
$N\le k\le J\wedge\tau$
\[
 \begin{aligned}
 z_k-y(t_k)
 &=z_N-y(t_N)+M_k+\sum_{n=N}^{k-1}h_{n+1}
 [b(t_n,z_n)-b(t_n,y(t_n))]\\
 &\quad
       +\sum_{n=N}^{k-1}(R_{n+1}-q_{n+1}).
 \end{aligned}
\]
Every index in these sums satisfies $n<\tau$, so the old state
$z_n$ lies in $V$ even when $k=\tau$. Applying the state Lipschitz
bound and setting $u_k=\|z_k-y(t_k)\|$, we obtain
\[
 u_k\le u_N+\|M_k\|
       +\sum_{n=N}^{k-1}\left(h_{n+1}\epsilon_n
                    +\frac{LB+L_t}{2}h_{n+1}^2\right)
       +L\sum_{n=N}^{k-1}h_{n+1}u_n.
\]
Choose $C=(LB+L_t)/2$ and let $Q$ be the sum of the four terms inside the parentheses on the
right-hand side of~\eqref{eq:common-stopped-tracking}.
All error sums are nonnegative, so
$u_k\le Q+L\sum_{n=N}^{k-1}h_{n+1}u_n$.
On each sample path in $E$ where these inequalities hold,
$Q$ and $J\wedge\tau$ are fixed. Discrete Gr\"onwall applied to
$(u_k)_{N\le k\le J\wedge\tau}$ gives
\[
 u_k\le Q\prod_{n=N}^{k-1}(1+Lh_{n+1})
 \le Q\exp\!\left(L\sum_{n=N}^{k-1}h_{n+1}\right)
 \le Qe^{LH},
\]
proving~\eqref{eq:common-stopped-tracking}.

To prove the interpolation bound, let $\bar y$ linearly interpolate
$y(t_n)$ on the same grid. If $t\in[t_n,t_{n+1}]$ and
$\theta=(t-t_n)/h_{n+1}$, convexity of the norm gives
\[
 \|\bar z(t)-\bar y(t)\|
 \le(1-\theta)u_n+\theta u_{n+1}
 \le\max_{N\le k\le J\wedge\tau}u_k
\]
on intervals ending no later than $t_{J\wedge\tau}$.
The speed bound for $y$ also gives
\[
\|\bar y(t)-y(t)\|
 \le(1-\theta)\|y(t_n)-y(t)\|
       +\theta\|y(t_{n+1})-y(t)\| 
 \le Bh_{n+1}.
\]
Therefore,
\[
 \sup_{t_N\le t\le t_{J\wedge\tau}}\|\bar z(t)-y(t)\|
 \le \max_{N\le k\le J\wedge\tau}u_k
       +B\max_{N<n\le J}h_n.
\]
\end{proof}

\subsection{Proof of the stable-return estimates}
\label{app:stable-return-estimates}\label{sec:stable-return-estimates}
The factor $e^{LH}$ in~\eqref{eq:common-stopped-tracking} grows with the
length $H$ of the interval. Near a locally asymptotically stable
equilibrium, we instead compare on successive intervals of fixed
length, using attraction to restart tracking. We use local asymptotic
stability in the sense of Section~\ref{sec:equilibrium-stability}.

\subsubsection{Uniform attraction near a stable equilibrium}
\label{sec:residence-mechanism}

\begin{lemma}\label{lem:uniform-stable-return}
Let $\Phi$ be the flow of a locally Lipschitz vector field on an open
set $V\subset\R^k$, $k\ge1$, and suppose $e\in V$ is a locally
asymptotically stable equilibrium. For every $r>0$,
there are $0<\delta<R<r$ and $L\ge1$ such that
$\overline B_R(e)\subset V$ and
\[
 \Phi([0,\infty),\overline B_\delta(e))\subset B_{R/4}(e),\qquad
 \Phi([L,\infty),\overline B_\delta(e))\subset B_{\delta/4}(e).
\]
Moreover, $\Phi(t,y)\to e$ uniformly for $y\in\overline B_\delta(e)$
as $t\to\infty$.
\end{lemma}

\begin{proof}
Choose $R<r$ with $\overline B_R(e)\subset V$.
Stability gives $\delta_{\rm s}>0$, and local attraction gives
$\delta_{\rm a}>0$, such that
\begin{align*}
\begin{gathered}
 \|y-e\|<\delta_{\rm s}
 \ \Longrightarrow\ \|\Phi(t,y)-e\|<R/4\quad(t\ge0),\\
 \|y-e\|<\delta_{\rm a}
 \ \Longrightarrow\ \Phi(t,y)\longrightarrow e.
 \end{gathered}
\end{align*}
Take $0<\delta<\min\{R/4,\delta_{\rm s},\delta_{\rm a}\}$ and
$K=\overline B_\delta(e)$. Both implications then apply to every $y\in K$.
To prove uniform convergence, fix $\epsilon>0$. Stability gives
$s>0$ such that trajectories starting in $B_s(e)$ remain in
$B_\epsilon(e)$. For each $y\in K$, attraction gives a time $T_y$
with $\Phi(T_y,y)\in B_{s/2}(e)$. By continuous dependence, there is a neighborhood $U_y$ of $y$ such that
$\Phi(T_y,U_y)\subset B_s(e)$. Choose a finite cover
$K\subset\bigcup_{i=1}^m U_{y_i}$ and put $T_*:=\max_i T_{y_i}$.
For $z\in K\cap U_{y_i}$ and $t\ge T_*$, stability gives
\[
 \Phi(t,z)=\Phi(t-T_{y_i},\Phi(T_{y_i},z))\in B_\epsilon(e).
\]
Since the finite cover contains every $z\in K$, we obtain
\[
 \sup_{z\in K}\sup_{t\ge T_*}\|\Phi(t,z)-e\|\le\epsilon.
\]
As $\epsilon>0$ was arbitrary, the convergence is uniform on $K$.
Taking $\epsilon=\delta/4$ in the pointwise inclusion above and
$L=\max\{1,T_*\}$ gives $\Phi([L,\infty),K)\subset B_{\delta/4}(e)$.
\end{proof}

\subsubsection{Residence by repeated returns}
\label{sec:local-return-lemma}\label{app:local-stable-return}
\label{sec:stable-return-proof}
We first estimate a single return using only local assumptions.
We then combine this estimate with entry from the prescribed initial position.

\begin{lemma}[A local return estimate]\label{lem:local-stable-return}
Fix $\lambda\ge0$ and a locally asymptotically stable equilibrium
$e$ of $f_\lambda$. Suppose Assumption~\ref{ass:local-model} holds
on a bounded open neighborhood $V_x$ of $\pi_x(e)$, and
Assumption~\ref{ass:steps-refinement} holds.
For every $r>0$, there are a closed ball $K$ and an open ball $D$,
both centered at $e$ and of positive radii, with
$K\subset D\Subset B_r(e)\cap U$, a return time $L\ge1$, and
constants $T_0,C,\rho_0>0$ such that, whenever
$\rho_\eta\le\rho_0$, for every deterministic
$n$ with $t_n\ge T_0$, put
$n'=\min\{k>n:t_k-t_n\ge L\}$. Then, on $\{z_n\in K\}$,
\[
 \mathbb P\!\left(
 \bar z([t_n,t_{n'}])\not\subset D\ \text{or}\ z_{n'}\notin K
 \,\middle|\,\mathcal F_n\right)
 \le C\sum_{k=n+1}^{n'}h_k^p.
\]
The constants are independent of $n$.
Moreover, $\Phi_\lambda(t,y)\to e$ uniformly for $y\in K$ as $t\to\infty$.
\end{lemma}

\begin{proof}
Fix $r>0$. Lemma~\ref{lem:uniform-stable-return} gives
$D=B_R(e)$, $K=\overline B_\delta(e)$ and $L\ge1$,
with $0<\delta<R<r$ and uniform attraction on $K$.
Apply that lemma on the open set
$\{(x,m,v)\in U:x\in V_x\}$, so that
$\overline D\Subset U$ and $\pi_x(\overline D)\subset V_x$.
The return properties are
\begin{equation}\label{eq:stable-return}
 \Phi_\lambda([0,\infty),K)\subset B_{R/4}(e)\qquad\text{and}\qquad
 \Phi_\lambda([L,\infty),K)\subset B_{\delta/4}(e).
\end{equation}
In particular, the reference flow from $K$
stays at distance at least $3R/4$ from $D^c$, and its endpoints at
times in $[L,L+1]$ lie at distance at least $3\delta/4$ from $K^c$.
We compare the stochastic path with this flow until it first leaves $D$.

Set $d_n:=|a_n-a|+|b_n-b|$ and $c_0:=\min(a,b)/2$.
The calculation in Lemma~\ref{lem:local-adamw-increments}
uses only the sampling bounds on $\pi_x(\overline D)$.
It gives the following local conditional estimates on $\{z_n\in D\}$.
Multiplying increments by $\mathbf1_{\{z_n\in D\}}$ gives
integrable random variables, even when increments outside $D$
are not integrable.
\begin{equation}\label{eq:stable-residence-step}
 \begin{gathered}
 \|\mathbb E[\mathbf1_{\{z_n\in D\}}(z_{n+1}-z_n)\mid\mathcal F_n]
                   -h_{n+1}f_\lambda(z_n)\|
 \le Ch_{n+1}(h_{n+1}+d_{n+1}+e^{-c_0t_n}),\\
 \mathbb E[\mathbf1_{\{z_n\in D\}}\|z_{n+1}-z_n\|^p\mid\mathcal F_n]
 \le Ch_{n+1}^p.
 \end{gathered}
\end{equation}
Let $T_0\ge1$ be a starting time to be chosen below.
For $t_n\ge T_0$, the normalized drift error is at most
$C(\eta+d_\eta+e^{-c_0T_0})$.
For a deterministic $n$ with $t_n\ge T_0$, let
$n'=\min\{k>n:t_k-t_n\ge L\}$. Taking $\eta\le1$ gives
$L\le t_{n'}-t_n\le L+1$.
On $\{z_n\in K\}$, compare with
$y(t)=\Phi_\lambda(t-t_n,z_n)$ and stop at
$\tau_D=\inf\{k\ge n:z_k\notin D\}$.
Define
$Y_{k+1}=\mathbf1_{\{z_n\in K\}}\mathbf1_{\{k<\tau_D\}}(z_{k+1}-z_k)$
and
$M_j=\sum_{k=n}^{j-1}(Y_{k+1}-\mathbb E[Y_{k+1}\mid\mathcal F_k])$.
The local moment bound makes $Y_{k+1}$ integrable.
The proofs of Lemmas~\ref{lem:stopped-noise-bound}
and~\ref{lem:stopped-tracking} apply to these stopped increments;
they use the local conditional estimates only before $\tau_D$,
including the increment that exits $D$.
The stopped comparison with $b=f_\lambda$ gives
\[
 \max_{n\le k\le n'\wedge\tau_D}\|z_k-y(t_k)\|
 \le C_L\left(\max_{n\le k\le n'}\|M_k\|
                  +\eta+d_\eta+e^{-c_0T_0}\right).
\]
Here $y(t_n)=z_n$. Taking
$\epsilon_k=C(h_{k+1}+d_{k+1}+e^{-c_0t_k})$ in the tracking lemma,
the two error sums satisfy
\begin{align*}
\begin{gathered}
 \sum_{k=n}^{n'-1}h_{k+1}\epsilon_k
 \le C(\eta+d_\eta+e^{-c_0T_0})
            \sum_{k=n}^{n'-1}h_{k+1}
 \le C(L+1)(\eta+d_\eta+e^{-c_0T_0}),\\
 \sum_{k=n}^{n'-1}h_{k+1}^2
 \le\eta\sum_{k=n}^{n'-1}h_{k+1}\le\eta(L+1).
 \end{gathered}
\end{align*}
The interpolation term is at most $C\max_k h_k\le C\eta$.
After increasing $C_L$, the same bound therefore holds with the left
side replaced by
$\sup_{t_n\le t\le t_{n'\wedge\tau_D}}\|\bar z(t)-y(t)\|$.

Choose a noise tolerance $u>0$, then $T_0$ large and
$0<\rho_0\le1$ small, so that
\[
 C_L(u+\eta+d_\eta+e^{-c_0T_0})
 <\min\{R/2,\delta/2\}\qquad(\rho_\eta\le\rho_0).
\]
Since $\eta\le\rho_\eta$, reducing $\rho_0$ also ensures all
preceding step-size restrictions.

Suppose $\max_{n\le k\le n'}\|M_k\|\le u$.
If $\tau_D\le n'$, the error bound at that index gives
\[
 R\le\|z_{\tau_D}-e\|
 \le\|z_{\tau_D}-y(t_{\tau_D})\|
       +\|y(t_{\tau_D})-e\|
 <R/2+R/4<R,
\]
a contradiction. Thus $\tau_D>n'$. The interpolation bound gives
\[
 \sup_{t_n\le t\le t_{n'}}\|\bar z(t)-e\|
 \le\sup_{t_n\le t\le t_{n'}}\|\bar z(t)-y(t)\|
     +\sup_{t_n\le t\le t_{n'}}\|y(t)-e\|
 <R/2+R/4<R.
\]
Since $t_{n'}-t_n\ge L$, the endpoint also satisfies
\[
 \|z_{n'}-e\|
 \le\|z_{n'}-y(t_{n'})\|+\|y(t_{n'})-e\|
 <\delta/2+\delta/4<\delta,
\]
so $z_{n'}\in K$.
Consequently, a failed return requires $\max_k\|M_k\|>u$.
The conditional maximal bound~\eqref{eq:stopped-noise-bound} and
Markov's inequality give
\[
 \mathbb P\,\Bigl(\max_{n\le k\le n'}\|M_k\|>u
                \,\Bigm|\,\mathcal F_n\Bigr)
 \le C u^{-p}\sum_{k=n+1}^{n'}h_k^p.
\]
Absorbing the fixed $u^{-p}$ into $C$, we obtain, on $\{z_n\in K\}$,
\begin{equation}\label{eq:local-return-failure}
 \mathbb P\,\Bigl(
 \bar z([t_n,t_{n'}])\not\subset D\ \text{or}\ z_{n'}\notin K
 \,\Bigm|\,\mathcal F_n\Bigr)
 \le C\sum_{k=n+1}^{n'}h_k^p.
\end{equation}
All choices are independent of the starting index and the number of blocks.

\end{proof}

The next result adds finite-time entry into $K$ and repeats the local return estimate.

\begin{lemma}[Residence near a stable equilibrium]
\label{lem:stable-window-control}
Assume Assumptions~\ref{ass:model} and~\ref{ass:steps-refinement}.
Fix $\lambda>0$ and suppose $z^\lambda(t)$ converges to a locally
asymptotically stable equilibrium $e_\lambda\in U$.
For every $r>0$, there are $T,C,\rho_0>0$ such that, for
$\rho_\eta\le\rho_0$ and every $H\ge1$,
\begin{equation}\label{eq:stable-window-budget}
 \mathbb P\,\Bigl(
  \sup_{T\le t\le T+H}\|\bar z^{\eta,\lambda}(t)-e_\lambda\|\ge r
 \Bigr)
 \le C(1+H)\eta^{p-1}.
\end{equation}
The constants and smallness thresholds are independent of $H$.
\end{lemma}

\begin{proof}
Fix $r>0$ and apply Lemma~\ref{lem:local-stable-return} with
$e=e_\lambda$. Its local hypotheses follow from Assumption~\ref{ass:model}.
Keep its sets $K,D$, return length $L$, and constants, including $T_0$.
Write $K=\overline B_\delta(e_\lambda)$.
Increase $T_0$ so that $z^\lambda(t)\in B_{\delta/4}(e_\lambda)$
for all $t\ge T_0$. Define the entry index and subsequent return indices by
\[
 n_0=N_\eta(T_0)\qquad\text{and}\qquad
 n_{j+1}=\min\{n>n_j:t_n-t_{n_j}\ge L\}.
\]
Let $E=\{z_{n_0}\in K\}$ and
$\epsilon_{\rm ent}(\eta)=\mathbb P(E^c)$.
For $\eta\le1$, $t_{n_0}\in[T_0,T_0+1]$ and
$\|z^\lambda(t_{n_0})-e_\lambda\|<\delta/4$.
If $\|z_{n_0}-z^\lambda(t_{n_0})\|<\delta/2$, then
$\|z_{n_0}-e_\lambda\|<3\delta/4$, so $E$ occurs. Thus
\[
 \epsilon_{\rm ent}(\eta)
 \le\mathbb P\,\Bigl(
  \sup_{T_0\le t\le T_0+1}\|\bar z(t)-z^\lambda(t)\|\ge\delta/2
 \Bigr)
 {\le C\sum_{k\le N_\eta(T_0+2)}h_k^p
 \le C'\eta^{p-1}}
\]
{by Lemma~\ref{lem:fixed-tolerance-tracking}.}

For each $j\ge0$, define the successful return event
\[
 B_j=\Bigl\{\bar z([t_{n_j},t_{n_{j+1}}])\subset D,
                         \ z_{n_{j+1}}\in K\Bigr\}.
\]
For each integer $J\ge1$, set
\[
 G_J=E\cap\bigcap_{j<J}B_j\qquad\text{and}\qquad
 G_\infty=\bigcap_{J\ge1}G_J.
\]
Set $G_0=E$. A failure before block $J$ either occurs at entry
or has a first failed block. More precisely,
\[
 G_J^c=E^c\,\dot\cup\,\bigcup_{j=0}^{J-1}(G_j\cap B_j^c),
\]
where the union is disjoint. The event $G_j$ depends only on blocks
ending by $n_j$, hence belongs to $\mathcal F_{n_j}$. The tower property gives
\[
 \mathbb P(G_j\cap B_j^c)
 =\mathbb E\!\left[\mathbf1_{G_j}
                  \mathbb P(B_j^c\mid\mathcal F_{n_j})\right].
\]
Summing these identities yields
\begin{equation}\label{eq:stable-first-failure}
\mathbb P(G_J^c)
 =\mathbb P(E^c)+\sum_{j<J}\mathbb E\!\left[
   \mathbf1_{G_j}\mathbb P(B_j^c\mid\mathcal F_{n_j})\right] 
 \le\epsilon_{\rm ent}(\eta)+C\sum_{n=n_0+1}^{n_J}h_n^p.
\end{equation}
Indeed, on $G_j$ we have $z_{n_j}\in K$, so
\eqref{eq:local-return-failure} gives
\[
\sum_{j<J}\mathbb E[
  \mathbf1_{G_j}\mathbb P(B_j^c\mid\mathcal F_{n_j})]
 \le C\sum_{j<J}\mathbb P(G_j)
                     \sum_{n=n_j+1}^{n_{j+1}}h_n^p 
 \le C\sum_{j<J}\sum_{n=n_j+1}^{n_{j+1}}h_n^p
 =C\sum_{n=n_0+1}^{n_J}h_n^p.
\]
Since $G_J\downarrow G_\infty$, we have
$\mathbb P(G_J^c)\uparrow\mathbb P(G_\infty^c)$.
Also $t_{n_J}\ge t_{n_0}+JL\to\infty$, so the sums increase to
$\sum_{n>n_0}h_n^p$. This gives the second bound in
\begin{equation}\label{eq:stable-return-budget}
\mathbb P(G_J^c)\le\epsilon_{\rm ent}(\eta)
                     +C\sum_{n=n_0+1}^{n_J}h_n^p\qquad\text{and}\qquad
 \mathbb P(G_\infty^c)\le\epsilon_{\rm ent}(\eta)
                     +C\sum_{n>n_0}h_n^p.
\end{equation}

Fix $H\ge1$, put $T=T_0+1$, and let $J$ be the first block index with
$t_{n_J}\ge T+H$. Since each block lasts between $L$ and $L+\eta$,
\[
 t_{n_J}<T+H+L+1\qquad\text{and}\qquad
 \sum_{n=n_0+1}^{n_J}h_n^p
 \le\eta^{p-1}(t_{n_J}-t_{n_0})
 \le\eta^{p-1}(H+L+2).
\]
Since $t_{n_0}\le T$ and $t_{n_J}\ge T+H$, on $G_J$ the
interpolation stays in $D=B_R(e_\lambda)$ throughout $[T,T+H]$.
As $R<r$, we obtain
\[
 \begin{aligned}
 \mathbb P\,\Bigl(\sup_{T\le t\le T+H}
                 \|\bar z(t)-e_\lambda\|\ge r\Bigr)
 \le\mathbb P(G_J^c) 
 &\le C\left(
 \sum_{k\le N_\eta(T_0+2)}h_k^p+
 \sum_{k=n_0+1}^{n_J}h_k^p\right)\\
 &{\le C'(1+H)\eta^{p-1}},
 \end{aligned}
\]
where $C'$ is independent of $H$. This proves~\eqref{eq:stable-window-budget}.
\end{proof}

On the infinite-return event $G_\infty$ constructed above,
\begin{equation}\label{eq:stable-infinite-return-properties}
 \bar z([t_{n_0},\infty))\subset D,\qquad
 z_{n_j}\in K\ (j\ge0)\qquad\text{and}\qquad
 L\le t_{n_{j+1}}-t_{n_j}\le L+\eta.
\end{equation}
These properties and uniform attraction on $K$ are used to prove
convergence in Appendix~\ref{sec:stable-equilibrium-selection}.

\subsection{Proof of the flow-tracking estimate on confinement}
\label{sec:confined-tail-tracking}
For a starting time $t_0$, a continuous path
$w:[t_0,\infty)\to U$ \emph{tracks the autonomous flow
$\Phi_\lambda$ on late time intervals} if, for every $H>0$, the flow
is defined on $[0,H]$ from $w(t)$ for all sufficiently large $t$, and
\begin{equation}\label{eq:autonomous-flow-tracking}
 \sup_{0\le s\le H}\|w(t+s)-\Phi_\lambda(s,w(t))\|
 \longrightarrow0\qquad(t\to\infty),\qquad H>0.
\end{equation}
We use the same definition for any local flow $\Phi$ in place of
$\Phi_\lambda$.
Proposition~\ref{thm:bounded-interval-tracking} takes $\eta\to0$ on a
fixed interval $[\tau,T]$, $0<\tau<T$, and compares $\bar z^{\eta,\lambda}$
with $z^\lambda$ in probability. Here the path and interval length $H$ remain fixed while
the starting time $t\to\infty$. Lemma~\ref{lem:confinement-and-tracking}
establishes this latter property almost surely for $\bar z$ on a
confinement event.
We verify the asymptotic-pseudotrajectory mechanism of
\citet{Benaim1999} using AdamW's stopped increments.

For the next lemma, let $\Phi$ be the flow of a locally Lipschitz
field $f$ on $U$.
Use the adapted process with integrable increments, deterministic positive
steps, bounded open set $V\Subset U$, and entry and exit variables
$N,E,\tau$ of Section~\ref{sec:stopped-noise-setup}. In particular,
\[
 E\in\mathcal F_N,\qquad E\subset\{z_N\in V\},\qquad
 \tau=\inf\{n\ge N:z_n\notin V\}.
\]
Assume the local increment bounds~\eqref{eq:tracking-local-data}
with $b=f$, some $1<p\le2$, $C_0\ge0$, and a deterministic
nonnegative sequence $(\epsilon_n)$ bounding the conditional drift
error per unit time.

\begin{lemma}[Flow tracking on a confinement event]
\label{lem:confined-tail-tracking}
Under the preceding assumptions, suppose
\[
 t_n\to\infty,\qquad \sum_nh_n^p<\infty\qquad\text{and}\qquad \epsilon_n\to0.
\]
Almost surely on $E\cap\{\tau=\infty\}$, the interpolation tracks
$\Phi$ on every fixed-length late interval: for every $H>0$,
\begin{equation}\label{eq:common-tail-tracking}
 \sup_{0\le s\le H}\|\bar z(t+s)-\Phi(s,\bar z(t))\|
 \longrightarrow0\qquad(t\to\infty).
\end{equation}
The reference flow exists on each such interval for all sufficiently
late starting times. On the same event,
\[
 z_{n+1}-z_n\to0\qquad\text{and}\qquad
 \operatorname{dist}(\bar z(t),\overline V)\to0.
\]
\end{lemma}

\begin{proof}
Use the stopped increments $Y_{n+1}$ and martingale $M_k$ of
Section~\ref{sec:stopped-noise-setup}. Taking expectations in
\eqref{eq:stopped-noise-bound} gives, for every $J>N$,
\[
 \mathbb E\|M_J\|^p
 \le\mathbb E\max_{N\le k\le J}\|M_k\|^p
 \le C\sum_{n=N}^{J-1}h_{n+1}^p
 \le C\sum_{n\ge N}h_{n+1}^p<\infty.
\]
The bound is independent of $J$. By martingale convergence for $p>1$,
there is a finite random vector $M_\infty$ such that $M_n\to M_\infty$
almost surely. On this event,
\[
 \sup_{k\ge n}\|M_k-M_n\|
 \le\sup_{k\ge n}\|M_k-M_\infty\|+\|M_n-M_\infty\|
 \longrightarrow0.
\]
For every $\epsilon>0$, the increment moment bound gives
\[
 \sum_{n\ge N}\mathbb P(\|Y_{n+1}\|>\epsilon)
 \le \epsilon^{-p}\sum_{n\ge N}\mathbb E\|Y_{n+1}\|^p
 \le C \epsilon^{-p}\sum_{n\ge N}h_{n+1}^p<\infty.
\]
Borel--Cantelli, applied to $\epsilon=1,1/2,1/3,\ldots$, implies
$Y_{n+1}\to0$ on a single probability-one event.
On $E\cap\{\tau=\infty\}$, these are the actual increments, all
iterates lie in $\overline V$, and
\[
 \Delta_n:=\sup_{k\ge n}\|z_{k+1}-z_k\|\to0\qquad\text{and}\qquad \epsilon_n^\star:=\sup_{k\ge n}\epsilon_k\to0.
\]
For $t\in[t_k,t_{k+1}]$, write
$\bar z(t)=z_k+\theta(z_{k+1}-z_k)$ with $0\le\theta\le1$.
Since $z_k\in\overline V$,
\[
 \operatorname{dist}(\bar z(t),\overline V)
 \le\|\bar z(t)-z_k\|\le\|z_{k+1}-z_k\|.
\]
Taking the supremum over all $k\ge n$ gives
$\sup_{t\ge t_n}\operatorname{dist}(\bar z(t),\overline V)\le\Delta_n$.
Choose a smooth function $\chi$ with compact support in $U$ that
equals one on a neighborhood of $\overline V$, and define
\[
 \widehat f(z)=
 \begin{cases}
  \chi(z)f(z),&z\in U,\\
  0,&z\notin U.
 \end{cases}
\]
Since $f$ is locally Lipschitz and $\chi$ has compact support in $U$,
$\widehat f$ is globally Lipschitz. Denote its Lipschitz constant
by $L_f$ and its flow by $\widehat\Phi$.

On the confinement event, write
\[
 R_{k+1}=\mathbb E[z_{k+1}-z_k\mid\mathcal F_k]-h_{k+1}f(z_k)\qquad\text{and}\qquad \|R_{k+1}\|\le h_{k+1}\epsilon_k.
\]
Let $\bar M$ linearly interpolate $M_k$, and for
$s\in[t_k,t_{k+1})$ set $\underline z(s)=z_k$ and
$r(s)=R_{k+1}/h_{k+1}$. On each open grid interval,
\[
 \frac{d}{ds}\bar z(s)
 =\frac{z_{k+1}-z_k}{h_{k+1}}
 =f(z_k)+\frac{M_{k+1}-M_k}{h_{k+1}}+r(s)
 =f(\underline z(s))+\frac{d}{ds}\bar M(s)+r(s).
\]
There are only finitely many grid points in any bounded time interval,
since $t_k\to\infty$. We may therefore integrate these identities
across full and fractional intervals to obtain
\[
 \bar z(t+s)-\bar z(t)
 =\bar M(t+s)-\bar M(t)
    +\int_t^{t+s}\bigl[f(\underline z(v))+r(v)\bigr]\,dv.
\]
Fix $H>0$ and $t\in[t_n,t_{n+1})$. For $v\ge t$,
$\|r(v)\|\le\epsilon_n^\star$ and
$\|\underline z(v)-\bar z(v)\|\le\Delta_n$.
For $v\in[t_k,t_{k+1}]$ with $k\ge n$, linear interpolation gives
\[
 \|\bar M(v)-M_n\|
 \le\max\{\|M_k-M_n\|,\|M_{k+1}-M_n\|\}
 \le\sup_{j\ge n}\|M_j-M_n\|.
\]
For $0\le s\le H$, it follows that
\[
 \|\bar M(t+s)-\bar M(t)\|
 \le\|\bar M(t+s)-M_n\|+\|\bar M(t)-M_n\|
 \le2\sup_{k\ge n}\|M_k-M_n\|.
\]
The two integral errors satisfy
\[
 \begin{aligned}
 \left\|\int_t^{t+s}r(v)\,dv\right\|
 &\le\int_t^{t+s}\epsilon_n^\star\,dv\le H\epsilon_n^\star,\\
 \left\|\int_t^{t+s}
   [f(\underline z(v))-\widehat f(\bar z(v))]\,dv\right\|
 &=\left\|\int_t^{t+s}
   [\widehat f(\underline z(v))-\widehat f(\bar z(v))]\,dv\right\|\\
 &\le L_f\int_t^{t+s}\|\underline z(v)-\bar z(v)\|\,dv
 \le L_fH\Delta_n.
 \end{aligned}
\]
The equality uses $\underline z(v)\in V$, where $f=\widehat f$.
Combining these bounds, and using the larger coefficient $4$ for
the noise term, gives
\[
 \begin{aligned}
 \sup_{0\le s\le H}\left\|\bar z(t+s)-\bar z(t)
       -\int_0^s\widehat f(\bar z(t+u))\,du\right\|
 &\le4\sup_{k\ge n}\|M_k-M_n\|+H\epsilon_n^\star+L_fH\Delta_n\\
 &=:\delta_n(H)\longrightarrow0.
 \end{aligned}
\]
Let $y(s)=\widehat\Phi(s,\bar z(t))$.
Subtracting $y(s)=\bar z(t)+\int_0^s\widehat f(y(u))\,du$ from the
approximate integral equation gives
\[
 \|\bar z(t+s)-y(s)\|
 \le\delta_n(H)+L_f\int_0^s\|\bar z(t+u)-y(u)\|\,du.
\]
Gr\"onwall yields
\[
 \sup_{0\le s\le H}
 \|\bar z(t+s)-\widehat\Phi(s,\bar z(t))\|
 \le e^{L_fH}\delta_n(H)\longrightarrow0,
\]
uniformly over $t\in[t_n,t_{n+1})$.
Choose $\delta_0>0$ such that $\widehat f=f$ on
$\Bigl\{z:\operatorname{dist}(z,\overline V)<\delta_0\Bigr\}\Subset U$.
For all sufficiently large $n$, both $\Delta_n<\delta_0/3$ and
$e^{L_fH}\delta_n(H)<\delta_0/3$. Therefore, throughout $[0,H]$,
\[
 \operatorname{dist}(y(s),\overline V)
 \le\|y(s)-\bar z(t+s)\|
       +\operatorname{dist}(\bar z(t+s),\overline V)<2\delta_0/3.
\]
The path $y$ consequently solves the original equation $\dot y=f(y)$
on this whole interval. Uniqueness identifies it with
$\Phi(s,\bar z(t))$, proving both existence and the desired tracking estimate.
Intersect the probability-one events for $H=1,2,\ldots$.
On their intersection, for any $H>0$ choose an integer $m\ge H$;
then
\[
 \sup_{0\le s\le H}\|\bar z(t+s)-\Phi(s,\bar z(t))\|
 \le\sup_{0\le s\le m}\|\bar z(t+s)-\Phi(s,\bar z(t))\|
 \longrightarrow0.
\]
This proves~\eqref{eq:common-tail-tracking} simultaneously for all $H>0$.
\end{proof}

\subsection{Proof of the uniform confinement and tracking estimate}
\label{sec:confinement-consequences}\label{sec:stochastic-escape-and-tracking}\label{sec:stochastic-probabilistic-setup}\label{sec:finite-time-trapping}
The continuous trapping region gives confinement and flow tracking
without stability of the selected equilibrium. The lemma's
critical-value hypothesis holds when the critical points are isolated,
since their set is then countable.

\begin{lemma}[Confinement and flow tracking]
\label{lem:confinement-and-tracking}\label{lem:hp-confinement-tracking}
Assume Assumption~\ref{ass:model},
Assumptions~\ref{ass:steps-refinement} and~\ref{ass:steps-summable},
Assumption~\ref{ass:long-time}(i)--(ii), and that
$F(\operatorname{Crit}(F))$ has empty interior.
There exist a compact set $K\Subset U$ and constants
$\Lambda_0,C,\rho_0>0$, independent of $\eta$, such that,
for $\rho_\eta\le\rho_0$ and every
$0\le\lambda\le\Lambda_0$, both conclusions below hold outside
an event of probability at most $Cs_\eta$:
\begin{enumerate}[label=(\roman*)]
\item $z_n^{\eta,\lambda}\in K$ for all sufficiently large $n$;
\item For every $H>0$,
\[
 \sup_{0\le s\le H}
 \|\bar z^{\eta,\lambda}(t+s)
   -\Phi_\lambda(s,\bar z^{\eta,\lambda}(t))\|
 \longrightarrow0\qquad(t\to\infty).
\]
\end{enumerate}
\end{lemma}

\begin{proof}
The regularity, growth, memory-rate, and critical-value assumptions
allow us to apply Lemma~\ref{lem:finite-time-trap}. Write $B,K_{\rm c}$
for its compact sets. Choose a bounded open $\mathcal D$ with
$K_{\rm c}\Subset\mathcal D\Subset U$ and set $K=\overline{\mathcal D}$.
We will compare on intervals of length between $1$ and $2$ with
the flow of $f_0$. $\Phi_0([0,2],B)\subset B$, while continuity of the flow and
Lemma~\ref{lem:finite-time-trap}(a) give
\[
 d:=\min\Bigl\{\operatorname{dist}(B,\mathcal D^c),
          \operatorname{dist}(\Phi_0([1,2],B),B^c)\Bigr\}>0.
\]
Fix bounds for $f_0$ and its Lipschitz constant on
$\overline{\mathcal D}$. All these bounds and the local moment constant
can be chosen independently of $\lambda\in[0,1]$.

Put $d_n=|a_n-a|+|b_n-b|$ and $c_0=\min(a,b)/2$.
The two autonomous fields differ only in the position component:
\begin{align*}
\begin{gathered}
 f_\lambda(x,m,v)-f_0(x,m,v)=(-\lambda x,0,0),\\
 \sup_{z\in K}\|f_\lambda(z)-f_0(z)\|
 \le\lambda\sup_{(x,m,v)\in K}\|x\|\le C_K\lambda.
 \end{gathered}
\end{align*}
By the triangle inequality and Lemma~\ref{lem:local-adamw-increments},
for $t_n\ge1$ and $z_n\in\mathcal D$, this gives
\begin{align*}
\begin{gathered}
 \|h_{n+1}^{-1}\mathbb E[z_{n+1}-z_n\mid\mathcal F_n]-f_0(z_n)\|
 \le C_K(\lambda+\eta+d_\eta+e^{-c_0t_n}),\\
 \mathbb E[\|z_{n+1}-z_n\|^p\mid\mathcal F_n]
 \le C_Kh_{n+1}^p.
 \end{gathered}
\end{align*}
The tracking estimate~\eqref{eq:common-stopped-tracking} on any
interval of length at most $2$, including interpolation, gives a constant
$C_*>0$ independent of $\lambda\in[0,1]$.
First choose $u>0$ with $C_*u<d/10$. Next choose $T\ge1$
large enough that $C_*e^{-c_0T}<d/10$ and
Lemma~\ref{lem:finite-time-trap}(b) applies. Choose
$0<\Lambda_0\le1$ below the trapping threshold for this $T$ and
such that $C_*\Lambda_0<d/10$. Then choose $0<\rho_0\le1$
with $C_*\rho_0<d/10$ and reduce $\rho_0$ if needed for the preceding
local tracking estimates. Since $\eta\le\rho_\eta$, all the required
step-size bounds hold whenever $\rho_\eta=\eta+d_\eta\le\rho_0$.
These choices give
\[
 C_*(u+\Lambda_0+\eta+d_\eta+e^{-c_0T})
 \le C_*(u+\Lambda_0+\rho_0+e^{-c_0T})<d/2.
\]
The thresholds may be decreased below to meet the finite-time entry
requirements.
The uniform interior-entry bound allows a bounded open
set $O$ with $\overline O\subset\operatorname{int}B$ and
\[
 \inf_{0\le\lambda\le\Lambda_0}
       \operatorname{dist}(z^\lambda(T),O^c)>0.
\]
Define the entry and confinement events by
\[
\begin{gathered}
N=N_\eta(T),\qquad E=\{z_N\in O\},\\
 \tau=\inf\{n\ge N:z_n\notin\mathcal D\}\qquad\text{and}\qquad
 \mathcal G_{\eta,\lambda}=E\cap\{\tau=\infty\},
\end{gathered}
\]
where $\inf\varnothing=\infty$. Thus on $\mathcal G_{\eta,\lambda}$,
$z_n\in\mathcal D\subset K$ for every $n\ge N$.
Set
\[
 \epsilon_{\rm ent}(\eta)
 :=\sup_{0\le\mu\le\Lambda_0}
     \mathbb P(z_{N_\eta(T)}^{\eta,\mu}\notin O).
\]
Let $d_O=\inf_{0\le\lambda\le\Lambda_0}
\operatorname{dist}(z^\lambda(T),O^c)>0$.
The continuous velocities are uniformly bounded near time $T$, so
$\sup_\lambda\|z^\lambda(t_N)-z^\lambda(T)\|\le C\eta$.
For small $\eta$, this is less than $d_O/4$. If
$\|z_N-z^\lambda(t_N)\|<d_O/4$, then
\[
 \begin{aligned}
 \operatorname{dist}(z_N,O^c)
 &\ge\operatorname{dist}(z^\lambda(T),O^c)
           -\|z_N-z^\lambda(T)\|\\
 &\ge d_O-\|z_N-z^\lambda(t_N)\|
           -\|z^\lambda(t_N)-z^\lambda(T)\|>d_O/2>0.
 \end{aligned}
\]
Thus $z_N\in O$, and consequently
\[
 \epsilon_{\rm ent}(\eta)
 \le\sup_{0\le\lambda\le\Lambda_0}
 \mathbb P\,\Bigl(
  \sup_{T\le t\le T+1}\|\bar z^{\eta,\lambda}(t)-z^\lambda(t)\|
                 \ge d_O/4\Bigr)
 {\le C\sum_{k\le N_\eta(T+2)}h_k^p\le Cs_\eta}
\]
{by Lemma~\ref{lem:fixed-tolerance-tracking}, uniformly in
$\lambda$.}

On $E$, the initial state lies in $O\subset B$.
Define $n_0=N$ and
$n_{j+1}=\min\{n>n_j:t_n-t_{n_j}\ge1\}$.
Each block has length in $[1,1+\eta]\subset[1,2]$.
For a block starting in $B$, compare with
$y(t)=\Phi_0(t-t_{n_j},z_{n_j})$, stopping at the first exit
$\tau_j=\inf\{k\ge n_j:z_k\notin\mathcal D\}$.
Let $M_k^{(j)}$ be the stopped noise from
Section~\ref{sec:stopped-noise-setup}, with $N=n_j$,
$E=\{z_{n_j}\in B\}$, and $V=\mathcal D$.
Thus $M_{n_j}^{(j)}=0$. Lemma~\ref{lem:stopped-tracking} gives
\[
 \max_{n_j\le k\le n_{j+1}\wedge\tau_j}\|z_k-y(t_k)\|
 \le C_*\left(\max_{n_j\le k\le n_{j+1}}\|M_k^{(j)}\|
                    +\lambda+\eta+d_\eta+e^{-c_0T}\right).
\]
Here we use $\epsilon_k=C_K(\lambda+\eta+d_\eta+e^{-c_0t_k})$
in the tracking lemma. The interval has length at most $2$, so
\begin{align*}
\begin{gathered}
 \sum_{k=n_j}^{n_{j+1}-1}h_{k+1}\epsilon_k
 \le C_K(\lambda+\eta+d_\eta+e^{-c_0T})
          (t_{n_{j+1}}-t_{n_j}) 
 \le2C_K(\lambda+\eta+d_\eta+e^{-c_0T}),\\
 \sum_{k=n_j}^{n_{j+1}-1}h_{k+1}^2
 \le\eta(t_{n_{j+1}}-t_{n_j})\le2\eta.
 \end{gathered}
\end{align*}
The additional interpolation error, bounded by $C_K\eta$, is absorbed into $C_*$.

When $\max_k\|M_k^{(j)}\|\le u$, the error is less than $d/2$.
If $\tau_j\le n_{j+1}$, then $z_{\tau_j}\in\mathcal D^c$, while
$y(t_{\tau_j})\in B$. Consequently,
\[
 d\le\operatorname{dist}(B,\mathcal D^c)
 \le\|z_{\tau_j}-y(t_{\tau_j})\|<d/2,
\]
a contradiction. The interpolation also stays in $\mathcal D$,
since it is within $d/2$ of the reference orbit in $B$.
At the endpoint, $y(t_{n_{j+1}})\in\Phi_0([1,2],B)$ has distance
at least $d$ from $B^c$. Thus $z_{n_{j+1}}\notin B$ would give the
same contradiction, and $z_{n_{j+1}}\in B$. Define
\[
 B_j=\Bigl\{\bar z([t_{n_j},t_{n_{j+1}}])\subset\mathcal D,
                              \ z_{n_{j+1}}\in B\Bigr\}.
\]
The preceding estimate shows that
\[
 \{z_{n_j}\in B\}\cap B_j^c
 \subset\left\{\max_{n_j\le k\le n_{j+1}}\|M_k^{(j)}\|>u\right\}.
\]
Therefore, on $\{z_{n_j}\in B\}$, conditional Markov and
\eqref{eq:stopped-noise-bound} give
\[
\mathbb P(B_j^c\mid\mathcal F_{n_j})
 \le u^{-p}\mathbb E\!\left[
       \max_{n_j\le k\le n_{j+1}}\|M_k^{(j)}\|^p
        \,\middle|\,\mathcal F_{n_j}\right] 
 \le C\sum_{k=n_j+1}^{n_{j+1}}h_k^p,
\]
where $u^{-p}$ is absorbed into $C$.
As in~\eqref{eq:stable-first-failure}, sum over the first failed block.
More explicitly, set $A_0=E$ and $A_j=E\cap\bigcap_{i<j}B_i$.
For every integer $J\ge1$, conditioning on $\mathcal F_N$ gives on $E$
\[
 \begin{aligned}
 \mathbb P\,\Bigl(\bigcup_{j<J}B_j^c\,\Bigm|\,\mathcal F_N\Bigr)
 &=\sum_{j<J}\mathbb E\!\left[
   \mathbf1_{A_j}\mathbb P(B_j^c\mid\mathcal F_{n_j})
   \,\middle|\,\mathcal F_N\right]\\
 &\le C\sum_{j<J}\sum_{k=n_j+1}^{n_{j+1}}h_k^p
           \mathbb E[\mathbf1_{A_j}\mid\mathcal F_N] 
 \le C\sum_{k=N+1}^{n_J}h_k^p.
 \end{aligned}
\]
The second line uses $z_{n_j}\in B$ on $A_j$; the last uses
$\mathbb E[\mathbf1_{A_j}\mid\mathcal F_N]\le1$ and disjoint index blocks.
The finite unions increase with $J$. Conditional monotone convergence,
and the fact that an exit requires a failed block, therefore give
\[
 \mathbb P(\tau<\infty\mid\mathcal F_N)
 \le C\sum_{k>N}h_k^p\qquad\text{on }E.
\]
Since $\mathcal G_{\eta,\lambda}=E\cap\{\tau=\infty\}$,
the tower property gives
\[
 \begin{aligned}
 \mathbb P(\mathcal G_{\eta,\lambda}^c)
 &=\mathbb P(E^c)+\mathbb P(E\cap\{\tau<\infty\})\\
 &=\mathbb P(E^c)+\mathbb E[
       \mathbf1_E\mathbb P(\tau<\infty\mid\mathcal F_N)]\\
 &\le\mathbb P(E^c)+C\mathbb P(E)\sum_{k>N}h_k^p
 \le\epsilon_{\rm ent}(\eta)+Cs_\eta,
 \end{aligned}
\]
and hence
\begin{equation}\label{eq:hp-good-event}
 \mathbb P(\mathcal G_{\eta,\lambda}^c)
 {\le C\left(
 \sum_{k\le N_\eta(T+2)}h_k^p+\sum_{k>N}h_k^p\right)
 \le C's_\eta},
 \qquad s_\eta=\sum_{n\ge1}h_n^p.
\end{equation}
The constants and the entry-error bound are uniform for
$0\le\lambda\le\Lambda_0$.

For late-time tracking, we use $f_\lambda$ as the reference field.
Its normalized drift error is
$\epsilon_n=C(h_{n+1}+d_{n+1}+e^{-c_0t_n})$ by
Lemma~\ref{lem:local-adamw-increments}.
For each fixed $\eta$, Assumption~\ref{ass:steps-summable} gives
\[
 \sum_nh_n^p<\infty\ \Longrightarrow\ h_{n+1}\to0\qquad\text{and}\qquad d_{n+1}=|a_{n+1}-a|+|b_{n+1}-b|\to0.
\]
Together with $t_n\to\infty$, these limits give $\epsilon_n\to0$.
Lemma~\ref{lem:confined-tail-tracking}, with entry event $E$ and
region $\mathcal D$, gives, almost surely on
$\mathcal G_{\eta,\lambda}=E\cap\{\tau=\infty\}$,
\[
 z_{n+1}-z_n\to0\qquad\text{and}\qquad \operatorname{dist}(\bar z(t),K)\to0,
\]
and for every $H>0$,
\begin{equation}\label{eq:late-flow-tracking}
 \sup_{0\le s\le H}
 \|\bar z(t+s)-\Phi_\lambda(s,\bar z(t))\|\to0
 \qquad(t\to\infty).
\end{equation}
Both conclusions therefore hold almost surely on
$\mathcal G_{\eta,\lambda}$, and~\eqref{eq:hp-good-event} gives the
claimed probability bound uniformly in $\lambda$.
\end{proof}

\section{Proof of Theorem~\ref{thm:conditional-local-residence}}
\label{app:conditional-local-proof}
We apply the local increment, return, and flow-tracking estimates
established in Appendix~\ref{app:auxiliary-proofs}.

\smallskip
\begin{proof}[Proof of Theorem~\ref{thm:conditional-local-residence}]
Apply Lemma~\ref{lem:local-stable-return} to the theorem's equilibrium
$e$ and local position set $V_x$. For the prescribed $r>0$, keep its
balls $K,D$, return length $L\ge1$, entry threshold $T_0$, and
smallness threshold $\rho_0$. Write $K=\overline B_\delta(e)$ and
$D=B_R(e)$, so $0<\delta<R<r$.
Here $K$ is the smaller starting and return region, and $D$ is the
larger neighborhood in which we control residence.
Fix the theorem's deterministic index $N$ and set $E=\{z_N\in K\}$.
The lemma gives \eqref{eq:local-return-failure} at every return index;
its proof defines the stopped increments using only local integrability.

Let $n_0=N$ and define
$n_{j+1}=\min\{n>n_j:t_n-t_{n_j}\ge L\}$ for $j\ge0$. For
$B_j=\Bigl\{\bar z([t_{n_j},t_{n_{j+1}}])\subset D,
 z_{n_{j+1}}\in K\Bigr\}$ and $A_j=E\cap\bigcap_{i<j}B_i$, the events
$A_j\cap B_j^c$ are disjoint and $A_j\in\mathcal F_{n_j}$.
For every integer $m\ge1$, conditioning on $\mathcal F_N$ and using
the tower property gives, on $E$,
\[
\mathbb P\,\Bigl(\bigcup_{j<m}B_j^c\,\Bigm|\,\mathcal F_N\Bigr)
 =\sum_{j<m}\mathbb E\!\left[
 \mathbf1_{A_j}\mathbb P(B_j^c\mid\mathcal F_{n_j})
 \,\middle|\,\mathcal F_N\right] 
 \le C\sum_{j<m}\sum_{k=n_j+1}^{n_{j+1}}h_k^p
 =C\sum_{k=N+1}^{n_m}h_k^p.
\]
Thus the probability of a failed return is bounded, on $E$, by
\begin{equation}\label{eq:conditional-return-budget}
 \mathbb P\,\Bigl(
 \bar z([t_N,t_{n_m}])\not\subset D
 \text{ or }\exists j\in\{1,\ldots,m\}:z_{n_j}\notin K
 \,\Bigm|\,\mathcal F_N\Bigr)
 \le C\sum_{k=N+1}^{n_m}h_k^p.
\end{equation}
For a horizon $H\ge1$, choose the first endpoint $n_m$ with
$t_{n_m}\ge t_N+H$.
Since $t_{n_m}-t_N<H+L+\eta$ and $\eta\le1$,
\[
 \sum_{k=N+1}^{n_m}h_k^p
 \le\eta^{p-1}(t_{n_m}-t_N)
 \le\eta^{p-1}(H+L+1).
\]
Successful blocks cover the entire interval,
including fractional grid intervals. Since $D=B_R(e)$ and $R<r$,
this proves~\eqref{eq:conditional-local-horizon}.
Here $C_L$ is the tracking constant on each block, $u>0$ is its fixed
noise tolerance, and $c_0=\min(a,b)/2$, as in the proof of
Lemma~\ref{lem:local-stable-return}. The choices of $T_0,\rho_0$ only ensure
$C_L(u+\rho_\eta+e^{-c_0T_0})<\min(R/2,\delta/2)$ and are
independent of $N,H,m$.

Under Assumption~\ref{ass:steps-summable}, conditional monotone convergence bounds
the probability that any return fails by $C\sum_{k>N}h_k^p$, on $E$.
On the event that all returns succeed, the iterates stay in $D$ and visit $K$ at every
return endpoint. Put $\tau_D=\inf\{k\ge N:z_k\notin D\}$.
Lemma~\ref{lem:confined-tail-tracking} applies with
$\epsilon_n=C(h_{n+1}+|a_{n+1}-a|+|b_{n+1}-b|+e^{-c_0t_n})\to0$;
its proof likewise needs only the stopped local increments defined in
Lemma~\ref{lem:local-stable-return}.
For any $\epsilon>0$, uniform attraction supplies $H_\epsilon$ with
$\Phi_\lambda([H_\epsilon,\infty),K)\subset B_{\epsilon/2}(e)$.
For all sufficiently late $t$, select the return endpoint satisfying
$t_{n_j}\le t-H_\epsilon<t_{n_{j+1}}$.
Then $H_\epsilon\le t-t_{n_j}\le H_\epsilon+L+1$ and $j\to\infty$.
Late-time tracking on this fixed window makes $\bar z(t)$ within
$\epsilon/2$ of $\Phi_\lambda(t-t_{n_j},z_{n_j})$ eventually.
Hence $\bar z(t)\to e$, almost surely on the infinite successful-return
event. The exceptional null set has zero conditional probability
almost surely, proving the conditional convergence bound.
\end{proof}

\section{Proof of Theorem~\ref{thm:stochastic-residence-convergence}}
\label{app:proof-theorem2}\label{sec:stochastic-residence}
\label{sec:stochastic-long-time}\label{sec:stochastic-high-probability}\label{sec:stochastic-point-proof}
We prove parts (a)--(d) in order. The deterministic equilibrium
$e_\lambda$ is supplied by Lemma~\ref{thm:continuous-entrance-convergence};
the stochastic estimates used in the four parts are proved in
Appendix~\ref{app:auxiliary-proofs}.

\subsection{Proof of Theorem~\ref{thm:stochastic-residence}}
\label{sec:growing-window}\label{sec:growing-window-proof}
\label{sec:logarithmic-residence-proof}
\begin{proof}[Proof of Theorem~\ref{thm:stochastic-residence}]
The critical set is closed and isolated, hence finite on compact sets.
It is therefore countable, and its critical values have empty interior.
The tracking estimate in Steps 1--4 uses only
Assumption~\ref{ass:model}, Assumption~\ref{ass:steps-refinement},
Assumption~\ref{ass:long-time}(i)--(ii), and this critical-value condition.

\smallskip
\noindent\textbf{Step 1. A common bounded region.}
Apply Lemma~\ref{lem:finite-time-trap} under these assumptions,
and take its compact set $K$.
Choose $T_0>1$ sufficiently large in part (b), then take its
threshold $\Lambda_0$. The bound for $t\ge T_0$ in part (b) gives
\[
 z^\lambda(t)\in K\Subset U
 \quad(t\ge T_0,\ 0\le\lambda\le\Lambda_0).
\]
Choose a bounded open $V$ with $K\Subset V\Subset U$, and put
$d_0=\operatorname{dist}(K,V^c)>0$.
The bound~\eqref{eq:sampling-moment} applies both on the position
projection of $\overline V$ and on the position ball in
Lemma~\ref{lem:quantitative-entrance} with $\tau=T_0/2$, $T=T_0+1$.

Recall that $f_\lambda^{\mathrm{corr}}(t,z)$ is the bias-corrected vector field
in~\eqref{eq:normalized}. On $[T_0,\infty)\times\overline V$,
these drifts are uniformly bounded
and Lipschitz in time and state. A cutoff supported in $U$ gives
extensions with a common state Lipschitz constant $L\ge1$, uniformly
for $0\le\lambda\le\Lambda_0$. The reference velocity is bounded,
and its Euler quadrature error on a step of length $h_{n+1}$ is
$O(h_{n+1}^2)$.
Set
\begin{equation}\label{eq:growing-window-scale}
 q=\frac{p-1}{4p},\qquad c=\frac{q}{2L}\qquad\text{and}\qquad
 n_\eta=N_\eta(T_0).
\end{equation}
Since $T_0\le t_{n_\eta}\le T_0+\eta$,
Lemma~\ref{lem:quantitative-entrance} gives an initialization
constant $C_0>0$ and the event
\[
 E_0=\Bigl\{\|z_{n_\eta}-z^\lambda(t_{n_\eta})\|\le C_0\rho_\eta^q\Bigr\}\qquad\text{and}\qquad \mathbb P(E_0^c)\le C\eta^{(p-1)/2}.
\]
For small $\eta$, this $\mathcal F_{n_\eta}$-measurable event implies
$z_{n_\eta}\in V$.

\smallskip
\noindent\textbf{Step 2. Single-step errors.}
By Lemma~\ref{lem:local-adamw-increments}, on $\{z_n\in V\}$,
\[
 \begin{aligned}
 &\|\mathbb E[z_{n+1}-z_n\mid\mathcal F_n]
             -h_{n+1}f_\lambda^{\mathrm{corr}}(t_n,z_n)\|\\
 &\quad\le
 \|\mathbb E[z_{n+1}-z_n\mid\mathcal F_n]
             -h_{n+1}f_{\lambda,n}(z_n)\|
 +h_{n+1}\|f_{\lambda,n}(z_n)-f_\lambda^{\mathrm{corr}}(t_n,z_n)\|\\
 &\quad\le Ch_{n+1}^2+Ch_{n+1}\rho_\eta
 \le C'h_{n+1}\rho_\eta,
 \end{aligned}
\]
where the last inequality uses $h_{n+1}\le\eta\le\rho_\eta$.
Writing $e_n$ for the conditional drift residual, we combine
this estimate with the increment moment bound to obtain
\begin{equation}\label{eq:residence-one-step}
 \begin{gathered}
 \mathbb E[z_{n+1}-z_n\mid\mathcal F_n]
   =h_{n+1}f_\lambda^{\mathrm{corr}}(t_n,z_n)+e_n
   ,\qquad \|e_n\|\le Ch_{n+1}\rho_\eta,\\
 \mathbb E[\|z_{n+1}-z_n\|^p\mid\mathcal F_n]
   \le Ch_{n+1}^p \qquad(z_n\in V).
 \end{gathered}
\end{equation}
These estimates require $z_n\in V$, with no restriction on $z_{n+1}$.

\smallskip
\noindent\textbf{Step 3. Tracking through the first possible exit.}
Apply Lemma~\ref{lem:stopped-tracking} with $N=n_\eta$,
entry event $E_0$, field $b=f_\lambda^{\mathrm{corr}}$, and $\epsilon_n=C\rho_\eta$.
Here $\tau_V$ is the first exit from $V$ after $n_\eta$, and $M_k$
is the accumulated centered update, stopped through that exit. It
starts at zero at $n_\eta$ and vanishes outside $E_0$.
For $H\ge1$, put $J=N_\eta(T_0+H)$.
The step-size bound and the definition of the final grid index imply
\[
 \sum_{n=n_\eta}^{J-1}h_{n+1}^p
 \le\eta^{p-1}(t_J-t_{n_\eta})
 \le\eta^{p-1}(H+\eta).
\]
The tower property and~\eqref{eq:stopped-noise-bound} give
\[
\mathbb E\max_{n_\eta\le k\le J}\|M_k\|^p
 =\mathbb E\!\left[\mathbb E\!\left[
    \max_{n_\eta\le k\le J}\|M_k\|^p
    \,\middle|\,\mathcal F_{n_\eta}\right]\right] 
 \le C\sum_{n=n_\eta}^{J-1}h_{n+1}^p
 \le C\eta^{p-1}(H+\eta).
\]
Markov's inequality, with threshold $\rho_\eta^q$, therefore gives
\begin{equation}\label{eq:window-noise}
 \mathbb P\,\Bigl(\max_{n_\eta\le k\le J}\|M_k\|>\rho_\eta^q\Bigr)
 \le C(1+H)\eta^{p-1}\rho_\eta^{-p q}.
\end{equation}

On $E_0$ and the complementary event in~\eqref{eq:window-noise},
use $y=z^\lambda$ in~\eqref{eq:common-stopped-tracking}.
The reference remains in $K\Subset V$, its initial error is at most
$C_0\rho_\eta^q$, and $t_J-t_{n_\eta}\le H+\eta$.
Since $\sum_{n=n_\eta}^{J-1}h_{n+1}^2\le\eta(H+\eta)$ and
$\eta\le\rho_\eta$, the result is
\begin{equation}\label{eq:stopped-tracking}
 \max_{n_\eta\le k\le J\wedge\tau_V}\|z_k-z^\lambda(t_k)\|
 \le C e^{L(H+\eta)}
        \bigl[\rho_\eta^q+\rho_\eta(1+H)\bigr].
\end{equation}
All constants are independent of $H$ and $\lambda$.
If the bound is less than $d_0$ and $\tau_V\le J$, then
\[
 d_0\le\operatorname{dist}(z_{\tau_V},K)
 \le\|z_{\tau_V}-z^\lambda(t_{\tau_V})\|<d_0,
\]
a contradiction. Thus $\tau_V>J$ on these events. Linear interpolation adds at most $C\eta$
to the tracking error, by the bounded reference velocity.

\smallskip
\noindent\textbf{Step 4. Choice of the window length.}
Fix a deterministic time $A\ge T_0+1$ and take
$H=A-T_0+c\log(1/\rho_\eta)$, with $q,c$ from
\eqref{eq:growing-window-scale}. Since $Lc=q/2$, we have
\[
 e^{L(H+\eta)}
 =e^{L(A-T_0+\eta)}\rho_\eta^{-Lc}
 \le C_A\rho_\eta^{-q/2}.
\]
The right-hand side of~\eqref{eq:stopped-tracking} is consequently bounded by
\[
 C_A\left[\rho_\eta^{q/2}
   +\rho_\eta^{1-q/2}(1+\log(1/\rho_\eta))\right]
 \le C_A'\rho_\eta^{q/2}.
\]
The last inequality follows from
\[
 \frac{\rho_\eta^{1-q/2}(1+\log(1/\rho_\eta))}
      {\rho_\eta^{q/2}}
 =\rho_\eta^{1-q}(1+\log(1/\rho_\eta))\longrightarrow0,
\]
since $q<1$. Thus the bound is less than $d_0$ for small $\eta$.
Also $\eta\le\rho_\eta<1$ gives
\[
 \rho_\eta^{-pq}\le\eta^{-pq}\qquad\text{and}\qquad
 1+H\le C_A(1+\log(1/\eta)).
\]
Hence the probability in~\eqref{eq:window-noise} is at most
\[
 C_A(1+\log(1/\eta))\eta^{p-1-p q}.
\]
Adding the initial failure bound and using $p-1-pq=3(p-1)/4$ gives,
for every fixed $A\ge T_0+1$ and all sufficiently small $\eta$,
\begin{equation}\label{eq:growing-window-tracking}
 \begin{aligned}
 &\sup_{0\le\lambda\le\Lambda_0}\mathbb P\,\Bigl(
   \sup_{t_{n_\eta}\le t\le A+c\log(1/\rho_\eta)}
   \|\bar z^{\eta,\lambda}(t)-z^\lambda(t)\|>C_A\rho_\eta^{q/2}
   \Bigr)\\
 &\hspace{12mm}\le C_A\left[
    \eta^{(p-1)/2}+(1+\log(1/\eta))\eta^{3(p-1)/4}\right].
 \end{aligned}
\end{equation}
Here $C_A$ and the upper bound on $\eta$ are independent of
$\lambda\in[0,\Lambda_0]$. Thus the tracking error tends to zero
on a window whose length grows like $\log(1/\rho_\eta)$.

\smallskip
\noindent\textbf{Step 5. Residence near the equilibrium.}
Lemma~\ref{thm:continuous-entrance-convergence}
gives, for every sufficiently small fixed $\lambda>0$, a deterministic
$e_\lambda\in\mathcal E_\lambda$ with $z^\lambda(t)\to e_\lambda$.
Choose $\Lambda>0$ inside this decay range and no larger than
the threshold $\Lambda_0$ chosen in Step 1; keep $T_0,c$ fixed.
Throughout the proofs of Theorem~\ref{thm:stochastic-residence-convergence},
we take $\Lambda$ to be the minimum of the positive decay thresholds
required for its four parts, under their respective hypotheses.
These thresholds depend only on the fixed data and are chosen before
$\eta$, $\lambda$, and the residence radius. All estimates remain valid
on the resulting common interval $0<\lambda\le\Lambda$.

Fix $0<\lambda\le\Lambda$ and $r>0$.
Choose $T=T(\lambda,r)\ge T_0+1$ so that
$\|z^\lambda(t)-e_\lambda\|<r/3$ for all $t\ge T$.
Use~\eqref{eq:growing-window-tracking} with $A=T$.
For small $\eta$, its starting grid time lies below $T$, its error
threshold $C_T\rho_\eta^{q/2}$ is less than $r/3$, and its failure
probability tends to zero. On the resulting event, throughout the
residence window,
\[
 \|\bar z^{\eta,\lambda}(t)-e_\lambda\|
 \le \|\bar z^{\eta,\lambda}(t)-z^\lambda(t)\|
      +\|z^\lambda(t)-e_\lambda\|<2r/3<r.
\]
Consequently, whenever $C_T\rho_\eta^{(p-1)/(8p)}<r/3$ and the
preceding smallness conditions hold,
\[
 \mathbb P\,\Bigl(
 \sup_{T\le t\le T+c\log(1/\rho_\eta)}
 \|\bar z^{\eta,\lambda}(t)-e_\lambda\|\ge r\Bigr)
 \le C_T\left[\eta^{(p-1)/2}
 +(1+\log(1/\eta))\eta^{3(p-1)/4}\right].
\]
Since $p>1$,
\[
 (1+\log(1/\eta))\eta^{(p-1)/4}\longrightarrow0
 \qquad(\eta\downarrow0).
\]
Thus, for sufficiently small $\eta$,
\[
 \eta^{(p-1)/2}+(1+\log(1/\eta))\eta^{3(p-1)/4}
 \le 2\eta^{(p-1)/2}.
\]
After enlarging $C_T$, the failure probability is therefore bounded by
$C_T\eta^{(p-1)/2}$.
Tracking in~\eqref{eq:growing-window-tracking} is uniform on its compact
decay range; the residence time $T=T(\lambda,r)$ and $C_T$ here need
not be uniform in $\lambda$. This proves~\eqref{eq:stochastic-residence}.
\end{proof}

\subsubsection{Time intervals expressed in terms of the step-size bound}
If $d_\eta=O(\eta^\gamma)$ for some $\gamma>0$, Theorem~\ref{thm:stochastic-residence}
also holds with the shorter window $c_\gamma\log(1/\eta)$, where
$c_\gamma=\tfrac12c\min\{1,\gamma\}$. This includes the exponential
choices $\alpha_n=e^{-ah_n}$, $\beta_n=e^{-bh_n}$, for which
$d_\eta=O(\eta)$.
Indeed, if
$d_\eta=O(\eta^\gamma)$ and $\theta_\gamma=\min\{1,\gamma\}$, then
$\rho_\eta\le C\eta^{\theta_\gamma}$. Thus, for small $\eta$,
\[
 c\log(1/\rho_\eta)
 \ge c\theta_\gamma\log(1/\eta)-c\log C
 \ge c_\gamma\log(1/\eta).
\]
Restricting the residence event to this shorter window proves the
claim. With exact rates, $\rho_\eta=\eta$, so the original constant
$c$ applies.

\subsection{Proof of Theorem~\ref{cor:stable-equilibrium-residence}}
\label{sec:stable-equilibrium-residence}
\begin{proof}[Proof of Theorem~\ref{cor:stable-equilibrium-residence}]
Lemma~\ref{lem:stable-window-control} gives~\eqref{eq:stable-equilibrium-residence}
with entry time, constants, and smallness thresholds independent of
$H\ge1$. Taking $H=\eta^{-\kappa}$ gives
\[
 C(1+\eta^{-\kappa})\eta^{p-1}
 \le 2C\eta^{p-1-\kappa}\longrightarrow0,
 \qquad 0<\kappa<p-1,
\]
with the same entry time and thresholds for every such $\kappa$.
\end{proof}

\subsection{Proof of Theorem~\ref{thm:stochastic-high-probability-point}}
\label{sec:derived-convergence-criterion}
\label{sec:stochastic-nondegenerate-proof}\label{sec:nondegenerate-limit-proof}
Late-time flow tracking is defined by~\eqref{eq:autonomous-flow-tracking}
in Appendix~\ref{sec:confined-tail-tracking}.
For a continuous path
$w:[t_0,\infty)\to U$, define
\[
 \omega(w):=\Bigl\{q\in\mathbb R^{3d}:\text{ there are }t_k\to\infty
                         \text{ with }w(t_k)\to q\Bigr\}.
\]

\begin{citedlemma}{Discreteness of limit sets}{\citealp[Lemma~C.8, nondegenerate case]{WangNing2026}}
\label{lem:nondegenerate-limit-set}
Assume the regularity condition (\ref{ass:model-regularity}) and
Assumption~\ref{ass:long-time}(i)--(iii), (v).
For every nonempty compact $K\subset U$, there exists $\Lambda>0$
such that, for every fixed $0<\lambda\le\Lambda$, the
following holds. If a continuous path $w:[t_0,\infty)\to U$ has
range with compact closure in $U$, tracks $\Phi_\lambda$ on late time intervals,
and has $\omega(w)\subset K$,
then $\omega(w)$ is discrete.
The threshold is independent of the path $w$.
\end{citedlemma}
Under nondegeneracy, the critical components are isolated points with
Hessian nullity zero. The manifolds supplied by the cited result are
therefore zero-dimensional and hence discrete, which gives the stated
conclusion.

\paragraph{A common threshold for all tracking paths.}
Let $w$ be a continuous path with compact range closure satisfying
\eqref{eq:autonomous-flow-tracking}, and put $L=\omega(w)$.
This limit set is nonempty, compact, and connected, and every orbit
through $L$ is complete and remains
in $L$. These properties follow by taking limits of fixed-length
tracked segments; connectedness also follows from the nested closures
of the continuous tails. For a fixed compact $K\Subset U$ containing
$L$, \citet[Lemma~C.6]{WangNing2026} supply a deterministic localization
bound $\rho_K(\lambda)$ such that
\[
 \max_{z\in L}\operatorname{dist}(z,\mathcal E_0)
 \le\rho_K(\lambda)\qquad\text{and}\qquad \rho_K(\lambda)\longrightarrow0,
\]
with one threshold for all such paths with $L\subset K$. Its proof
uses compactness and the chain-transitivity of tracking-path limit
sets.
Under nondegeneracy, only finitely many critical points meet a compact
neighborhood of the position projection of $K$. Apply the local
reduction of \citet[Lemma~C.7]{WangNing2026} at this finite collection and take
the minimum of its thresholds. The neighborhoods can be disjoint.
For sufficiently small $\lambda$, uniform localization gives
$L\subset\bigcup_j V_j$ for these disjoint neighborhoods $V_j$.
Since $L$ is connected, $L\subset V_j$ for one $j$.
For each $z\in L$, complete invariance gives
$\Phi_\lambda(\mathbb R,z)\subset L\subset V_j$.
The cited local reduction therefore places this entire orbit,
and in particular $z$, on the zero-dimensional local invariant manifold. Thus $L$ is
discrete, with the threshold fixed before the path is chosen.
This gives exactly the robust assertion of
Lemma~\ref{lem:nondegenerate-limit-set}.

\smallskip
\begin{proof}[Proof of Theorem~\ref{thm:stochastic-high-probability-point}]
We first give the deterministic argument. Assume the regularity
condition (\ref{ass:model-regularity}) and
Assumption~\ref{ass:long-time}(i)--(iii), (v).
Fix a nonempty compact $K\subset U$. Choose $\Lambda_K>0$ from
Lemma~\ref{lem:nondegenerate-limit-set}; it is independent
of the path. For $0<\lambda\le\Lambda_K$ and an initial time
$t_0\in\R$, consider a continuous path
$w:[t_0,\infty)\to U$ with $\operatorname{dist}(w(t),K)\to0$
that tracks $\Phi_\lambda$ on late time intervals.

Choose $r_K>0$ so that
\[
 K_{r_K}:=\Bigl\{z:\operatorname{dist}(z,K)\le r_K\Bigr\}\Subset U.
\]
Since $\operatorname{dist}(w(t),K)\to0$, there is $T_1\ge t_0$ such that
$w([T_1,\infty))\subset K_{r_K}$. Hence
\[
 \overline{w([t_0,\infty))}
 \subset w([t_0,T_1])\cup K_{r_K}\Subset U.
\]
The right side is compact. Thus any sequence of times tending to
infinity has a subsequence along which $w$ converges, so
$L=\omega(w)$ is nonempty. If $w(t_j)\to q$ with $t_j\to\infty$, then
\[
 \operatorname{dist}(q,K)
 \le\|q-w(t_j)\|+\operatorname{dist}(w(t_j),K)\longrightarrow0.
\]
Since $K$ is closed, $q\in K$, proving $L\subset K$.
Moreover,
\[
 L=\bigcap_{T\ge t_0}\overline{\{w(t):t\ge T\}}
\]
is connected, since the sets in this intersection are nonempty,
compact, connected, and nested.

By Lemma~\ref{lem:nondegenerate-limit-set}, $L$ is discrete.
Since $L$ is connected,
$L=\{e\}$ for some $e\in K$.
To see that $w(t)\to e$, suppose otherwise. Then for some
$\epsilon>0$ there are $t_j\to\infty$ with $\|w(t_j)-e\|\ge\epsilon$.
Compactness gives a convergent subsequence, whose limit belongs to $L$
and differs from $e$, a contradiction.
For all sufficiently small fixed $h>0$, the local flow is defined
from $e$ and nearby points. Since $w(t)\to e$, continuity of the
flow and~\eqref{eq:autonomous-flow-tracking} give
\[
 \begin{aligned}
 \|\Phi_\lambda(h,e)-e\|
 &\le\|\Phi_\lambda(h,e)-\Phi_\lambda(h,w(t))\|\\
 &\quad+\|\Phi_\lambda(h,w(t))-w(t+h)\|
       +\|w(t+h)-e\|\longrightarrow0.
 \end{aligned}
\]
The left side is independent of $t$, so $\Phi_\lambda(h,e)=e$.
It follows that
\[
 f_\lambda(e)=\lim_{h\downarrow0}
          \frac{\Phi_\lambda(h,e)-e}{h}=0,
\]
and hence $e\in K\cap\mathcal E_\lambda$.

We now apply this argument to the stochastic interpolation.
By Assumption~\ref{ass:long-time}(v), the critical set is isolated and
hence countable, so its critical values have empty interior. Together
with Assumptions~\ref{ass:model}, \ref{ass:steps-refinement},
\ref{ass:steps-summable}, and~\ref{ass:long-time}(i)--(ii),
this gives Lemma~\ref{lem:confinement-and-tracking}.
For its fixed compact set $K$, choose the common $\Lambda$ no larger
than the confinement threshold and the path-independent threshold
$\Lambda_K$ chosen at the start of this proof.
Fix $0<\lambda\le\Lambda$. On the event $\mathcal G_{\eta,\lambda}$ constructed in the proof of
Lemma~\ref{lem:confinement-and-tracking}, we have almost surely $\operatorname{dist}(\bar z(t),K)\to0$ and late-time flow tracking.
Since $K\Subset U$ and $\operatorname{dist}(\bar z(t),K)\to0$,
the interpolation belongs to $U$ for all sufficiently large times.
Apply the deterministic argument in this proof to this tail. This gives
$\bar z(t)\to e_\infty\in\mathcal E_\lambda$, and evaluating
at $t_n$ gives $z_n\to e_\infty$. Finally,
\[
 \sup_{0<\lambda\le\Lambda}
 \mathbb P\,\Bigl(\nexists e_\infty\in\mathcal E_\lambda:
                         z_n^{\eta,\lambda}\to e_\infty\Bigr)
 {\le Cs_\eta\longrightarrow0}.
\]
This proves~\eqref{eq:hp-point-convergence}.
\end{proof}

\subsection{Proof of Theorem~\ref{cor:stable-equilibrium-selection}}
\label{sec:stable-equilibrium-selection}\label{sec:stable-selection-proof}
\begin{proof}[Proof of Theorem~\ref{cor:stable-equilibrium-selection}]
Fix $\lambda$ and any $r>0$. Use the sets
$D=B_R(e_\lambda)$ and $K=\overline B_\delta(e_\lambda)$, entry time
$T_0$, return length $L$, and indices $n_j$ constructed in the proof of
Lemma~\ref{lem:stable-window-control}. Set $N=n_0=N_\eta(T_0)$ and
recall its event
\[
 G_\infty=\{z_N\in K\}\cap\bigcap_{j\ge0}
 \Bigl\{\bar z([t_{n_j},t_{n_{j+1}}])\subset D,\ z_{n_{j+1}}\in K\Bigr\}.
\]
The intervals satisfy $L\le t_{n_{j+1}}-t_{n_j}\le L+\eta$.

The bound for $G_\infty$ in~\eqref{eq:stable-return-budget} gives
\begin{equation}\label{eq:stable-selection-capture}
 \mathbb P(G_\infty^c)
 {\le C_\lambda\left(
 \sum_{k\le N_\eta(T_0+2)}h_k^p+\sum_{n>N}h_n^p\right)
 \le C_\lambda's_\eta}.
\end{equation}
On $G_\infty$, all iterates after $N$ belong to $D$ and every
return state $z_{n_j}$ belongs to $K$.

Set $d_n:=|a_n-a|+|b_n-b|$ and $c_0:=\min(a,b)/2$.
Apply Lemma~\ref{lem:confined-tail-tracking} with $V=D$,
$E=\{z_N\in K\}$, $f=f_\lambda$, and
\[
 \epsilon_n=C\bigl(h_{n+1}+d_{n+1}+e^{-c_0t_n}\bigr).
\]
Lemma~\ref{lem:local-adamw-increments} verifies its local mean and
moment bounds. Assumption~\ref{ass:steps-summable} gives
$\sum_nh_n^p<\infty$ and $\epsilon_n\to0$ for fixed $\eta$.
Let $\tau_D:=\inf\{n\ge N:z_n\notin D\}$ be the first exit index
after $N$. Since $G_\infty\subset E\cap\{\tau_D=\infty\}$, the lemma
gives~\eqref{eq:common-tail-tracking} for $\bar z$. For every fixed
$H>0$, taking the starting time to be $t_{n_j}$ and restricting to grid
points yields
\begin{equation}\label{eq:stable-tail-tracking}
 \max_{\substack{k\ge n_j\\0\le t_k-t_{n_j}\le H}}
 \|z_k-\Phi_\lambda(t_k-t_{n_j},z_{n_j})\|
 \longrightarrow0
 \quad\text{almost surely on }G_\infty.
\end{equation}

The set $K$ was chosen using Lemma~\ref{lem:uniform-stable-return},
so attraction to $e_\lambda$ is uniform on $K$. Given $\epsilon>0$, choose $H_\epsilon\ge1$
such that
$\Phi_\lambda([H_\epsilon,\infty),K)\subset B_{\epsilon/2}(e_\lambda)$.
For any sufficiently large index $k$, choose $j$ so that
$t_{n_j}\le t_k-H_\epsilon<t_{n_{j+1}}$. Put $s_k=t_k-t_{n_j}$.
Then
\[
 0\le t_k-H_\epsilon-t_{n_j}
 <t_{n_{j+1}}-t_{n_j}\le L+\eta\le L+1,
\]
so $H_\epsilon\le s_k\le H_\epsilon+L+1$.
Moreover, $t_{n_j}\ge t_k-H_\epsilon-L-1\to\infty$, and hence
$j\to\infty$ as $k\to\infty$. Apply~\eqref{eq:stable-tail-tracking}
with the fixed window $H=H_\epsilon+L+1$ to obtain
\[
 \|z_k-\Phi_\lambda(s_k,z_{n_j})\|
 \le\sup_{0\le s\le H}
       \|\bar z(t_{n_j}+s)-\Phi_\lambda(s,z_{n_j})\|
 <\epsilon/2
\]
for all sufficiently large $k$, by~\eqref{eq:common-tail-tracking}.
Since $z_{n_j}\in K$ and $s_k\ge H_\epsilon$, uniform attraction also gives
$\|\Phi_\lambda(s_k,z_{n_j})-e_\lambda\|<\epsilon/2$.
Thus
\[
 \begin{aligned}
 \|z_k-e_\lambda\|
 &\le\|z_k-\Phi_\lambda(s_k,z_{n_j})\|
      +\|\Phi_\lambda(s_k,z_{n_j})-e_\lambda\|\\
 &<\epsilon/2+\epsilon/2=\epsilon,
 \qquad H_\epsilon\le s_k\le H_\epsilon+L+1.
 \end{aligned}
\] Thus $z_n\to e_\lambda$ almost surely on
$G_\infty$. Finally~\eqref{eq:stable-selection-capture}
and $s_\eta\to0$ prove the claimed probability limit.
\end{proof}

\section{Proof of Example~\ref{thm:heavy-tail-sharpness}}\label{app:noise-tail-proofs}
\label{sec:heavy-tail-proof}
\begin{proof}[Proof of Example~\ref{thm:heavy-tail-sharpness}]
The proof has three parts: we construct the noise law and verify the
assumptions, establish equilibrium selection and stability, and derive
the residence bound from the probability of a large moment jump.

\smallskip
\noindent\textbf{The distribution and assumptions.}
Fix any $p\in(1,2]$. Write $e=\exp(1)$ in the
following tail formula, and let $Y\ge e$ have survival function
\[
 \mathbb P(Y>u)=
 \begin{cases}
  1,&0\le u<e,\\
  (e/u)^{2p}(\log u)^{-2},&u\ge e,
 \end{cases}
\]
and let $\xi=\epsilon_0Y$, where $\epsilon_0$ is an independent
sign taking $\pm1$ with equal probabilities. The survival function
is continuous, equals one at $e$, and decreases to zero, with logarithmic
derivative $-2p/u-2/(u\log u)$ for $u>e$. The tail integral formula gives
\[
 \mathbb E|\xi|^{2p}
 =e^{2p}+2p e^{2p}\int_e^\infty\frac{du}{u(\log u)^2}
 =e^{2p}(1+2p)<\infty.
\]
Symmetry implies $\mathbb E\xi=0$. Define the standard deviation
$\sigma:=(\mathbb E\xi^2)^{1/2}\in(0,\infty)$.
Take $f(x,\xi)=x^2/2+x\xi$, so $F(x)=x^2/2$,
$g(x,\xi)=x+\xi$, and $S(x)=x^2+\sigma^2\ge( F'(x))^2$.
The functions $F,S$ are smooth, $S>0$, and, for every finite $R$,
\[
 \sup_{|x|\le R}\mathbb E|x+\xi|^{2p}
 \le2^{2p-1}(R^{2p}+\mathbb E|\xi|^{2p})<\infty.
\]
The loss is coercive with its only critical point nondegenerate,
and $a=b=1$ satisfies $0<b\le4a$. Thus all specified assumptions
are verified, with a nonconstant second-moment field and random
second-moment updates.

\smallskip
\noindent\textbf{Selection and stability.}
The constant path $z^\lambda(t)=(0,0,\sigma^2)$ solves the
bias-corrected system with its prescribed initial value, so uniqueness
identifies the selected equilibrium. The autonomous Jacobian has
one eigenvalue $-1$ from the second moment; the remaining eigenvalues
$s\in\mathbb C$ satisfy
\[
 s^2+(1+\lambda)s+\lambda+(\varepsilon+\sigma)^{-1}=0.
\]
Both coefficients are positive for $\lambda>0$, so both roots have
negative real part. The vector field is continuously differentiable
near the equilibrium, proving local exponential stability.

\smallskip
\noindent\textbf{One-step exit and endpoints.}
Fix the start time $T>0$, radius $r>0$, and horizon $H\ge1$;
restrict $0<\eta<\min\{T,1/4\}$.
Write $B_n=1-(1-\eta)^n$. The exact corrected update is
\[
 v_{n+1}=\frac{(1-\eta)B_n}{B_{n+1}}v_n
             +\frac\eta{B_{n+1}}(x_n+\xi_{n+1})^2.
\]
Both terms are nonnegative and $\eta/B_{n+1}\ge\eta$.
If $\|z_n-e_\lambda\|<r$ and
\[
 |\xi_{n+1}|>w_\eta:=r+\sqrt{(\sigma^2+r+1)/\eta},
\]
then $|x_n|<r$ and $v_{n+1}>\sigma^2+r+1$, forcing exit.
For sufficiently small $\eta$, $w_\eta\ge e$,
$w_\eta\le C\eta^{-1/2}$, and
$\log w_\eta\le C\log(1/\eta)$. For a constant $c_{\rm tail}>0$,
the one-step large-noise probability $q_\eta$ therefore satisfies
\[
 q_\eta:=\mathbb P(|\xi|>w_\eta)
       \ge c_{\rm tail}\eta^p/[\log(1/\eta)]^2.
\]
Define the first and last grid indices in the window and their difference by
\[
 n_-:=\lceil T/\eta\rceil,\qquad
 n_+:=\lfloor(T+H)/\eta\rfloor\qquad\text{and}\qquad M_\eta:=n_+-n_-.
\]
The endpoints of every update indexed by
$n_-+1,\ldots,n_+$ belong to $[T,T+H]$.
For $H\ge1$, $M_\eta\ge H/\eta-2\ge H/(2\eta)$.
Residence throughout the interval requires the absence of all
$M_\eta$ independent events $\{|\xi_j|>w_\eta\}$: whenever an
old state remains in the ball, any such event forces the next state
outside it. Consequently,
\begin{equation}\label{eq:heavy-tail-survival}
 \mathbb P\,\Bigl(\sup_{T\le t\le T+H}
       \|\bar z(t)-e_\lambda\|<r\Bigr)
 \le(1-q_\eta)^{M_\eta}
 \le\exp\!\left(-\frac{c_{\rm tail}H\eta^{p-1}}
                         {2[\log(1/\eta)]^2}\right).
\end{equation}
For $H=\eta^{-\kappa}$ and $\kappa>p-1$, the exponent in
\eqref{eq:heavy-tail-survival} tends to $-\infty$, proving
\eqref{eq:heavy-tail-polynomial-limit}.
All forced exits above concern the full state, through $v$.
\end{proof}

\section{Proof of Theorem~\ref{thm:bounded-gradient-residence}}
\label{sec:bounded-noise-proof}
\begin{proof}[Proof of Theorem~\ref{thm:bounded-gradient-residence}]
For the prescribed $r>0$, apply Lemma~\ref{lem:uniform-stable-return}
on the open set $\{(x,m,v)\in U:x\in V_x\}$ to choose
$K=\overline B_\delta(e)$, $D=B_R(e)$, and the return time $L\ge1$,
with $0<\delta<R<r$, $\overline D\Subset U$, and
$\pi_x(\overline D)\subset V_x$. The compact
closure $\overline D\Subset U$ supplies bounds on the old position and
moments and a strictly positive lower bound on every old coordinate
of $v$. Let $T_0\ge1$ be a starting-time threshold, to be increased
below. At times $t_n\ge T_0$, both bias factors have fixed positive
lower bounds. The update identities in
Lemma~\ref{lem:local-adamw-increments}, with the assumed bound
$\|g\|\le G$, give a constant $C_D>0$ such that
\[
 \|z_{n+1}-z_n\|\le C_Dh_{n+1}\quad\hbox{on }\{z_n\in D\}.
\]
For small $\eta$, the updated $v_i$ is at least half the old lower
bound and $m_{n+1}$ is bounded, even if the update exits $D$.

For deterministic $n$ with $t_n\ge T_0$, set
$n'=\min\{k>n:t_k-t_n\ge L\}$ and
$\tau_D=\inf\{k\ge n:z_k\notin D\}$. Stop increments using
$\mathbf1_{\{z_n\in K\}}\mathbf1_{\{k<\tau_D\}}$ at index $k$,
and center them conditionally on $\mathcal F_k$, as in
Section~\ref{sec:stopped-noise-setup}. Denote the centered increments
by $\Delta M_{k+1}$ and their partial sums by
$M_j=\sum_{k=n}^{j-1}\Delta M_{k+1}$, with $M_n=0$.
Then $\|\Delta M_{k+1}\|\le2C_Dh_{k+1}$.
The indicator retains the increment from $\tau_D-1$ to $\tau_D$,
so it includes any exit-causing update. For each coordinate $1\le i\le3d$, the
conditional exponential-moment bound for a centered variable in
$[-2C_Dh_{k+1},2C_Dh_{k+1}]$ gives, for every $\vartheta\in\R$,
\[
 \mathbb E[e^{\vartheta\Delta M_{k+1,i}}\mid\mathcal F_k]
       \le e^{2\vartheta^2C_D^2h_{k+1}^2}.
\]
Multiplying these bounds forms a nonnegative exponential
supermartingale. For a threshold $u>0$, set
$c_u=u^2/[24dC_D^2(L+1)]>0$.
Applying the maximal inequality, optimizing $\vartheta$, and taking
a union over the $3d$ coordinates and both signs yields
\[
 \mathbb P\,\Bigl(\max_{n\le k\le n'}\|M_k\|>u
                     \,\Bigm|\,\mathcal F_n\Bigr)
 \le6d\exp\!\left(-\frac{u^2}
                {24dC_D^2\sum_{k=n+1}^{n'}h_k^2}\right)
 \le6d e^{-c_u/\eta},
\]
because $\sum_{k=n+1}^{n'}h_k^2\le\eta(L+\eta)\le\eta(L+1)$.

The autonomous flow estimate in
Lemma~\ref{lem:stopped-tracking} supplies a constant $C_L>0$
and bounds the error through the possible first exit by
\[
 C_L\left(\max_{n\le k\le n'}\|M_k\|
             +\rho_\eta+e^{-c_0T_0}\right),
 \qquad c_0=\min(a,b)/2.
\]
Choose a fixed $u>0$, then $T_0$ large and $\rho_\eta$ small,
so this expression is less than $\min\{R/2,\delta/2\}$ whenever
the martingale maximum is at most $u$.
The flow from $K$ stays in $B_{R/4}(e)$ and reaches
$B_{\delta/4}(e)$ by time $L$. Exactly the first-exit argument
leading to~\eqref{eq:local-return-failure} therefore gives
\[
 \mathbb P\,\Bigl(\bar z([t_n,t_{n'}])\not\subset D
                    \ \text{or}\ z_{n'}\notin K
                  \,\Bigm|\,\mathcal F_n\Bigr)
 \le C e^{-c/\eta}\quad\hbox{on }\{z_n\in K\}.
\]
The constants do not depend on $n$. For a deterministic entry index
$N$ with $t_N\ge T_0$ and any horizon $H\ge1$, start at $n_0=N$
and define deterministic return indices with successive lengths in
$[L,L+\eta]$. Conditional on $\mathcal F_N$, partition failures
according to their first unsuccessful block and use the tower
property at each return index. If $J$ is the number of blocks
through the first endpoint with $t_{n_J}\ge t_N+H$, then
$J\le1+H/L$, so the resulting bound is
$JC e^{-c/\eta}\le C'(1+H)e^{-c/\eta}$ on $\{z_N\in K\}$.
Since $D=B_R(e)$ with $R<r$ and $\{z_N\in K\}=E_N$,
this proves~\eqref{eq:exponential-local-residence}.
The argument uses the uniform finite return time supplied by local asymptotic stability.
\end{proof}

\paragraph{Entry from zero uncorrected moments.}
Retain $e,K,D,L$ and the threshold $T_0$ from the local proof above,
with $D\subset B_r(e)$ for the requested residence radius $r>0$.
Suppose Assumption~\ref{ass:model} holds and the prescribed
continuous trajectory $z^\lambda$ converges to $e$.
Increase $T_0$ until it lies in $B_{\delta/4}(e)$ for all
$t\ge T_0$, and let $n_0=\min\{n:t_n\ge T_0\}$, $T=T_0+1$.
Define the entry event $E=\{z_{n_0}\in K\}$ and its failure probability
$\epsilon_{\rm ent}(\eta)=\mathbb P(E^c)$.
For $\eta\le1$, $T_0\le t_{n_0}\le T$, so conditioning on $E$ and applying
Theorem~\ref{thm:bounded-gradient-residence} gives
\begin{equation}\label{eq:exponential-unconditional-residence}
 \mathbb P\,\Bigl(\sup_{T\le t\le T+H}\|\bar z(t)-e\|\ge r\Bigr)
 \le\epsilon_{\rm ent}(\eta)+C(1+H)e^{-c/\eta}.
\end{equation}
Under the finite-time hypotheses of
Lemma~\ref{lem:fixed-tolerance-tracking},
$\epsilon_{\rm ent}(\eta)\le C\eta^{p-1}$.

For an exponential entry estimate, assume additionally that
Assumption~\ref{ass:bounded-gradients} holds, with bound $G_{\rm ent}$,
on the deterministic position ball containing all discrete histories
and the continuous path through time $T_0+3$, supplied by
Lemma~\ref{lem:pathwise-position-control}. Let $E_\eta$ be the
uncorrected moment error from Lemma~\ref{lem:filter-sampling-error}
with finite horizon $T_0+1$. Denote the two martingale partial sums
in that proof by $U_j^a,U_j^b$, for $0\le j\le N_\eta(T_0+2)$.
Over this index range the proof gives
\[
 E_\eta\le2\max_j\|U_j^a\|+2\max_j\|U_j^b\|,
\]
where both martingales have increments bounded by $C h_j$.
The same coordinatewise exponential argument, with
$\sum_{j=1}^{N_\eta(T_0+2)}h_j^2\le\eta(T_0+3)$,
gives positive constants $C_u^{\rm ent},c_u^{\rm ent}$ for every fixed
$u>0$ such that
\[
 \mathbb P(E_\eta>u)\le C_u^{\rm ent} e^{-c_u^{\rm ent}/\eta}.
\]
The tracking estimate with a fixed cutoff in Lemma~\ref{lem:fixed-tolerance-tracking}
has error $C[\sigma+(E_\eta+\rho_\eta)/\sigma+\eta]$.
Choose $\sigma>0$, then $u>0$, and finally $\rho_\eta,\eta$ small
enough that
$E_\eta\le u$ implies
$\sup_{T_0\le t\le T_0+1}\|\bar z(t)-z^\lambda(t)\|<\delta/2$.
Here $\sigma$ and $u$ are fixed independently of $\eta$.
Thus $E_\eta\le u$ implies entry, and
$\epsilon_{\rm ent}(\eta)\le C e^{-c_{\rm ent}/\eta}$.
Combining with~\eqref{eq:exponential-unconditional-residence}
gives $C(1+H)e^{-\min(c,c_{\rm ent})/\eta}$.
The memory-rate mismatch enters the deterministic smallness threshold.

\section{Proof of Example~\ref{ex:double-well-selection}}\label{app:example-proofs}\label{sec:double-well-proof}
For the two-point oracle of Example~\ref{ex:double-well-selection},
we prove position nonconvergence for $0<\eta<1$ and almost-sure entry
into the lower-loss region under the explicit small-step and decay
restrictions specified below. The smooth oracle in Appendix~\ref{sec:smooth-noisy-double-well}
has a separate positive-probability finite-block hitting guarantee.

\subsection{Proof for the two-point oracle}
Consider the scalar objective
\begin{equation}\label{eq:double-well-objective}
 F(x)=\int_0^x\tanh(s)\,\tanh(s-1)\,\tanh(s-3)\,ds.
\end{equation}
The local minima are $0$ and $3$, the intervening maximum is $1$,
with $F(0)=0$ and $F(3)<0$. Let $U$ be uniform on $[0,1]$ and
$U_n$ its independent copies. Define the two-point sampled gradient by
\begin{equation}\label{eq:double-well-oracle}
 g(x,U)=
 \begin{cases}
  2,&U\le (2+F'(x))/4,\\
 -2,&U>(2+F'(x))/4.
 \end{cases}
\end{equation}
Since $|F'(x)|\le1$ and $U$ is uniform on $[0,1]$,
\[
 \mathbb P(g(x,U)=2)=\frac{2+F'(x)}4\qquad\text{and}\qquad
 \mathbb P(g(x,U)=-2)=\frac{2-F'(x)}4.
\]
Consequently,
\begin{equation}\label{eq:dw-oracle-moments}
 \mathbb E[g(x,U)]
 =2\frac{2+F'(x)}4-2\frac{2-F'(x)}4=F'(x)
 \qquad\text{and}\qquad S(x)=\mathbb E[g(x,U)^2]=4.
\end{equation}
An associated sample loss is
$f(x,U)=\int_0^x g(s,U)\,ds$.
Assumption~\ref{ass:model} imposes population regularity and
measurable-oracle conditions. Take $a=b=\varepsilon=1$, $x_0=0$,
and zero uncorrected moment estimates.
Use constant steps $h_n=\eta$ and memory factors
$\alpha_n=\beta_n=1-\eta$, with $0<\eta<1$. Then $v_n=4$, so the
adaptive denominator is fixed.

\paragraph{Verification of the model assumptions.}
The only zeros of $F'$ are $0,1,3$, with
\begin{align*}
\begin{gathered}
 F''(0)=\tanh(1)\tanh(3)>0,\qquad F''(1)=-\tanh(1)\tanh(2)<0,\\
 F''(3)=\tanh(3)\tanh(2)>0.
 \end{gathered}
\end{align*}
$F'(x)\to\pm1$ as $x\to\pm\infty$, so $F$ is coercive. For $0<s<3$,
\[
 F'(s)+F'(3-s)=\tanh(s)\tanh(s-3)
                 [\tanh(s-1)-\tanh(s-2)]<0;
\]
hence
\[
 F(3)=\frac12\int_0^3\bigl(F'(s)+F'(3-s)\bigr)\,ds<0.
\]
The sampled gradient is bounded and jointly measurable, and $|F''|\le3$.
For each fixed $x$, the sample loss $f(x,U)$ is a random variable through
$U$. Since $|g(s,U)|=2$, Fubini's theorem allows expectation over $U$
to pass through the integral defining $f(x,U)$. Thus,
by~\eqref{eq:dw-oracle-moments},
\[
 \mathbb E_U[f(x,U)]
 =\int_0^x\mathbb E_U[g(s,U)]\,ds
 =\int_0^x F'(s)\,ds=F(x).
\]
These facts verify Assumption~\ref{ass:model}.
The three critical points are nondegenerate.

\paragraph{Equilibria and local asymptotic stability.}
Since $F'(0)=0$ and $S=4$, the state $e_\lambda=(0,0,4)$ is an
equilibrium of the autonomous system. The implicit function theorem at
$(x,\lambda)=(3,0)$ gives a second equilibrium for sufficiently small
positive $\lambda$:
\begin{equation}\label{eq:double-well-right-target}
 e_\lambda^\ast=(x_\lambda^\ast,F'(x_\lambda^\ast),4),\qquad
 F'(x_\lambda^\ast)+3\lambda x_\lambda^\ast=0\qquad\text{and}\qquad
 x_\lambda^\ast\longrightarrow3\quad(\lambda\downarrow0).
\end{equation}
Since $F''(3)>0$ and $F(3)<0$, continuity gives
$F''(x_\lambda^\ast)>0$ and $F(x_\lambda^\ast)<0$ for small positive decay.
Weight decay shifts this equilibrium away from the right minimum itself.
For $a=b=\varepsilon=1$ and $S=4$, the autonomous system is
\[
 \dot x=-\frac{m}{1+\sqrt v}-\lambda x,\qquad
 \dot m=F'(x)-m\qquad\text{and}\qquad \dot v=4-v.
\]
Let $\bar x$ be the position of either equilibrium, and set
$\bar m=F'(\bar x)$ and $k=F''(\bar x)>0$. Since
\[
 \frac{\partial}{\partial v}\left(-\frac{m}{1+\sqrt v}\right)
 =\frac{m}{2\sqrt v(1+\sqrt v)^2},
\]
the Jacobian $J$ at $(\bar x,\bar m,4)$ is
\begin{equation}\label{eq:double-well-jacobian}
 J=\begin{pmatrix}
 -\lambda&-1/3&\bar m/36\\
 k&-1&0\\
 0&0&-1
 \end{pmatrix}.
\end{equation}
For a spectral parameter $s\in\mathbb C$, expanding
$\det(sI-J)$ along the last row gives
\[
 \begin{aligned}
 \det(sI-J)
 &=\det\begin{pmatrix}
 s+\lambda&1/3&-\bar m/36\\
 -k&s+1&0\\
 0&0&s+1
 \end{pmatrix}
 =(s+1)\det\begin{pmatrix}s+\lambda&1/3\\-k&s+1\end{pmatrix}\\
 &=(s+1)\bigl((s+\lambda)(s+1)+k/3\bigr)
 =(s+1)\bigl(s^2+(1+\lambda)s+\lambda+k/3\bigr).
 \end{aligned}
\]
One eigenvalue is $-1$. The other two have sum $-(1+\lambda)<0$
and product $\lambda+k/3>0$. If they are real, both are negative;
otherwise, they are a conjugate pair with real part $-(1+\lambda)/2<0$.
Thus both equilibria are locally asymptotically stable.
The constant path $(0,0,4)$ satisfies~\eqref{eq:normalized} with the
prescribed initial value, so uniqueness in Lemma~\ref{thm:adamw-wp} gives
$z^\lambda(t)=(0,0,4)=e_\lambda$ for all $t\ge0$.

\paragraph{Position nonconvergence at every fixed positive step size.}
Fix $0<\eta<1$, put $\rho=1-\eta$, and let
$\mathcal F_n=\sigma(U_1,\ldots,U_n)$. For either sign,
\[
 \mathbb P(g_n=\pm2\mid\mathcal F_{n-1})
       =\frac{2\pm F'(x_{n-1})}{4}\ge\frac14.
\]
For every deterministic $j$, iteration of conditional expectations
bounds the probability that a specified sign is absent from
$g_{j+1},\ldots,g_{j+k}$ by $(3/4)^k$. Letting $k\to\infty$ and
then taking the countable union over $j$ shows that both signs occur
infinitely often almost surely. On a path where $x_n\to\ell\in\R$,
the position recursion and $v_n=4$ give
\[
 x_n-x_{n-1}=-\eta(m_n/3+\lambda x_{n-1})
 \qquad\text{and}\qquad m_n\longrightarrow-3\lambda\ell.
\]
Since $A_n=1-\rho^n\to1$, the same limit holds for
$\widetilde m_n=A_nm_n$. The exact moment recursion then implies
\[
 g_n=\frac{\widetilde m_n-\rho\widetilde m_{n-1}}{\eta}
       \longrightarrow-3\lambda\ell.
\]
This contradicts recurrence of both $+2$ and $-2$, proving
\eqref{eq:double-well-nonconvergence}.

\paragraph{The first crossing has lower loss.}
Recall $\tau_{\rm hit}$ from~\eqref{eq:double-well-escape}.
Fix $0<\lambda\le1/6$ and $0<\eta\le1/8$, and put
$q=1-\lambda\eta\in(0,1)$.
First, $F(2)<0$. Indeed, for $0<s<1$,
\[
\begin{aligned}
F'(s)+F'(2-s)
=\tanh(1-s)\bigl[\tanh s\tanh(3-s)
-\tanh(2-s)\tanh(1+s)\bigr]<0.
\end{aligned}
\]
To check the sign, use
\[
 \tanh u\tanh v
 =\frac{\cosh(u+v)-\cosh(u-v)}
        {\cosh(u+v)+\cosh(u-v)}.
\]
The two pairs have sum $3$, while $|1-2s|<3-2s$;
therefore $\tanh(2-s)\tanh(1+s)>\tanh s\tanh(3-s)$.
Integrating gives
\[
 F(2)=\int_0^1\bigl(F'(s)+F'(2-s)\bigr)\,ds<0.
\]
Since $F'<0$ on $(1,3)$, we have $F<0$ on $[2,3]$.
The corrected first moment is a convex combination of $\pm2$, so
$|m_n|\le2$, and $v_n=4$. On $\{\tau_{\rm hit}<\infty\}$,
$x_{\tau_{\rm hit}-1}\le2$ and the position update gives
\[
 2<x_{\tau_{\rm hit}}
 =q x_{\tau_{\rm hit}-1}-\eta m_{\tau_{\rm hit}}/3
 \le2q+2\eta/3\le2+2\eta/3\le25/12<3.
\]
Thus $F(x_{\tau_{\rm hit}})<0$. In particular, this first crossing
is also the first entry into $\{x>2:F(x)<0\}$.

\paragraph{Uniform blocks imply almost-sure eventual entry.}
Set $R_*=2/(3\lambda)$ and $\rho=1-\eta$. Since the normalized
moment is a convex combination of gradients, $|m_n|\le2$.
The recursion and $q\in(0,1)$ imply inductively that
$|x_n|\le R_*$ for all $n\ge0$. Starting at any $n\ge1$, after
$j$ successive negative gradients,
\[
 m_{n+j}+2
   =\frac{\rho^j A_n}{A_{n+j}}(m_n+2)\le4\rho^j
 \qquad\text{and}\qquad A_n=1-\rho^n.
\]
At $n=0$ the same conclusion follows directly from $m_j=-2$.
Choose
\begin{align*}
\begin{gathered}
 J_*:=\left\lceil\frac{\log16}{-\log\rho}\right\rceil,
 \qquad A_*:=\frac{7}{12\lambda},\\
 K_*:=\min\Bigl\{k\ge1:q^k(R_*+A_*)<A_*-2\Bigr\}
 ,\qquad L_*:=J_*+K_*.
 \end{gathered}
\end{align*}
These are finite, since $A_*\ge7/2>2$. After the first $J_*$
negative gradients, $m_{n+j}\le-7/4$ for the rest of the block.
Starting from $x_{n+J_*}\ge-R_*$, the next $K_*$ updates yield
\[
 x_{n+L_*}\ge A_*-q^{K_*}(R_*+A_*)>2.
\]
Thus a block of $L_*$ negative gradients guarantees a crossing of $2$,
regardless of the reachable state at its start.
Conditional on $\mathcal F_n$, each prescribed
negative block has probability at least $4^{-L_*}$. On
$\{\tau_{\rm hit}>n\}$, such a block therefore forces a hit by
$n+L_*$. Iterating at the deterministic indices $n=kL_*$ gives
\[
 \mathbb P(\tau_{\rm hit}>kL_*)\le(1-4^{-L_*})^k.
\]
Letting $k\to\infty$ proves~\eqref{eq:double-well-escape}; summing
the tail over blocks gives
\[
 \mathbb E\tau_{\rm hit}
 =\sum_{n\ge0}\mathbb P(\tau_{\rm hit}>n)
 \le L_*\sum_{k\ge0}(1-4^{-L_*})^k=L_*4^{L_*}.
\]
For fixed $\lambda$, $-\log\rho\ge\eta$ and
$-\log q\ge\lambda\eta$, so the displayed choices give
$L_*=O_\lambda(\eta^{-1})$. The hitting index counts updates;
its accumulated time is $\eta\tau_{\rm hit}$.

\subsection{A smooth oracle with a random second moment}
\label{sec:smooth-noisy-double-well}
Keep the objective~\eqref{eq:double-well-objective}, let
$\xi$ be uniform on $[-\sqrt3,\sqrt3]$, and set
\[
 f(x,\xi)=F(x)+2\xi x,\qquad g(x,\xi)=F'(x)+2\xi
 \qquad\text{and}\qquad S(x)=F'(x)^2+4.
\]
The sample losses are smooth, the gradient is bounded by
$M:=1+2\sqrt3$, and Assumptions~\ref{ass:model},
\ref{ass:long-time}(i)--(v), and~\ref{ass:bounded-gradients}
(on $\R$) hold for the parameters below.
In particular, $S\ge4$ and the critical points
of $F$ are unchanged. At $x=0$, $g^2=4\xi^2$ is random, whereas
$S(0)=4$ and $S'(0)=2F'(0)F''(0)=0$.
With $a=b=\varepsilon=1$ and $x_0=0$, the corrected continuous
solution is still $(0,0,4)$. At this equilibrium, the Jacobian is
\eqref{eq:double-well-jacobian} with $\bar x=\bar m=0$ and $k=F''(0)$. Thus the selected equilibrium is locally
exponentially stable, while $v_n$ is random.

There is also a direct finite-block escape certificate. Set
$c_*=(1+M)^{-1}$ and fix $0<\lambda\le c_*/4$.
Choose $\delta>0$ with $F<0$ on $[3,3+\delta]$.
Use $h_n=\eta$, $\alpha_n=\beta_n=1-\eta$, and iid samples $\xi_j$
with the stated uniform law. On an initial block
$\xi_j\le-1$, one has $-M\le g_j\le-1$ and, by convex averaging,
$m_j\le-1$, $v_j\le M^2$. Therefore, with $q=1-\lambda\eta$,
\[
 x_j\ge qx_{j-1}+c_*\eta
 \qquad\text{and}\qquad x_j\ge\frac{c_*}{\lambda}(1-q^j).
\]
Since $c_*/\lambda\ge4$, the lower bound reaches at least $3$ by the
deterministic index
\[
 N_*:=\min\Bigl\{j\ge1:(c_*/\lambda)(1-q^j)\ge3\Bigr\}<\infty.
\]
Equal averaging weights give $m_j^2\le v_j$, whence
$|m_j|/(1+\sqrt{v_j})\le1$. Up to the first crossing of $3$ on
this block, positions are nonnegative by the lower recursion, and
the positive crossing increment is at most $\eta$. Thus for
$0<\eta\le\min\{1/8,\delta/2\}$ the first crossing lies in
$[3,3+\delta]$. Finally,
\[
 \mathbb P\,\Bigl(\xi_1\le-1,\ldots,\xi_{N_*}\le-1\Bigr)
 =\left(\frac{\sqrt3-1}{2\sqrt3}\right)^{N_*}>0.
\]
This proves positive-probability entry into the lower-loss region
for the smooth oracle.

\subsection{Additional numerical illustrations}\label{sec:additional-numerical-illustrations}
\begin{figure}[!htbp]
\centering
\includegraphics[width=0.9\linewidth,trim=0 124bp 0 178bp,clip]{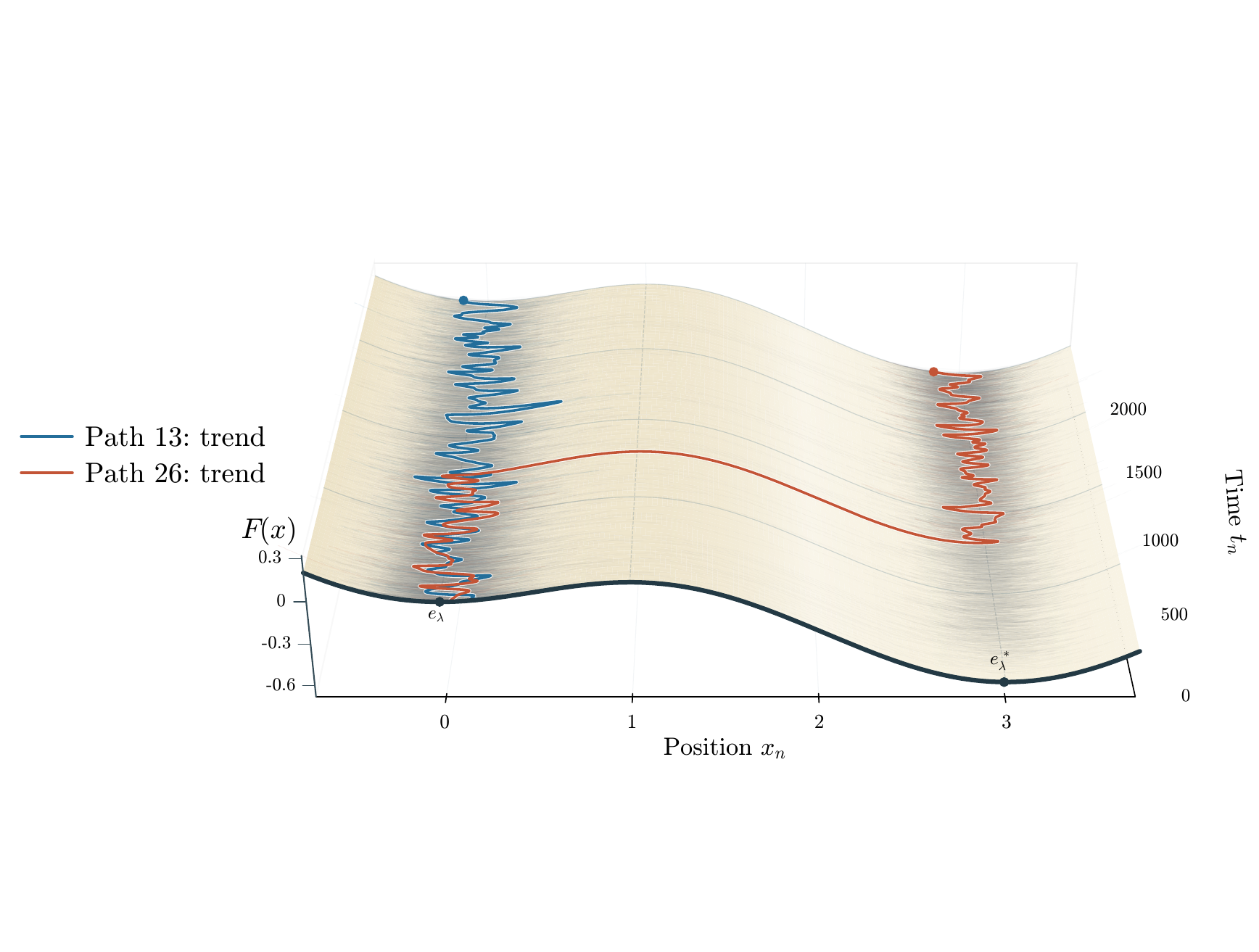}
\caption{\textbf{Two-well trajectories on the objective landscape.}
Selected constant-step paths with $\eta=0.05$ and $\lambda=0.001$,
shown through accumulated time $2200$.
The blue path stays near the left equilibrium, while the red path
enters the lower-loss well. Colored positions are Gaussian-smoothed
with standard deviation $10$ time units, and their heights are the
objective evaluated at those smoothed positions; gray paths are
unsmoothed. The markers $e_\lambda$ and $e_\lambda^*$ indicate the
positions of the left and right AdamW equilibria, respectively.}
\label{fig:double-well-selection}
\end{figure}

\begin{figure}[!htbp]
\centering
\includegraphics[width=0.9\linewidth]{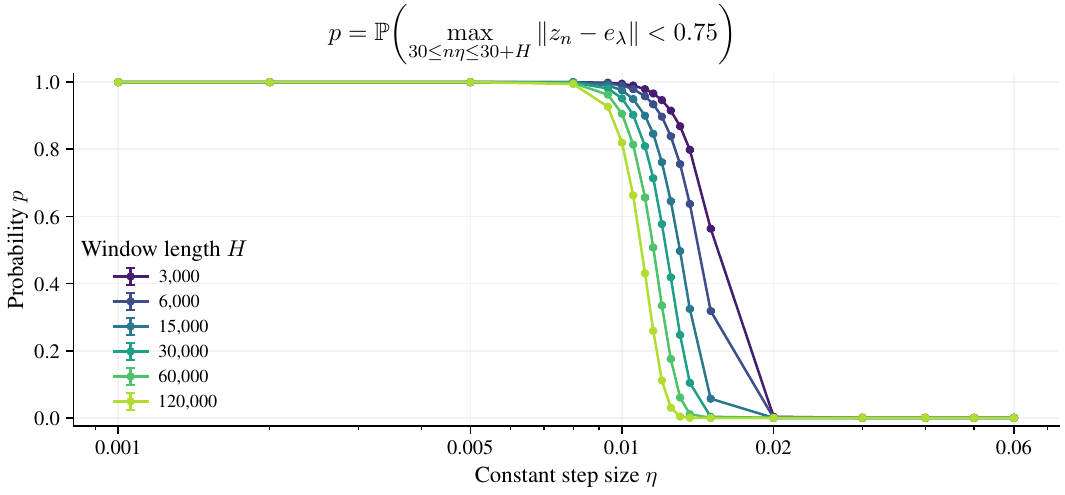}
\caption{\textbf{Full-state residence over different observation windows.}
Reported residence probabilities for the two-well model with
$\lambda=0.001$ and the six window lengths $H$ indicated in the legend.
Residence is checked at grid times $t_n=n\eta$ in $[30,30+H]$,
within radius $3/4$. Error bars are reported pointwise $95\%$ Wilson
intervals.}
\label{fig:double-well-residence}
\end{figure}

Figures~\ref{fig:double-well-selection} and~\ref{fig:double-well-residence}
give complementary views of the two-well model at $\lambda=0.001$,
again with $a=b=\varepsilon=1$, $x_0=0$, zero uncorrected moments,
and bias correction with $\alpha_n=\beta_n=1-\eta$.
Figure~\ref{fig:double-well-selection} places two selected trajectories
on the objective landscape: one remains near the left equilibrium,
whereas the other reaches the lower-loss well during the displayed
interval. The highlighted positions are smoothed for visualization.
Residence and first hitting times are computed from the unsmoothed positions.

Figure~\ref{fig:double-well-residence} shows reported estimates of the
probability that the full state remains within radius $3/4$ of
$e_\lambda=(0,0,4)$ at every grid time in $[30,30+H]$.
For each of the 19 step sizes, we simulate 100,000 independent
trajectories. Residence frequencies for the six observation windows
are computed from the same trajectories.
{For each fixed window shown, the plotted probability increases as the
constant step size decreases; at a fixed step size, longer windows
make residence less likely. This illustrates the dependence on both
step size and observation horizon in
Theorem~\ref{thm:stochastic-residence-convergence}(b).}
The symbol $p$ in this figure denotes the plotted probability.

\FloatBarrier

\section{Proof of Corollary~\ref{cor:mean-hitting-time}}
\label{app:mean-hitting-proof}
\begin{proof}[Proof of Corollary~\ref{cor:mean-hitting-time}]
Fix $\lambda>0$ in the sufficiently small range of
Example~\ref{ex:double-well-selection}. All constants below may depend
on this fixed $\lambda$ and the model. Decrease the allowed $\eta$
whenever necessary to meet the restrictions in the proof of
Example~\ref{ex:double-well-selection} and those of
Theorem~\ref{thm:bounded-gradient-residence}. The latter applies because
$|g|=2$ globally and the selected equilibrium is
$e_\lambda=(0,0,4)$. Choose the neighborhoods from its proof
$K=\overline B_\delta(e_\lambda)$ and $D=B_R(e_\lambda)$ with
$0<\delta<R<1$. Fix its entry threshold $T_0\ge1$, put
$N=\lceil T_0/\eta\rceil$, and note that
$t_N=N\eta\in[T_0,T_0+\eta]$. Define
\[
 A_\eta=\left\{\max_{0\le k\le N}|x_k|<1,\ z_N\in K\right\}
 \in\mathcal F_N.
\]

The argument has three parts: establish entry without an earlier hit,
derive a lower bound on the mean hitting time from residence, and obtain
an upper bound using favorable noise blocks.

\smallskip
\noindent\textbf{Entry without an earlier hit.}
Convex averaging gives $|m_k|\le2$ and $v_k=4$ for $k\ge1$.
With $q=1-\lambda\eta\in(0,1)$ and $x_0=0$,
\[
 |x_k|\le q|x_{k-1}|+\frac{2\eta}{3}
 \qquad\text{and}\qquad |x_k|\le\frac{2k\eta}{3}=\frac23t_k.
\]
Thus $|x_k|\le1/3$ whenever $t_k\le1/2$, deterministically.
For the remaining times use the bounded-increment version of the
tracking estimate with a fixed cutoff on $[1/2,T_0+2]$.
Put $J=\lceil(T_0+3)/\eta\rceil$. In this proof, let $E_\eta$
be the uncorrected-moment sampling error of
Lemma~\ref{lem:filter-sampling-error} through index $J$. Define
\[
 U_j=\sum_{k=1}^j\eta\bigl(g_k-F'(x_{k-1})\bigr),
 \qquad 0\le j\le J.
\]
These are martingale partial sums with $|U_j-U_{j-1}|\le3\eta$.
The second-moment sampling error vanishes since $g_k^2=S=4$;
the summation-by-parts estimate in
Lemma~\ref{lem:filter-sampling-error} gives
$E_\eta\le2\max_{j\le J}|U_j|$ for this finite horizon.
The conditional exponential-moment argument in
Appendix~\ref{sec:bounded-noise-proof}, now without stopping, yields for each fixed $u>0$ and $\eta\le1$
\[
 \mathbb P(E_\eta>u)
 \le2\exp\!\left(-\frac{u^2}{72\eta(T_0+4)}\right).
\]
Let $r_*:=\min\{1/2,\delta/2\}$. In the deterministic error estimate
underlying Lemma~\ref{lem:fixed-tolerance-tracking}, choose the
cutoff $\sigma>0$ first, then a fixed $u>0$, and finally $\eta$
small enough that $E_\eta\le u$ implies
\[
 \sup_{1/2\le t\le T_0+2}
       \|\bar z(t)-e_\lambda\|<r_*.
\]
This is possible because its error is bounded by
$C[\sigma+(E_\eta+\rho_\eta)/\sigma+\eta]$ and here
$\rho_\eta=\eta$. The corrected continuous solution is the constant
$e_\lambda$. The displayed tracking event gives $z_N\in K$ and
$|x_k|<1/2$ at all grid times in $[1/2,t_N]$; the earlier
deterministic bound covers every remaining $k\le N$.
Consequently, there are constants $C_0,c_0>0$ such that
\begin{equation}\label{eq:no-hit-entry-probability}
 \mathbb P(A_\eta^c)\le C_0e^{-c_0/\eta}.
\end{equation}
This proves entry and absence of earlier hitting together.

\smallskip
\noindent\textbf{Lower bound.}
Use the conditional bound for leaving $D$ proved in
Appendix~\ref{sec:bounded-noise-proof} and restrict to $A_\eta$.
Residence in $D$ implies
$|x_k|<R<1$ at all subsequent grid times in the residence window,
and hence excludes $x_k>2$. Since $A_\eta$ also excludes earlier
hitting, for every $H\ge1$,
\begin{equation}\label{eq:hitting-survival-lower}
 \mathbb P(T_{\rm hit}^\eta\le t_N+H)
 \le C_0e^{-c_0/\eta}+C(1+H)e^{-c/\eta}.
\end{equation}
Indeed, this follows by integrating the conditional residence bound
against $\mathbf1_{A_\eta}$. Choose $0<c'<c$ and $H=e^{c'/\eta}$.
The right-hand side tends to zero, so
$\mathbb P(T_{\rm hit}^\eta>t_N+H)\ge1/2$ for small enough $\eta$. Hence
\[
 \mathbb E T_{\rm hit}^\eta
 \ge (t_N+H)\mathbb P(T_{\rm hit}^\eta>t_N+H)
 \ge\tfrac12e^{c'/\eta}.
\]
Any fixed $0<c_1<c'$ absorbs the factor $1/2$ after decreasing
the allowed $\eta$ once more.

\smallskip
\noindent\textbf{Upper bound.}
The uniform negative-gradient blocks in
Appendix~\ref{sec:double-well-proof} give
$\mathbb E\tau_{\rm hit}\le L_*4^{L_*}$ and
$L_*\le B_\lambda/\eta$ for some deterministic $B_\lambda>0$
and all sufficiently small $\eta$. Converting updates to accumulated
time therefore yields
\[
 \mathbb E T_{\rm hit}^\eta
 =\eta\mathbb E\tau_{\rm hit}
 \le\eta L_*4^{L_*}
 \le B_\lambda\exp\!\left(\frac{B_\lambda\log4}{\eta}\right).
\]
Take $C\ge B_\lambda$ and $c_2>\max\{c_1,B_\lambda\log4\}$.
The two estimates prove the corollary for the two-point oracle.
\end{proof}

\section{Proof of Corollary~\ref{cor:explicit-schedule}}\label{app:schedule-proof}
\begin{corollary}[A summable schedule and iteration horizons]
\label{cor:explicit-schedule}
Let $p\in(1,2]$. For $h_n=\eta[1+\eta(n-1)]^{-s}$, $1/p<s\le1$, with exact rates
$a_n=a,b_n=b$ and sufficiently small $\eta$, Assumptions~\ref{ass:steps-refinement} and~\ref{ass:steps-summable} hold and
\[
 s_\eta\le\eta^p+\frac{\eta^{p-1}}{sp-1}.
\]
Under the remaining hypotheses of Theorem~\ref{thm:conditional-local-residence}
or Theorem~\ref{thm:stochastic-residence-convergence}(c)--(d), the corresponding
point-convergence failure probabilities are $O(\eta^{p-1})$, and $O(\eta)$
when $p=2$. The boundary $s=1/p$
is excluded because $\sum_nh_n^p=\infty$.
For constant steps $h_n=\eta$ and any exponent $\kappa>0$, windows of order
$\log(1/\eta)$ and $\eta^{-\kappa}$ contain respectively order
$\eta^{-1}\log(1/\eta)$ and $\eta^{-1-\kappa}$ updates.
\end{corollary}
The proof below uses the integral test.
Assumption~\ref{ass:steps-summable} implies $h_n\to0$ for each fixed $\eta$.
With exact memory rates, constant steps satisfy
Assumption~\ref{ass:steps-refinement} but not Assumption~\ref{ass:steps-summable}.
At $p=2$, square summability and convergence of the effective memory
rates within each run agree with the corresponding requirements of
\citet[Assumption~5.1]{BB2021}. Our assumptions omit their
consecutive-step ratio condition $h_{n+1}/h_n\to1$ and add the
requirements $d_\eta\to0$ and $s_\eta\to0$ across runs as $\eta\downarrow0$.

\begin{proof}[Proof of Corollary~\ref{cor:explicit-schedule}]
The function $u\mapsto(1+\eta u)^{-sp}$ decreases, so
\[
 \sum_{n\ge1}h_n^p
 \le\eta^p\left[1+\int_0^\infty(1+\eta u)^{-sp}\,du\right]
 =\eta^p+\frac{\eta^{p-1}}{sp-1}.
\]
The same integral test shows $\sum_nh_n=\infty$ for $s\le1$.
Exact rates give $d_\eta=0$. Constant-step iteration counts follow
from $t_n=n\eta$.
\end{proof}

\section{Proof of Corollary~\ref{cor:branch-and-bias}}
\label{sec:geometry-corollaries}

\subsection{Equilibrium branches and point-limit bias}
\label{sec:bias-corollary-statement}
We use the matrix $D(x)$ and the position equilibrium set $E_\lambda$
defined in~\eqref{eq:adamw-equilibrium-set} to quantify the shift
caused by weight decay.

\begin{corollary}[Nondegenerate branches and point-limit bias]
\label{cor:branch-and-bias}
\begin{enumerate}[label=(\alph*),leftmargin=*,nosep]
\item \textbf{Local equilibrium branch.}
Let $q\in\operatorname{Crit}(F)$ satisfy the smoothness and nondegeneracy
conditions in Assumption~\ref{ass:long-time}(iii), (v) at $q$, with
$S_i>0$ near $q$ as in (\ref{ass:local-regularity}).
Write $H_q=\nabla^2F(q)$.
There is a unique local equilibrium branch through $(q,0,S(q))$;
its position $x_\lambda$ satisfies
\begin{equation}\label{eq:branch-bias}
 x_\lambda=q-\lambda H_q^{-1}D(q)q+o(\lambda).
\end{equation}
The remainder $o(\lambda)$ divided by $\lambda$ tends to zero as
$\lambda\downarrow0$.
A nondegenerate local minimum yields a locally exponentially stable
branch for sufficiently small $\lambda$; a negative Hessian direction
yields an unstable branch. Also $F(x_\lambda)-F(q)=O(\lambda^2)$.
\item \textbf{Distance to the critical set.}
Let $K\Subset U$ be a deterministic compact set independent of $\lambda$,
and write $X=\pi_x(K)$ for its position projection.
Suppose (\ref{ass:local-regularity}) holds on a neighborhood of $X$.
For some $0<\gamma\le1$, assume that every
$q\in X\cap\operatorname{Crit}(F)$ has a neighborhood on which
\begin{equation}\label{eq:point-limit-distance-condition}
 \operatorname{dist}(x,\operatorname{Crit}(F))
 \le M_q\|\nabla F(x)\|^\gamma
\end{equation}
for some $M_q>0$.
Then, for all sufficiently small $\lambda>0$, every equilibrium
$e=(x,m,v)\in K$ satisfies
\[
 \operatorname{dist}(x,\operatorname{Crit}(F))\le C_K\lambda^\gamma,
\]
where $C_K>0$ is independent of $\lambda$.
In particular, this estimate applies to the position of any random
point limit in $K$.
\end{enumerate}
\end{corollary}
Selection of a stable branch requires the prescribed corrected trajectory
to enter its basin. The bias depends on the sampling law through $S$; the
shifted-quadratic example in Appendix~\ref{sec:shifted-quadratic-example}
makes this dependence explicit.

\bigskip
\begin{proof}[Proof of Corollary~\ref{cor:branch-and-bias}]
Use the critical point $q$ and Hessian $H_q=\nabla^2F(q)$ from the corollary.
Since $S_i(q)>0$, the diagonal matrix
$D(x)=\diag(\varepsilon+\sqrt{S_i(x)})$ is $C^1$ near $q$.
The map $G(x,\lambda)=\nabla F(x)+\lambda D(x)x$ is $C^1$, with
$G(q,0)=0$ and $D_xG(q,0)=H_q$ invertible. The implicit function
theorem gives a $C^1$ branch, unique in a product neighborhood of
$(q,0)$. Write $x'_0$ for the derivative of $x_\lambda$ with respect
to $\lambda$ at zero. Differentiating $G(x_\lambda,\lambda)=0$ there gives
$H_q x'_0+D(q)q=0$, proving~\eqref{eq:branch-bias}.
The equilibrium moments are $m_\lambda=\nabla F(x_\lambda)$ and
$v_\lambda=S(x_\lambda)$.

Write $\mathrm D S(q)$ for the derivative of $S$ at $q$, distinct
from the normalizing matrix $D(q)$, and let $I$ denote the $d\times d$
identity matrix. At zero decay, the Jacobian
$J_0(q)$ of the full autonomous field at $(q,0,S(q))$ is
\[
 J_0(q)=
 \begin{pmatrix}
  0&-D(q)^{-1}&0\\
  aH_q&-aI&0\\
  b\,\mathrm D S(q)&0&-bI
 \end{pmatrix}.
\]
The lower block contributes $-b$ with
multiplicity $d$. For an eigenvalue $r\in\mathbb C$ of the upper
block, eliminating the first-moment coordinates gives
\[
 \det\!\left(r^2I+arI+aD(q)^{-1}H_q\right)=0.
\]
The matrix $D(q)^{-1}H_q$ is similar to the symmetric matrix
$D(q)^{-1/2}H_qD(q)^{-1/2}$. If its eigenvalues are $\mu_j$, the
remaining eigenvalues solve $r^2+ar+a\mu_j=0$. At a nondegenerate
minimum, all $\mu_j>0$, so every root has negative real part. A
negative Hessian direction gives a negative $\mu_j$ by congruence,
and then the quadratic has a positive root. The Jacobians at the
nearby branch depend continuously on $\lambda$. The stable spectrum
therefore stays in the open left half-plane near a minimum, and
an eigenvalue with positive real part persists in the second case.
The linearization stability and instability criteria give the stated
conclusions. The same characteristic equation is derived in
\citet[Appendix~F.4]{WangNing2026}.
Since $x_\lambda-q=O(\lambda)$ and $\nabla F(q)=0$, Taylor's theorem
with a bounded local Hessian yields
$F(x_\lambda)-F(q)=O(\|x_\lambda-q\|^2)=O(\lambda^2)$.

For part (b), take the compact set $K$ in the corollary.
The event is empty if $K=\varnothing$, so assume $K\ne\varnothing$
and set $C_0=\max_{(x,m,v)\in K}\|D(x)x\|<\infty$.
Every equilibrium $(x,m,v)\in K$ satisfies
\[
 \|\nabla F(x)\|=\lambda\|D(x)x\|\le C_0\lambda.
\]
Let $X$ be the compact position projection of $K$.
If $X\cap\operatorname{Crit}(F)=\varnothing$, then
$c_X:=\min_{x\in X}\|\nabla F(x)\|>0$.
The preceding bound excludes equilibria in $K$ whenever
$0<\lambda<c_X/(1+C_0)$, so the assertion is again vacuous.
Assume henceforth $X\cap\operatorname{Crit}(F)\ne\varnothing$.
Choose a nonempty finite cover
$B_{r_{q_j}}(q_j)$, $1\le j\le J$, of $X\cap\operatorname{Crit}(F)$,
with centers $q_j$ in that set and radii chosen so that
\eqref{eq:point-limit-distance-condition} holds on each ball with
constant $M_{q_j}$.
If the complement of this cover in $X$ is nonempty, compactness
bounds the gradient norm there away from zero. Hence all equilibrium
positions for sufficiently small $\lambda$ lie in this cover. Taking
the maximum of its finitely many constants gives
\[
 \operatorname{dist}(x,\operatorname{Crit}(F))
 \le \Bigl(\max_j M_{q_j}\Bigr) C_0^\gamma\lambda^\gamma.
\]
If the relevant critical points are nondegenerate, invertibility of
$H_q$ and the expansion
$\nabla F(q+h)=H_qh+o(\|h\|)$ give
$\|h\|\le C_q\|\nabla F(q+h)\|$ locally, so $\gamma=1$ is available.
The conclusion holds pathwise on any point-convergence event with
limit in $K$ and inherits its probability.
\end{proof}

\subsection{Shifted quadratic and sampling-law dependence}\label{sec:shifted-quadratic-example}
Fix a center $c\in\R$ and noise amplitude $\sigma>0$.
For $F(x)=(x-c)^2/2$, take a centered, unit-variance scalar random
variable $\xi$ with finite $2p$ moment and define
$f(x,\xi)=F(x)+\sigma\xi x$. Then
$g(x,\xi)=x-c+\sigma\xi$ and
\[
 \mathbb E g(x,\xi)=x-c
 \qquad\text{and}\qquad S(x)=(x-c)^2+\sigma^2>0.
\]
The objective is smooth and coercive, its only critical point $c$
is nondegenerate, and the local moment bound follows from
$|u+v|^{2p}\le 2^{2p-1}(|u|^{2p}+|v|^{2p})$.
At $q=c$, $H_q=1$ and $D(q)=\varepsilon+\sigma$, so
\eqref{eq:branch-bias} gives
$x_\lambda=c-\lambda(\varepsilon+\sigma)c+o(\lambda)$.
For $c\ne0$, changing the variance changes the leading bias while
leaving the expected loss unchanged. For a fixed sampling law and initial position, the equilibrium
$e_\lambda(x_0)$ selected by the continuous trajectory is deterministic.
Changing the sampling law changes $S$ and can therefore change this equilibrium.

\section{Experimental protocols and additional diagnostics}
\label{app:practical-experiments}
The experiments use Algorithm~\ref{alg:adamw}, including bias correction
and decoupled weight decay. Memory factors satisfy
$\alpha_n=1-ah_n$ and $\beta_n=1-bh_n$ with fixed positive rates;
when steps vary, bias correction uses the products in
\eqref{eq:discrete-correction-factors}.
All reported seeds are retained and every run has a fixed observation
horizon. 

\subsection{Regression with constant and decreasing steps}
\label{app:tabular-protocol}
The red-wine quality dataset of \citet{Cortez2009} contains 1,599
observations with 11 predictors. Each predictor and the response are
centered and divided by their empirical standard deviation, using all
observations. Appending an intercept gives feature vectors
$u_i\in\R^{12}$ and standardized responses $y_i$, with
$N_{\rm data}=1599$. For parameters $w\in\R^{12}$, the objective is
$F(w)=(2N_{\rm data})^{-1}\sum_i(u_i^\top w-y_i)^2$.
Each batch contains $B_{\rm mb}=16$ observations sampled independently
with replacement. Write $g_i(w)=u_i(u_i^\top w-y_i)$ and
$\mu(w)=N_{\rm data}^{-1}\sum_i g_i(w)$. The exact coordinatewise
second moment of the averaged batch gradient is
\begin{equation}\label{eq:experiment-regression-moment}
 S_{B_{\rm mb}}(w)
 =\left(1-\frac1{B_{\rm mb}}\right)\mu(w)^{\odot2}
  +\frac1{B_{\rm mb}N_{\rm data}}\sum_i g_i(w)^{\odot2}.
\end{equation}
The reference point $w_\lambda$ solves
$\mu(w)+\lambda(\varepsilon+\sqrt{S_{B_{\rm mb}}(w)})\odot w=0$;
its equilibrium moments are $\mu(w_\lambda)$ and
$S_{B_{\rm mb}}(w_\lambda)$. The residual is below $10^{-9}$,
and a finite-difference Jacobian of the full 36-dimensional field
has largest eigenvalue real part $-0.27555$.

Both schedules use $a=5$, $b=1$, $\varepsilon=0.01$, and
$\lambda=0.01$, with zero parameters and zero uncorrected moments.
The schedules are $h_n=0.02$ and
$h_n=0.02(1+(n-1)/2000)^{-0.7}$. Seeds
$2026112800,\ldots,2026112823$ define 24 independent batch streams,
shared between the two schedules within each seed. Each run takes
60,000 updates, giving accumulated times $1200$ and $240.22448$,
respectively. The decreasing schedule has divergent step sum and
finite sum of squared steps.
Every update records loss and parameter distance. Displayed curves
use nonoverlapping 500-update blocks: each seed contributes a mean
loss and an RMS parameter distance, followed by the median and
interquartile range over seeds. The final-window summary averages
the run-level RMS distances over updates 48,001--60,000. Its ratio
interval resamples the 24 complete paired seeds 10,000 times, with
bootstrap seed $2026112899$. Parameter distances measure fluctuations
around $w_\lambda$.

\subsection{Neural regression with different noise tails}
\label{app:neural-protocol}
We split the same dataset using a permutation with seed $20261128$:
1,279 observations train the model and 320 form a validation set.
Standardization uses the training observations only. The predictor
is an $11\to16\to1$ tanh network with parameter vector
$\theta\in\R^{209}$, trained by empirical half squared error.
Hidden and output weights initially have independent centered normal
entries with variances $1/11$ and $1/16$; biases and uncorrected
moments start at zero. Seeds $4100,\ldots,4115$ determine initialization
and the batches of 16 observations sampled with replacement.
All 209 parameters receive weight decay.

After 6,000 uncorrupted training updates, each parameter-and-moment
state initializes two continuation runs. For each sampled label,
independently add either a symmetric $\{-1,1\}$ variable or
$\sqrt{1.5/3.5}\,T$, where $T$ has a Student-$t$ distribution with
3.5 degrees of freedom. Both noises have mean zero and variance one
in standardized response units. Hence at each fixed $\theta$ they
give the same expected gradient and gradient second moment; their
expected objectives equal the uncorrupted objective plus $1/2$.
The Student-$t$ law has finite third absolute moment, consistent
with the local moment condition at $p=1.5$.
These simulated label perturbations provide a controlled study of noise tails.
Continuation seeds $5100,\ldots,5115$ share batch indices between
the two noise conditions. After 2,000 burn-in updates, we record
8,000 further updates per seed. Throughout, $h=0.01$, $a=10$,
$b=1$, $\varepsilon=10^{-8}$, and $\lambda=0.01$, so
$\alpha=0.9$ and $\beta=0.99$. Bias correction retains the elapsed
update count across continuation. The diagnostics $J_v$ and $J_\theta$
are defined in Section~\ref{sec:neural-experiment}, using bias-corrected
$v_n$. Every recorded update enters the empirical
exceedance curve, and every seed contributes one maximum over the
same observation window. Both diagnostics use the unsmoothed updates. 

\paragraph{A prescribed outlier and a clipped-update control.}
An additional experiment branches from each uncorrupted 6,000-update
state into a clean continuation, a continuation whose first sampled
label is increased by 20 training-response standard deviations at
the next update, and a continuation with that same corruption but
clipping on that update only. The clipping threshold is the seed's
95th percentile of batch-gradient norms over the preceding 1,000
uncorrupted updates. All branches share subsequent batches.
For the perturbed and clean branches, the plotted distances are
$\|\theta_n^{\rm pert}-\theta_n^{\rm clean}\|_2/\|\theta_0\|_2$
and $\|v_n^{\rm pert}-v_n^{\rm clean}\|_2/\|v_0\|_2$, where
the subscript zero denotes the branching state.
The first-update median second-moment deviation is $55.9\%$, versus
$0.584\%$ for parameters; clipping reduces the former to $2.38\%$.
The larger moment response qualitatively supports the
moment-driven exit mechanism in Example~\ref{thm:heavy-tail-sharpness}.
\begin{figure}[!htbp]
\centering
\includegraphics[width=\linewidth]{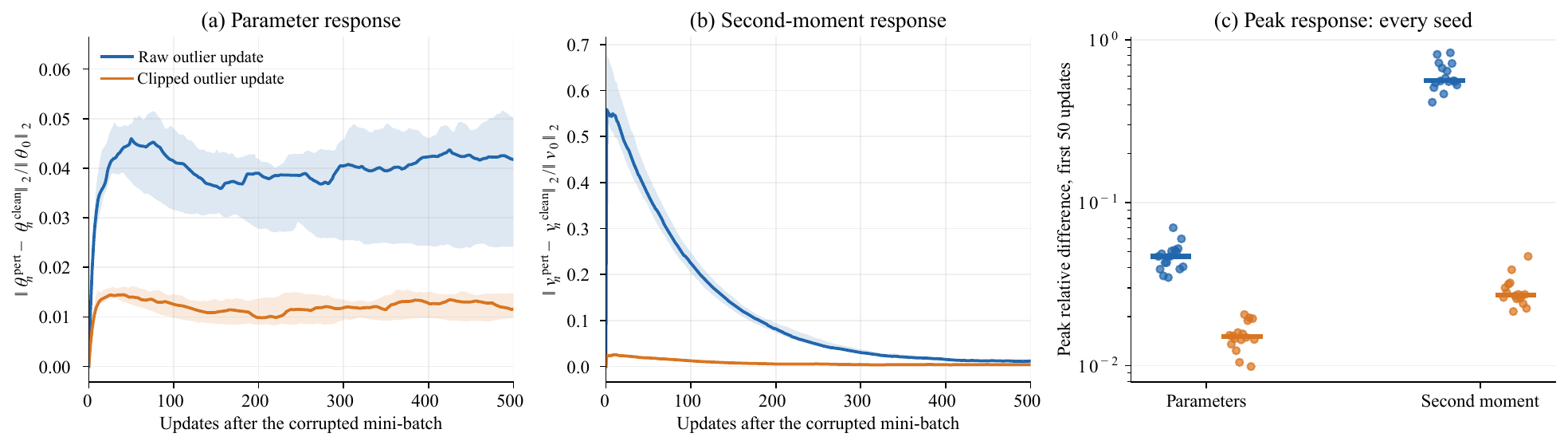}
\caption{\textbf{Response to one prescribed corrupted batch.}
Parameter and second-moment deviations from the paired clean
continuation, normalized by their respective pre-intervention norms.
Curves show medians and interquartile ranges over all 16 seeds;
the first 500 of 1,000 recorded response updates are displayed.
The final panel shows each seed's peak over the first 50 updates.}
\label{fig:neural-outlier-control}
\end{figure}

\subsection{Language-model adaptation under importance sampling}
\label{app:language-protocol}
\begingroup
\setlength{\abovedisplayskip}{4pt}
\setlength{\belowdisplayskip}{4pt}
\setlength{\abovedisplayshortskip}{3pt}
\setlength{\belowdisplayshortskip}{3pt}
We freeze GPT-2 medium \citep{Radford2019}, with 354,823,168 pretrained
parameters, and add a vector $c\in\R^{16}$ of output-logit offsets.
The offsets correspond to the 16 most frequent target tokens in
the training slice; ties are resolved by token identifier. The
original output matrix and all other model parameters stay fixed.
Weight decay is explicitly applied to these offsets.
From the first 100 rows of the WikiText-2 raw training and validation
splits \citep{Merity2017}, we concatenate text and retain 64 training
blocks and 16 validation blocks of 65 tokens each. Within each block,
tokens 2--65 are predicted from their preceding context, yielding
$N_{\rm data}=4096$ training and 1,024 validation predictions.
\looseness=-1

Let $P_{ik}$ be the pretrained probability of selected token $k$ in
context $i$, and let $e_{ik}$ indicate that this token is the target.
Write $\ell_i(c)$ for the negative log-likelihood after applying the
offsets and $g_i(c)=\nabla\ell_i(c)$ for its gradient. Then
\begin{equation}\label{eq:experiment-lm-loss}
\begin{gathered}
 Z_i(c)=1+\sum_{k=1}^{16}P_{ik}(e^{c_k}-1),\\
 \ell_i(c)=\ell_i(0)+\log Z_i(c)-\sum_{k=1}^{16}e_{ik}c_k,
 \qquad
 [g_i(c)]_k=\frac{P_{ik}e^{c_k}}{Z_i(c)}-e_{ik}.
\end{gathered}
\end{equation}
Caching $P_{ik}$ and $\ell_i(0)$ therefore preserves the exact
50,257-token likelihood while only the offsets change.

Uniform sampling uses $q_i=1/N_{\rm data}$. The alternative assigns
90\% of sampling mass to the highest pretrained-loss quartile and
10\% to its complement, uniformly within each group. This partition
is fixed. A sampled example contributes $g_i(c)/(N_{\rm data}q_i)$;
the batch gradient averages $B_{\rm mb}=16$ such contributions,
without self-normalizing their weights. Consequently,
\begin{equation}\label{eq:experiment-lm-moment}
\begin{gathered}
 \mu(c)=\frac1{N_{\rm data}}\sum_i g_i(c),\\
 S_{B_{\rm mb},q}(c)
 =\left(1-\frac1{B_{\rm mb}}\right)\mu(c)^{\odot2}
  +\frac1{B_{\rm mb}N_{\rm data}^2}
     \sum_i\frac{g_i(c)^{\odot2}}{q_i}.
\end{gathered}
\end{equation}
The empirical objective and its mean gradient are unchanged by
sampling. The reference offsets $c_{\lambda,q}$ solve
$\mu(c)+\lambda(\varepsilon+\sqrt{S_{B_{\rm mb},q}(c)})\odot c=0$.
Root residuals are below $10^{-12}$, and the largest real parts of
the full-state Jacobian eigenvalues are negative for all conditions.
These computations use the full equilibrium equation.
\looseness=-1

Seeds $3100,\ldots,3115$ are used for each sampler and
$\lambda\in\{0,0.01,0.03,0.1\}$. Runs start with zero offsets
and uncorrected moments, use $a=5$, $b=1$, $\varepsilon=0.01$, and
$h_n=0.02(1+(n-1)/1000)^{-0.7}$, and take 300,000 updates.
Samples are paired across decay values; sampler streams are independent.
Tail estimates average the last 5,000 updates separately for each seed.
In Figure~\ref{fig:practical-language}(a), projections are relative to the
common zero-decay optimum $c_0$, along the unit direction of
$c_{\lambda,q}-c_0$; at $\lambda=0$ we use that sampler's direction
at $\lambda=0.1$. In panel (b), the origin is the uniform-sampling
equilibrium and the common unit direction points toward the
hard-token equilibrium, both at $\lambda=0.1$.
Pointwise 95\% normal intervals use variability across those 16 means;
they exclude dataset uncertainty and finite-horizon bias.
A 50,000-update pilot
showed residual initialization effects, motivating the same extension
to 300,000 updates for every condition without changing seeds or settings.
The pilot is retained and shares its prefix with the final runs.
\looseness=-1

\enlargethispage{\baselineskip}
\paragraph{Reproducibility.}
The experiments were rerun with Python 3.12.14, NumPy 1.26.3,
SciPy 1.12.0, and Matplotlib 3.8.2 on an arm64 CPU, using float64
optimizer arithmetic. The language-model rerun uses cached predictions
from float32 frozen-model inference.
For Figures~\ref{fig:adamw-example}, \ref{fig:practical-tabular},
\ref{fig:practical-neural}, \ref{fig:practical-language}, and
\ref{fig:neural-outlier-control}, the 18 checked numerical summaries
agree with the reported values to the displayed precision.
Finite-difference checks give absolute gradient errors below $10^{-9}$
for nine selected neural-model coordinates at the initial parameter vector.
For the language model, the same bound holds for all 16 offsets at each
of two parameter vectors.
At these two language-model parameter vectors, computing the variance of the importance-weighted
gradients directly gives second moments that agree with
\eqref{eq:experiment-lm-moment} to absolute error below $10^{-12}$
for both samplers.
\looseness=-1

\endgroup
\end{document}